\documentclass{article}
\usepackage{float}
\floatstyle{ruled}
\newfloat{algorithm}{tbp}{loa}
\floatname{algorithm}{Algorithm}
\usepackage{iclr2027_conference,times}

\usepackage[utf8]{inputenc} 
\usepackage[T1]{fontenc}    
\usepackage{hyperref}       
\hypersetup{
  hidelinks,
  pdftitle={Complex Phase Retrieval via Conditional Quantiles: Finite-Sample Recovery without Noise Moments},
  pdfauthor={Xiaoqi Huang, Zhanzimo Wu, Yamin Wang, Yibo Yan, Ziliang Shen},
  pdfsubject={Accepted at ICLR 2027}
}
\usepackage{url}            
\usepackage{booktabs}       
\usepackage{array}
\usepackage{amsfonts}       
\usepackage{nicefrac}       
\usepackage{microtype}      
\usepackage{xcolor}         

\usepackage{amsmath}
\usepackage{amssymb}
\usepackage{amsthm}
\usepackage{natbib}
\usepackage{graphicx}

\title{Complex Phase Retrieval via Conditional Quantiles: Finite-Sample Recovery without Noise Moments}

\iclrfinalcopy
\author{%
  Xiaoqi Huang$^{1,*}$\quad Zhanzimo Wu$^{2,*,\dagger}$\quad
  Yamin Wang$^{3}$\quad Yibo Yan$^{4,\ddagger}$\quad Ziliang Shen$^{3,\ddagger}$\\[4pt]
  \normalfont\small $^{1}$New York University\qquad $^{2}$Imperial College London\\
  \normalfont\small $^{3}$Turing Private Fund Management (Hainan) Co., Ltd.\\
  \normalfont\small $^{4}$Shanghai University of International Business and Economics%
}

\newcommand{\dist}{\operatorname{dist}}
\newcommand{\med}{\operatorname{median}}
\newtheorem{theorem}{Theorem}
\newtheorem{proposition}[theorem]{Proposition}
\newtheorem{lemma}[theorem]{Lemma}
\newtheorem{corollary}[theorem]{Corollary}
\theoremstyle{definition}
\newtheorem{assumption}[theorem]{Assumption}

\begin{document}

\maketitle
\lhead{Accepted as a conference paper at ICLR 2027}
\begingroup
\renewcommand{\thefootnote}{\fnsymbol{footnote}}
\footnotetext[1]{Xiaoqi Huang and Zhanzimo Wu contributed equally. Their order was determined by a coin toss.}
\footnotetext[2]{Zhanzimo Wu was an intern at Turing Private Fund Management (Hainan) Co., Ltd.}
\footnotetext[3]{\begin{tabular}[t]{@{}l@{\enspace}l@{}}
Corresponding authors: & Yibo Yan (\href{mailto:ybyan@suibe.edu.cn}{ybyan@suibe.edu.cn})\\
 & Ziliang Shen (\href{mailto:shen.ziliang@turingideas.com}{shen.ziliang@turingideas.com})
\end{tabular}}
\endgroup
\raggedbottom

\begin{abstract}
Phase retrieval becomes statistically fragile when response noise is heavy-tailed or asymmetric: mean-based objectives can be dominated by extreme observations or even lose their population interpretation, while median-based methods fix attention on a single response quantile.
We instead formulate complex phase retrieval through a prescribed conditional quantile,
\[
Q_\tau(Y\mid a)=|a^*x_\star|^2,
\]
and propose robust quantile Wirtinger flow (RQWF).
RQWF combines a clipped spectral estimate of the signal direction, quantile-based radial calibration, and bounded-score Wirtinger refinement, so that initialization and optimization target the same response functional.
Under complex Gaussian sensing, we prove end-to-end finite-sample recovery assuming only local regularity of the noise distribution around the target quantile, with no noise-moment requirement.
The resulting recovery rate is $\widetilde O\!\left(\sqrt{\frac{n}{N}}\right)$, and a shifted-Cauchy submodel gives a matching dimension--sample lower bound up to logarithmic factors.
The analysis also quantifies the bias introduced by smoothing and allows the same update sample to be reused throughout optimization.
On a compute-matched Cauchy benchmark, RQWF-P lowers median recovery error relative to every tested complete SRPR/AdaIPL baseline in all 12 conditions and relative to Median-TWF in 10 of 12; prescribed non-median fits also improve selected asymmetric-noise cases. Student-$t$ gains depend on the comparator, while Gaussian and near-noiseless settings expose limits of the advantage.
Together, the results show that conditional quantiles provide a tractable statistical target for complex phase retrieval precisely in regimes where moment-based formulations become unreliable.
\end{abstract}
\section{Introduction}
\label{sec:intro}

Diffraction measurements record intensity but lose phase.
Recovering a complex signal from these measurements is central to
coherent imaging and related inverse problems
\citep{fannjiang2020numerics}.
Complex phase retrieval models this task as recovering
$x_\star\in\mathbb C^n$ from measurements associated with
$|a^*x_\star|^2$, up to a global phase.
Here $a^*$ denotes the conjugate transpose of the sensing vector $a$.
Spectral initialization and first-order refinement provide efficient
recovery under suitable sensing conditions
\citep{candes2015phase,chen2015solving}.
Dense asymmetric or heavy-tailed response noise raises a further
question: which feature of the response distribution identifies
the signal?

We study a prescribed conditional response quantile:
\begin{equation}
 Q_\tau(Y\mid a)=|a^*x_\star|^2,
 \qquad \tau\in(0,1).
 \label{eq:intensity-model}
\end{equation}
This target remains meaningful when the response has no finite mean.
Unlike median fitting, it also accommodates a specified non-median
quantile. The choice of $\tau$ is part of the statistical model;
changing it generally changes the target.
It is specified before observing reconstruction errors, not selected
afterwards to favor a method.

Our main result establishes finite-sample recovery of this target
without noise-moment assumptions.
Under independent complex Gaussian sensing and independent response
noise with a positive, locally Lipschitz density near zero,
Robust Quantile Wirtinger Flow (RQWF) attains
\[
 d(\widehat x,x_\star)
 =
 O_{\mathbb P}\!\left(
 \frac{1}{\kappa}\sqrt{\frac{n\log N}{N}}
 \right),
 \qquad
 \frac{n\log N}{N}\longrightarrow0,
\]
with fixed model parameters.
Here $d$ measures error up to global phase, $\kappa$ lower-bounds
the noise density at the target quantile, and $N$ counts all samples
used for initialization and refinement.
The noise law is unrestricted outside the regularity neighborhood
and may contain atoms there.
A shifted-Cauchy submodel yields an
$\Omega(\sqrt{n/N})$ lower bound at fixed noise scale.
The bounds therefore match in their dimension--sample dependence
up to logarithmic factors on that submodel.

RQWF estimates the signal direction from clipped responses and
calibrates its radius through a scalar quantile fit on an independent
sample. It then refines the estimate using a bounded residual score.
The initialization avoids a mean-based scale formula, while the
refinement limits the contribution of extreme residuals.
Section~\ref{sec:method} gives the complete algorithm;
Appendix~\ref{app:algorithm} records its specification and numerical scope.

Establishing this guarantee requires control of initialization,
calibration, and smoothing.
We show that response clipping preserves a positive spectral gap
without noise moments and that direction error enters radial
calibration at second order.
Pseudo-Huber smoothing shifts the population estimating equation,
generally introducing bias of order $O(\delta^2\log(1/\delta))$.
A uniform local gradient bound controls sampling error even when
refinement reuses the same observations.

Relative to existing quantile-loss methods for real sparse phase
retrieval \citep{shen2022quantile} and finite-moment theory for complex
heavy-tailed recovery \citep{huang2025stable}, our result establishes
recovery of a prescribed complex response-quantile target without
noise moments.
The guarantee covers fixed and growing dense dimensions under
local density regularity.
A proposed sparse extension and its unresolved proof requirements
appear separately in Appendix~\ref{app:sparse-program}.

Experiments examine heavy-tailed, Gaussian, low-sampling, and
asymmetric settings.
They show both favorable and unfavorable regimes for empirical
RQWF variants.
Section~\ref{sec:experiments} separates a structure-aligned RQWF-T
implementation from the practical RQWF-P solver through a componentwise
bridge and complete-pipeline, matched-operator-budget comparisons.
The results support Cauchy robustness and conditional benefits of
non-median fitting, while exposing low-sampling and optimization costs.
Section~\ref{sec:practical} adds held-out intensity prediction on real
optical measurements with injected noise. This separate practical study
does not certify theorem-admissible tuning or complex-signal recovery.

\section{Related Work}
\label{sec:related}

Classical approaches recover phase through convex formulations
such as PhaseLift, PhaseCut, and PhaseMax
\citep{candes2013phaselift,waldspurger2015phase,goldstein2017convex},
or through initialized first-order methods
\citep{candes2015phase,chen2015solving,wang2017solving}.
Landscape analysis provides another route under clean complex
Gaussian sensing \citep{sun2018geometric}.
These results establish recovery mechanisms for the quadratic
measurement map; our analysis must additionally account for a
quantile-defined target and moment-free response noise.

Robust methods modify the objective or the estimating procedure.
Median-TWF uses medians for truncation
\citep{zhang2018median}, while absolute-loss and smoothed-absolute-loss
formulations admit a median interpretation at the population level
{\citep{duchi2019solving,zheng2024smoothed}}.
Other approaches use $\ell_p$ penalties, inexact proximal updates,
or robust alternating minimization
{\citep{qian2017inexact,zheng2024inexact,kim2025robust}}.
Residual quantiles can also determine step sizes
{\citep{zheng2024adaptive}}.
Robust-gradient methods address heavy tails together with
adversarial contamination \citep{buna2025robust};
robust-PCA techniques provide computationally tractable spectral
initialization in this setting {\citep{das2026tractable}}.
These contamination guarantees differ from recovery under our
independent response-noise model.

Check loss directly targets a conditional response quantile
\citep{koenker1978regression}.
Smoothing theory for linear quantile regression
\citep{tan2022high,he2023smoothed} does not by itself resolve
quadratic phase geometry or initialization.
Shen et al.\ combine check loss with an $L_{1/2}$ penalty for real
sparse phase retrieval \citep{shen2022quantile}.
Their numerical results establish a relevant precursor, but do
not supply the complex end-to-end guarantee considered here.
Thresholded WF obtains sparse statistical rates under
sub-exponential noise \citep{cai2016thresholded}, while
Huang et al.\ analyze complex least-squares recovery under finite
$q>2$ noise moments \citep{huang2025stable}.
RQWF instead estimates a prescribed response quantile with no
noise-moment requirement.

Table~\ref{tab:related} separates quantile-based robustification from
quantile-defined estimation. Our distinction is not check loss alone,
but a complex, moment-free guarantee joining initialization, smoothing
bias, and statistical recovery. Appendix~\ref{app:related-detail} compares
the precise models, sample requirements, and optimization guarantees;
these are not uniform dominance claims.

\begin{table}[t]
\caption{Quantile roles and guarantee scope.}
\label{tab:related}
\centering
\small
\begingroup
\setlength{\tabcolsep}{4pt}
\renewcommand{\arraystretch}{1.08}
\begin{tabular}{@{}
>{\raggedright\arraybackslash}p{.27\linewidth}
>{\raggedright\arraybackslash}p{.28\linewidth}
>{\raggedright\arraybackslash}p{.40\linewidth}@{}}
\toprule
Method & Quantile role & Scope\\
\midrule
Median-TWF & Median filtering & Outliers + bounded noise\\
Duchi--Ruan / SRPR & $\ell_1$ / smoothed $\ell_1$ & Sparse-corruption guarantees\\
AdaIPL & Residual step-size & Local convergence; outliers\\
Shen et al. & Check loss & Real sparse; numerical evidence\\
Huang et al. & None (mean target) & Complex; finite $q>2$ moment\\
\midrule
RQWF & Prescribed $Q_\tau(Y\mid a)$ & Complex; local density, no moments\\
\bottomrule
\end{tabular}
\endgroup
\end{table}

\section{Statistical Model and RQWF}
\label{sec:model}
\label{sec:method}

\noindent\textbf{Notation.}
Write $[N]=\{1,\ldots,N\}$, $a^*$ for conjugate transpose, and
$\|\cdot\|_2$ for Euclidean norm. For $J\subseteq[N]$, let $m_J=|J|$;
$\nabla_{\bar z}$ denotes the Wirtinger derivative.
The notation $\mathcal{CN}(0,I_n)$ denotes circular complex Gaussian
sensing with covariance $I_n$. The parameters $c,\delta,\eta,T$ are the
clipping level, smoothing bandwidth, step size, and update count,
respectively. Recovery error is measured modulo global phase by
\eqref{eq:distance}.

RQWF estimates the signal at a prescribed conditional response
quantile. For independent observations, write
\begin{equation}
 Y_i=|a_i^*x_\star|^2+\varepsilon_i,
 \qquad
 Q_\tau(\varepsilon_i\mid a_i)=0,
 \qquad \tau\in(0,1).
 \label{eq:noise-quantile}
\end{equation}
By translation equivariance, this is the conditional-quantile model
in \eqref{eq:intensity-model}.
The target is a conditional median when $\tau=1/2$ and a
non-median response quantile otherwise.
Both cases permit asymmetric noise; neither requires finite
noise moments.
{The recovery analysis uses the common additive-error model and independence
conditions in Assumption~\ref{ass:local}.}

Because the measurements are invariant to global phase, we use
\begin{equation}
 d(z,x_\star)
 =
 \min_{\theta\in[0,2\pi)}
 \|z-{\mathrm{e}}^{\mathrm i\theta}x_\star\|_2.
 \label{eq:distance}
\end{equation}
Section~\ref{sec:theory} imposes the sensing and local density
conditions needed for recovery.
These conditions are stronger than the quantile model alone.

For the residual $u_i(z)=Y_i-|a_i^*z|^2$, define
\begin{align}
 \rho_{\tau,\delta}(u)
 &=
 (\tau-\tfrac12)u+\tfrac12\sqrt{u^2+\delta^2},
 \qquad \delta>0,
 \label{eq:smooth-loss}\\
 \psi_{\tau,\delta}(u)
 &=
 \rho'_{\tau,\delta}(u)
 =
 \tau-\tfrac12+\frac{u}{2\sqrt{u^2+\delta^2}},
 \qquad
 |\psi_{\tau,\delta}(u)|
 \leq \max(\tau,1-\tau).
 \label{eq:smooth-score}
\end{align}
The score is bounded in the response residual.
The loss is convex in that residual, but its composition with the quadratic
intensity map is generally nonconvex in $z$.
Smoothing introduces a population bias, which is included in
the recovery bound rather than treated as exact quantile
calibration.

Before using the observations, partition their indices
$\{1,\ldots,N\}$ into disjoint sets $D,V,U$, independently of the
data values. Write $m_J=|J|$ for $J=D,V,U$, so that
$N=m_D+m_V+m_U$.
The observations are independent, hence the three resulting data
blocks are independent.
The sets $D$ and $V$ are used only for initialization; $U$ is reserved
for refinement.
{The theorem permits fixed positive split proportions satisfying its size conditions.}

On $D$, clip only the response weights and take a unit leading
eigenvector $v_0$ of the resulting weighted covariance.
This estimates direction without requiring response moments, but the
unit norm of $v_0$ does not estimate signal energy.
On the independent block $V$, fit the squared radius $s$ by a convex
scalar quantile loss. Radial calibration and refinement use the original
signed responses, not clipped responses or amplitudes.
Both initialization estimates are independent of $U$; no new data are
drawn during refinement. Algorithm~\ref{alg:rqwf} gives the full steps.

On the refinement sample, let
\[
 F_{\tau,\delta}(z)
 =
 \frac{1}{m_U}\sum_{i\in U}
 \rho_{\tau,\delta}(Y_i-|a_i^*z|^2),
 \qquad m_U=|U|.
\]
Its Wirtinger derivative is
\begin{equation}
 G_{m_U}(z)
 =
 \nabla_{\bar z}F_{\tau,\delta}(z)
 =
 -\frac{1}{m_U}\sum_{i\in U}
 \psi_{\tau,\delta}(Y_i-|a_i^*z|^2)a_i a_i^*z.
 \label{eq:intensity-gradient}
\end{equation}
The update is
\begin{equation}
 z_{t+1}=z_t-\eta G_{m_U}(z_t),
 \qquad
 \widehat x=z_T.
 \label{eq:rqwf-update}
\end{equation}

\begin{algorithm}[H]
\caption{Theoretical RQWF (RQWF-T)}
\label{alg:rqwf}
\small
\textbf{Input:} Data $\{(a_i,Y_i)\}_{i=1}^N$; data-independent splits
$D,V,U$; target $\tau$; fixed $c,\delta,\eta>0$ and update count $T$.
\begin{enumerate}
\item \textbf{Direction.} Set $w_c(y)=\min\{\max(y,0),c\}$ and compute a
unit leading eigenvector $v_0$ of
$\widehat M_D=m_D^{-1}\sum_{i\in D}w_c(Y_i)a_i a_i^*$.
\item \textbf{Radius.} With $v_0$ fixed, solve
\begin{equation}
 \widehat s\in\arg\min_{s\geq0}\frac1{m_V}\sum_{i\in V}
 \rho_{\tau,\delta}(Y_i-s|a_i^*v_0|^2),\qquad
 z_0=\sqrt{\widehat s}\,v_0.
 \label{eq:radial-init}
\end{equation}
\item \textbf{Refinement.} For $t=0,\ldots,T-1$, apply
\eqref{eq:rqwf-update} with $G_{m_U}$ from
\eqref{eq:intensity-gradient} and the same $U$. Return $\widehat x=z_T$.
\end{enumerate}
\end{algorithm}

{The same sample $U$ is reused across iterations. Under the real Euclidean
identification of $\mathbb C^n$, the gradient is $2G_{m_U}$.
The updates evolve in $\mathbb C^n$ with this step-size convention.}

{A dense update costs $O(m_U n)$ arithmetic.
RQWF-T uses fixed clipping and bandwidth, split-sample initialization,
and ungated refinement. RQWF-P is the practical implementation described
in Appendix~\ref{app:audit}; numerical tolerances are specified in
Appendix~\ref{app:numerics}.}

\section{Finite-Sample Recovery Theory}
\label{sec:theory}
Algorithm~\ref{alg:rqwf} achieves a
$\widetilde O_{\mathbb P}(\sqrt{n/N})$ phase-error rate under local density
regularity, without noise moments.
The main theorem counts all three splits and separates optimization,
sampling, and smoothing errors.

\begin{assumption}
\label{ass:local}
The pairs are independent, $a_i\sim\mathcal{CN}(0,I_n)$,
$\|x_\star\|_2=1$, and the identically distributed errors are independent
of all sensing vectors.
Their cdf satisfies $F(0)=\tau$.
For fixed $R>0$, the noise law has a density on a neighborhood of $[-R,R]$,
with $f(0)\geq\kappa>0$, $0\leq f\leq M$, and
$|f(t)-f(s)|\leq\ell|t-s|$ on $[-R,R]$, where $\ell>0$.
Outside this neighborhood, the noise law is unrestricted and may even
contain atoms. No noise moment or tail regularity is required.
\end{assumption}

Write $M_R=M+2/R$, $\ell_R=\ell+4M/R+12/R^2$ and
$r_R=\min\{1/2,\kappa/(432\ell_R)\}$.
These constants translate local density information into bounds on the
population score; their derivation is in Appendix~\ref{app:local-density}.

\begin{theorem}
\label{thm:main}
Under Assumption~\ref{ass:local}, fix $c>0$ and split fractions
$m_J\geq pN$ for $J=D,V,U$, where $0<p\leq1/3$ and
$N=m_D+m_V+m_U$.
There is $C_\star$, depending only on $\kappa,M,\ell,R,c,p$, such that
for $0<\zeta<1/4$ and $N\geq C_\star n\log(N/\zeta)$,
Algorithm~\ref{alg:rqwf} with
$\delta=N^{-1/2}$ and $0<\eta\leq\kappa/(1024M_R^2)$ satisfies,
with probability at least $1-\zeta$, simultaneously for all $T\geq0$,
\begin{align}
 d(z_T,x_\star)
 &\leq r_R(1-\eta\kappa/4)^{T/2}\nonumber\\
 &\quad+\frac{C}{\kappa}\left[
 \sqrt{\frac{n\log(N/\zeta)}{N}}
 +\frac{n\log(N/\zeta)}{N}
 +\frac{\ell\log(3R\sqrt N)+R^{-2}}{N}\right].
 \label{eq:main-rate}
\end{align}
Here $C$ depends only on the fixed split fractions.
The choice of $C_\star$ also ensures
$\delta\leq\min\{1,R/2,\kappa/(4\ell)\}$.
\end{theorem}
This is the local-density assembly result proved in
Appendices~\ref{app:assembly} and~\ref{app:local-density}.
The technical statements in Appendix~\ref{app:reference-theory} give
explicit sufficient conditions.
The sample threshold $C_\star$ can deteriorate with the density bounds,
clipping level, and initialization spectral gap.
The admissible step size uses declared density regularity bounds;
{the parameters are prescribed from the stated model regularity.}
For fixed admissible $\eta$, the deterministic schedule
\[
 T_N=\left\lceil
 \frac{4\log[N\max\{1,\kappa\}^2]}{\eta\kappa}
 \right\rceil
\]
makes the optimization term at most $1/(\kappa\sqrt N)$.
Certified numerical approximations retain the rate
(Appendix~\ref{app:numerics}).

\paragraph{Smoothing bias.}
Let $F_\delta=F*K_\delta$ with
$K_\delta(u)=\delta^2/[2(u^2+\delta^2)^{3/2}]$.
Then the population score at the signal is
$\mathbb E G_{m_U}(x_\star)=\beta_\delta x_\star$,
where $\beta_\delta=F_\delta(0)-\tau$ and
\[
 |\beta_\delta|
 \leq\frac{\ell\delta^2}{2}\log(3R/\delta)
                   +\frac{\delta^2}{4R^2}.
\]
This generally nonzero bias explains the last term in
\eqref{eq:main-rate}.
{If the density is twice continuously differentiable near zero}, its leading term is
$\tfrac12 f'(0)\delta^2\log(1/\delta)$; symmetric median noise cancels
it exactly. Appendix~\ref{app:bias} supplies the centered-risk
identification and sharp expansion.

\paragraph{Dimension regimes.}
Fix the noise regularity, clipping, and split fractions, and use
$\widehat x=z_{T_N}$.
For $n=O(1)$ and $N\to\infty$, Theorem~\ref{thm:main} directly gives
$d(\widehat x,x_\star)=O_{\mathbb P}(\sqrt{\log N/N})$.
For $n=n_N\to\infty$ with $n\log N/N\to0$, it gives
\[
 d(\widehat x,x_\star)
 =O_{\mathbb P}\!\left(\sqrt{\frac{n\log N}{N}}\right)
 =\widetilde O_{\mathbb P}\!\left(\sqrt{\frac nN}\right)=o_{\mathbb P}(1).
\]
Both are consequences of the same finite-sample bound.
The growing-dimensional regime permits increasing dense dimension with
vanishing error, under a sample requirement $N\gtrsim n\log(N/\zeta)$.

{\paragraph{Sparse signals.}
Support-adaptive recovery when $N\ll n$ is a future direction.
Appendix~\ref{app:sparse-program} states the corresponding open problem.}

\paragraph{Cauchy lower bound.}
\begin{theorem}[Cauchy submodel]\label{thm:lower}
Let $n\geq33$, $0<r_0\leq1/4$, {$e_1=(1,0,\ldots,0)^*$,} and
$\varepsilon=\sigma[C_0-\tan\{\pi(\tau-1/2)\}]$, where $C_0$ is standard
Cauchy and $\sigma>0$. For $N$ independent measurements with complex
Gaussian sensing and errors independent of sensing vectors,
there is a universal $c_0>0$ such that
\begin{equation}
 \inf_{\widehat x}\ \sup_{\substack{\|x\|=1\\d(x,e_1)\leq r_0}}
 \mathbb P_x\!\left\{d(\widehat x,x)\geq
 c_0\min\!\left(r_0,\sigma\sqrt{\frac{n-1}{N}}\right)\right\}
 \geq\frac12 .
 \label{eq:lower}
\end{equation}
The infimum includes all measurable estimators, even if $\sigma$ and $\tau$
are known.
\end{theorem}
Here $f(0)=\sin^2(\pi\tau)/(\pi\sigma)$. For a fixed interior quantile,
the stochastic dimension--sample dependence in \eqref{eq:main-rate}
therefore matches this submodel's lower rate up to logarithms.
The matching statement concerns this submodel and dimension--sample scaling,
with fixed quantile and noise scale.

\section{Experiments}
\label{sec:experiments}
\subsection{Fixed-scale protocol}
Our primary matched-budget study contains 840 paired synthetic problems
(42 cells, 20 problems per cell), 15 methods/variants, and 12,600 fits.
RQWF-T follows the independent $D/V/U$ structure with fractions
$0.4/0.2/0.4$, fixed clipping $c=4$, common $\delta=N^{-1/2}$,
and ungated refinement on the same $U$.
RQWF-P reuses all data with empirical clipping, gates, and annealing.
{The experiments use $\eta=0.02$; Appendices~\ref{app:step-sensitivity} and~\ref{app:small-step-long} compare this choice with smaller steps and the reference conditions.}
Sensing vectors are independent $\mathcal{CN}(0,I_n)$ and signals have
unit norm. Responses retain their sign and noise has fixed population
scale, without sample-SNR normalization. We report relative phase error
\begin{equation}
 \dist(z,x_\star)=d(z,x_\star)/\|x_\star\|_2,
 \label{eq:relative-distance}
\end{equation}
where $d$ is defined in \eqref{eq:distance}.
The grid uses $n\in\{128,256\}$, $N/n\in\{4,8,16\}$,
and $\varepsilon=\sigma Z$ for Gaussian, Student-$t_3$, or standard
Cauchy $Z$, with $\sigma\in\{0.05,0.20\}$, $\tau=1/2$, and six
noiseless controls. Equal scale does not imply equal variance or difficulty.
The primary endpoint is a predeclared budget of 2,400 full-data matrix-vector
product equivalents; 600 and 1,200 are secondary checkpoints. Initialization,
Gram construction, line searches, and IPL inner solves count toward this
budget, but it is not equal FLOPs or wall time. There is no truth-based
stopping or best-checkpoint selection (Appendix~\ref{app:bridge-baselines}).

\subsection{Complete-pipeline baselines and robustness}
We implement complex extensions of SRPR {\citep{zheng2024smoothed}}
with spectral (SI) and random (RI) initialization, both with smooth
MAPG followed by nonsmooth IPL, and AdaIPL {\citep{zheng2024adaptive}}
with LAC and HAC inner stopping. These are paper-based reimplementations,
not official-code reproductions. Their real, sparse-corruption theory
is not transferred to the present complex, dense-noise setting.
Every accepted IPL step satisfies a recorded primal--dual gap criterion;
unfinished inner work consumes budget without changing the returned outer
iterate. All 840 problems reach at least one accepted IPL step by the
primary endpoint for each of these four baselines. Median-TWF provides
an additional reference.

\begin{figure}[t]
\centering
\includegraphics[width=\linewidth]{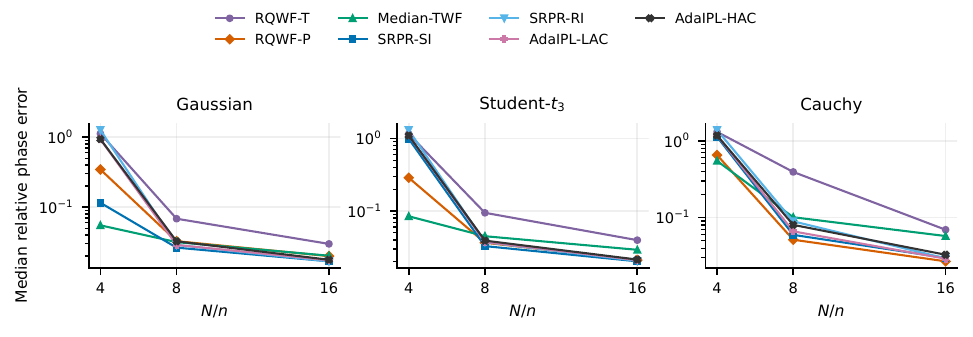}
\caption{Complete-pipeline complex baselines at $n=256$, $\sigma=0.05$,
and matrix-product budget 2,400. Points are medians over 20 paired problems.
All 42 cell medians and further uncertainty/budget plots are retained in
Appendix~\ref{app:bridge-baselines}; this display is one declared slice.}
\label{fig:full-baselines}
\end{figure}

RQWF-P has lower cell-median error than each SRPR/AdaIPL version in
all 12 Cauchy cells, and than Median-TWF in 10/12. These are descriptive
cell counts, not significance claims. Its advantage is not universal:
against SRPR-SI it wins only 2/12 Gaussian and 2/12 Student-$t_3$ cells.
At $n=256$, $N/n=8$, Cauchy scale 0.05, median errors are 0.0516
(P), 0.0597 (SRPR-SI), and 0.0662 (AdaIPL-LAC).
Low sampling remains difficult: at $n=256$, $N/n=4$ without noise,
P has median error 0.439 while Median-TWF reaches $6.93\times10^{-14}$.
All 12,600 fits are finite; this does not imply accurate recovery.

\subsection{Bridging the theoretical and practical implementations}
Starting from T, we successively change data reuse, clipping, radial
scale, eigensolver, effective step, gates, fixed bandwidth, and annealing
to obtain P. Each edge changes one declared component; P without gates
is an additional control. At budget 2,400, reusing all observations
reduces median error in all 42 cells. Adding gates improves 10/42,
and adding annealing improves 9/42; thus these refinements are not
uniformly beneficial (Table~\ref{tab:bridge-effects}). Effects depend
on the path: reuse also changes affordable update counts, and annealing
changes both smoothing and effective step. The bridge explains an empirical
gap; it does not extend the split-sample theorem to P.

\begin{table}[t]
\centering\small
\caption{Cumulative T-to-P changes at a matrix-product budget of 2,400.
Each row compares with the preceding variant, starting from T.
Counts are out of 42 settings, with median recovery error computed over
20 paired trials per setting. The last column requires the pointwise
95\% paired-bootstrap CI for the median difference (after minus before)
to lie entirely below zero; no multiple-comparison adjustment is applied.}
\label{tab:bridge-effects}

\begin{tabular}{lrr}
\toprule
Successive change & Lower median & CI below zero\\
\midrule
Reuse all data & 42/42 & 42/42\\
Empirical clipping & 21/42 & 1/42\\
Median radius & 18/42 & 1/42\\
50 power steps & 13/42 & 2/42\\
P effective step & 26/42 & 8/42\\
Add gates & 10/42 & 7/42\\
Fixed scaled bandwidth & 34/42 & 27/42\\
Add annealing (P) & 9/42 & 6/42\\
\bottomrule
\end{tabular}

\end{table}

\subsection{Prescribed non-median targets}
An independently frozen 4,500-problem suite (Appendix~\ref{app:fixed-scale})
includes asymmetric-Laplace (ALD) and shifted-lognormal noise with
known zero $\tau$-quantile, $\tau\in\{0.25,0.75\}$, at fixed scale $0.10$.
For $n=256$ and $N/n\in\{8,32\}$, matched and median fits share data and
initialization randomness and use the predeclared 1,000-update endpoint.
P's other tuning is identical between fits; T's radial fit changes with $\tau$.
Table~\ref{tab:fixed-asym} reports every cell for both versions.

\begin{table}[t]
\caption{Matched versus median fitting: median relative phase errors
and matched-fit wins out of 50 paired problems.}
\label{tab:fixed-asym}
\centering\small

\begin{tabular}{llrrrrr}
\toprule
Noise & $\tau$ & $N/n$ & \multicolumn{2}{c}{RQWF-P} & \multicolumn{2}{c}{RQWF-T}\\
 & & & Matched / median & Wins & Matched / median & Wins\\
\midrule
ALD & 0.25 & 8 & 0.2038 / 0.2507 & 50/50 & 0.6811 / 0.8131 & 50/50\\
ALD & 0.25 & 32 & 0.0561 / 0.0891 & 50/50 & 0.1095 / 0.1534 & 50/50\\
ALD & 0.75 & 8 & 0.1664 / 0.1959 & 50/50 & 0.6880 / 0.4405 & 0/50\\
ALD & 0.75 & 32 & 0.0559 / 0.0846 & 50/50 & 0.1063 / 0.1333 & 50/50\\
Lognormal & 0.25 & 8 & 0.0407 / 0.0624 & 50/50 & 0.4373 / 0.4921 & 45/50\\
Lognormal & 0.25 & 32 & 0.0126 / 0.0254 & 50/50 & 0.0254 / 0.0441 & 50/50\\
Lognormal & 0.75 & 8 & 0.1117 / 0.0788 & 0/50 & 0.6979 / 0.2744 & 0/50\\
Lognormal & 0.75 & 32 & 0.0391 / 0.0376 & 6/50 & 0.0770 / 0.0551 & 0/50\\
\bottomrule
\end{tabular}

\end{table}

For P, matching improves all 50 pairs in every ALD and lower-target
lognormal cell, but has larger median error in both upper-target
lognormal cells.
For the latter case at ratio 32, matched fitting nevertheless improves
test coverage (0.720 versus 0.619, target 0.75) and centered target check
loss (0.00304 versus 0.00833). Correctly specifying the target does not
guarantee smaller finite-budget phase error. Sample-size, density,
small-noise, and optimization diagnostics remain in Appendix~\ref{app:fixed-scale}.
Its earlier budget excludes Gram work and is not pooled with the new study.

\section{Practical Validation}
\label{sec:practical}
We evaluate recorded optical measurements from the Rice transmission-matrix
dataset \citep{metzler2017coherent}, using its amplitude-SLM $16\times16$
setting. Each of 50 fixed detector pixels defines a prediction task with
256 input coordinates, 2,048 training patterns, and 1,024 held-out patterns.
Gaussian, Student-$t_3$, or Cauchy draws are added to training intensities
and rescaled to empirical SNR 15, 25, 35, or 45 dB. Held-out recorded
intensities receive no additional noise; they are not noise-free truth.
The endpoint is relative intensity RMSE, aggregated by the median across
pixels, because true complex transmission vectors are unknown.

\begin{figure}[t]
\centering
\includegraphics[width=\linewidth]{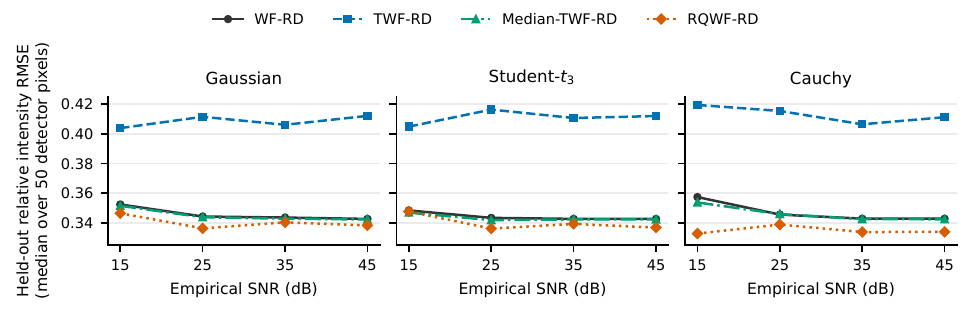}
\caption{Held-out prediction on real optical measurements with injected
training noise. Each curve summarizes 50 fixed detector pixels. The suffix
RD denotes the dataset-specific archived implementation, not the synthetic
T/P solver or an official baseline. These runs are not compute-matched.}
\label{fig:real-measurements}
\end{figure}

RQWF-RD has lower median prediction error than WF-RD and TWF-RD in
all 12 conditions, and than Median-TWF-RD in 11/12. At Cauchy 15 dB,
the medians are 0.3328, 0.3574, 0.4195, and 0.3537, respectively;
the reduction relative to WF-RD is 6.9\% (49/50 paired pixels improve).
This is descriptive evidence for robustness to injected noise on measured
data, not a theorem test or a calibrated non-median target experiment.
The recipes differ from the synthetic implementations, use unequal
iteration ceilings and early termination, and remain real-valued from
real initialization. Accordingly, they assess restricted intensity
prediction, not identification of a general complex transmission vector.
Appendix~\ref{app:real-measurements} gives all results, algorithm definitions,
data checks, and these limitations. No SRPR/AdaIPL comparison is claimed
on this dataset.

\section{Conclusion}
Conditional response quantiles make complex phase retrieval well defined
without response-noise moments.
RQWF combines clipped directional initialization, quantile radial
calibration, and bounded-score refinement.
Under independent Gaussian sensing and local density regularity, its
finite-sample bound covers fixed and growing dense dimensions.
A shifted-Cauchy lower bound matches the dimension--sample dependence up
to logarithms.
{Sparse recovery, density-adaptive tuning, and recovery guarantees for
multiplicative speckle under structured optical sensing remain extensions
(Appendix~\ref{app:quantile-calibration}).}
Fixed-scale experiments support Cauchy robustness of RQWF-P and show
that prescribed non-median targets can improve recovery, but not uniformly.
They also expose a gap between the practical solver and split-sample
RQWF-T at moderate sampling ratios. A componentwise bridge attributes
consistent gains to data reuse, but not to every practical refinement.
The optical-measurement study adds held-out prediction evidence under
injected noise, with a separate implementation and statistical scope.
These observations motivate sharper initialization and tuning analysis,
rather than a universal ranking.

\subsection*{Reproducibility statement}
The appendices provide proofs, numerical-accuracy conditions, and
source-to-result audit details. The new 840-problem bridge/baseline suite
stores frozen code/configuration, shared-data hashes, checkpoint estimates,
work counts, and 18,437 accepted IPL certificates
(Appendix~\ref{app:bridge-baselines}). The independent 4,500-problem suite
and its smooth-only SRPR-s comparator remain separately identified in
Appendix~\ref{app:fixed-scale}. For the measurement study, archived R code,
2,400 fit records, and 273,985 trace rows reproduce the supplied summary;
rerunning the fits additionally requires the public MAT measurement files
(Appendix~\ref{app:real-measurements}). Historical archives and auxiliary
linear-model plots remain explicitly separate from the current comparisons.

\subsection*{AI use statement}
Generative AI assisted literature checking, mathematical derivation and
proof drafting, experimental design, numerical code implementation and
testing, synthetic-data simulation and result analysis, figure and table
preparation, and manuscript editing. Exact Gaussian-moment calculations and
deterministic numerical checks audited selected proof identities; they are
not an independent certification of the proofs. Numerical tables and result
curves derive from recorded simulation outputs and optical-measurement
prediction logs, including the new matched-budget suite and separately
identified archives. Implementation unit checks are not treated as
statistical recovery evidence.

\section*{Acknowledgments}
We thank Turing Private Fund Management (Hainan) Co., Ltd. for supporting
Zhanzimo Wu's research during the internship.
This work was supported in part by the National Natural Science Foundation
of China (Grant No.~12401390).



\appendix
\raggedbottom

\section{Proofs}
\label{app:theory-proofs}

\subsection{Auxiliary statements}
\label{app:algorithm}\label{app:reference-theory}
Algorithm~\ref{alg:rqwf} in the main text defines the estimator analyzed
in Theorem~\ref{thm:main}. The split is chosen independently of the data
values. Its clipping level, bandwidth, and step size are fixed before
refinement; $D$ and $V$ are used only for initialization, while the same
independent update sample $U$ is reused across iterations. The spectral
eigenvector is defined only up to phase, which does not affect the scalar
radius problem or phase-invariant recovery. Appendix~\ref{app:numerics}
gives certified numerical tolerances for the eigenvector and scalar radial
problems.

{This appendix first develops the global-density reference bounds and
then transfers them to the local-density assumptions of the main theorem.}

\begin{assumption}[Design, noise, and scale]\label{ass:noise}
The pairs are independent, $a_i\sim\mathcal{CN}(0,I_n)$, and
$y_i=|a_i^*x_\star|^2+\varepsilon_i$, where $\|x_\star\|_2=1$.
The identically distributed errors are independent of the sensing vectors,
$F(0)=\tau$, and their density satisfies
\[
 f(0)\geq\kappa>0,\qquad 0\leq f(t)\leq M,\qquad
 |f(t)-f(s)|\leq\ell|t-s|\quad(s,t\in\mathbb R),
\]
for finite $M$ and $\ell>0$.
\end{assumption}
Assumption~\ref{ass:noise} gives a convenient first set of constants;
Theorem~\ref{thm:local-density} subsequently replaces its global density
conditions by local ones. Fixed-scale shifted Cauchy noise is admissible.
Unit energy specifies the parameter class; Appendix~\ref{app:numerics}
gives the conversion to other signal scales.

The centered check risk is well defined even if the uncentered risk is
infinite. With $\Delta=|a^*z|^2-|a^*x_\star|^2$ and
$\rho_\tau(u)=u(\tau-\mathbf1\{u<0\})$,
\begin{equation}
 \mathcal E(z)=\mathbb E[\rho_\tau(\varepsilon-\Delta)-\rho_\tau(\varepsilon)]
 =\mathbb E\int_0^\Delta[F(t)-\tau]\,dt\geq0 .
 \label{eq:identity}
\end{equation}
Indeed the loss difference is bounded by $|\Delta|$, which is integrable.
Assumption~\ref{ass:noise} makes zero the unique noise quantile;
Gaussian intensity sensing then identifies the phase orbit.
For smoothing, let $F_\delta=F*K_\delta$, where
$K_\delta(t)=\delta^2/[2(t^2+\delta^2)^{3/2}]$, and put
$\beta_\delta=F_\delta(0)-\tau$.

\begin{proposition}[Bias and its sharp order]\label{prop:bias}
For $0<\delta\leq1$, define
\begin{equation}
 \bar\beta_\delta=\frac{\ell\delta^2}{2}\log(3/\delta)
                          +\frac{\delta^2}{4}.
 \label{eq:bias-bound}
\end{equation}
Then $|\beta_\delta|\leq\bar\beta_\delta$ and
$\mathbb E G_m(x_\star)=\beta_\delta x_\star$.
{If $f$ is twice continuously differentiable near zero,}
$\beta_\delta=\tfrac12 f'(0)\delta^2\log(1/\delta)+O(\delta^2)$.
For symmetric noise and $\tau=1/2$, $\beta_\delta=0$ exactly.
\end{proposition}
\par\begingroup
The logarithmic term is present when $f'(0)\ne0$. For symmetric noise
at the median, the bias vanishes exactly.
\par\endgroup
Appendix~\ref{app:bias} also shows a corresponding displacement of the
population stationary point when $f'(0)\ne0$.

Throughout, $C\geq1$ denotes a sufficiently large universal constant.
All sample sizes are positive integers, $0<\zeta<1/4$, and iteration
counts are nonnegative integers. Tuning parameters are deterministic.
For an update sample of size $m_U$, set
\begin{align}
 \Lambda_U&=n\log\!\left(
 \frac{C m_U[n+\log(m_U/\zeta)]^2}{\delta}\right)+\log(C/\zeta),
 &t_U&=C\left(\sqrt{\Lambda_U/m_U}+\Lambda_U/m_U\right),\label{eq:deviation}\\
 r&=\min\{1/2,\kappa/(432\ell)\},&
 \mu&=\kappa/4,\quad L=8M,\quad b=2\bar\beta_\delta+t_U .
 \label{eq:theory-constants}
\end{align}

\begin{theorem}[Finite-sample local recovery]\label{thm:local}
Under Assumption~\ref{ass:noise}, fix $0<\zeta<1/4$,
$0<\delta\leq\min\{1,\kappa/(2\ell)\}$ and
$0<\eta\leq\mu/(4L^2)$. With probability at least $1-\zeta$ over $U$,
simultaneously for every $z_0$ with
$\max\{d(z_0,x_\star),\sqrt3 b/\mu\}\leq r$, the ungated updates
$z_{t+1}=z_t-\eta G_{m_U}(z_t)$ remain in that ball and, for every $T\geq0$,
\begin{equation}
 d(z_T,x_\star)\leq(1-\eta\mu)^{T/2}d(z_0,x_\star)
                  +\frac{\sqrt3}{\mu}(2\bar\beta_\delta+t_U).
 \label{eq:target-rate}
\end{equation}
The same update data may be reused at every iteration.
\end{theorem}

\par\begingroup
The proof combines population curvature after phase alignment with a
gradient deviation bound uniform on $\|z\|\leq3/2$.
For the phase-aligned error $h$ with $e=\|h\|$, Lemma~\ref{lem:geometry} gives
$\operatorname{Re}\langle\mathcal G_\delta(z),h\rangle\geq\mu e^2-2\bar\beta_\delta e$
and $\|\mathcal G_\delta(z)\|\leq Le+2\bar\beta_\delta$. On the event of
Lemma~\ref{lem:uniform}, the same inequalities hold for $G_{m_U}$ with
$2\bar\beta_\delta$ replaced by $b$, and
Proposition~\ref{prop:local-contraction} turns them into
\eqref{eq:target-rate}.
This uniform event controls all admissible starting points and all
data-dependent refinement iterates at once.
\par\endgroup For initialization, set $c=c_y$ and
$S\sim\operatorname{Exp}(1)$. The population clipped spectral gap is
\begin{equation}
 \gamma_c=\mathbb E\{S[F(c-S)-F(-S)]\}
 \geq\kappa b_c^3{\mathrm{e}}^{-2b_c}>0,\qquad
 b_c=\min\{c/4,\kappa/(4\ell),1\}.
 \label{eq:spectral-gap}
\end{equation}
Clipped matrix concentration controls the leading direction without a
noise moment. Independent scalar calibration then has error
$O(\kappa^{-1}[\bar\beta_\delta+(M+\ell)\sin^2\angle(v_0,x_\star)
+\sqrt{\log(1/\zeta)/m_V}+\log(1/\zeta)/m_V])$.
{The radial calibration bound depends quadratically on the directional error.}

\begin{corollary}[Recovery from data, with all three splits counted]
\label{cor:end-to-end}
Fix the constants in Assumption~\ref{ass:noise}, $c>0$, and split fractions
$m_J\geq pN$ for $J=D,V,U$, where $0<p\leq1/3$ and $N=m_D+m_V+m_U$.
There is a constant $C_\star$, depending on these fixed quantities, such that
if $N\geq C_\star n\log(N/\zeta)$, the spectral--radial initializer
\eqref{eq:radial-init}, $\delta=N^{-1/2}$, and the steps of
Theorem~\ref{thm:local} satisfy, with probability at least $1-\zeta$,
\begin{equation}
 d(z_T,x_\star)\leq r(1-\eta\mu)^{T/2}
 +\frac{C}{\kappa}\left[
       \sqrt{\frac{n\log(N/\zeta)}{N}}+
       \frac{n\log(N/\zeta)}{N}+
       \frac{\ell\log(3\sqrt N)+1}{N}\right].
 \label{eq:end-to-end-rate}
\end{equation}
Here $C$ may depend on the fixed split fractions.
\end{corollary}
{Appendix~\ref{app:assembly} gives the explicit initializer and basin
inequalities underlying $C_\star$.}
For a target optimization tolerance $\epsilon_{\rm opt}<r$,
$T\geq2(\eta\mu)^{-1}\log(r/\epsilon_{\rm opt})$ suffices for the first term.

\begin{theorem}[Local-density extension]\label{thm:local-density}
Retain the design, independence, quantile, and unit-energy conditions of
Assumption~\ref{ass:noise}. Instead of its global density conditions,
suppose the noise law has a density on a neighborhood of $[-R,R]$, $R>0$,
with $f(0)\geq\kappa$, $0\leq f\leq M$, and
$|f(t)-f(s)|\leq\ell|t-s|$ for $s,t\in[-R,R]$.
Outside this interval its law is unrestricted, including possible atoms.
Define
\begin{align}
 M_R&=M+2/R,\qquad \ell_R=\ell+4M/R+12/R^2,\label{eq:effective-local}\\
 \bar\beta_{\delta,R}
 &=\frac{\ell\delta^2}{2}\log(3R/\delta)+\frac{\delta^2}{4R^2}.
 \label{eq:local-bias}
\end{align}
For $0<\delta\leq\min\{1,R/2,\kappa/(4\ell)\}$, the conclusions of
Theorems~\ref{thm:local} and~\ref{thm:assembly} hold with
$M,\ell,\bar\beta_\delta$ replaced by $M_R,\ell_R,\bar\beta_{\delta,R}$
in their constants and sample conditions, and with their bandwidth
restriction replaced by the one above.
The spectral gap remains positive: in \eqref{eq:spectral-gap}, use
$b_{c,R}=\min\{c/4,R/2,\kappa/(4\ell),1\}$ in place of $b_c$.
\end{theorem}
For fixed local regularity and split fractions, this again gives the
dimension--sample rate $\sqrt{n\log(N/\zeta)/N}$ with
$\delta=N^{-1/2}$ and sufficiently large $N$.
{Appendix~\ref{app:local-density} derives the effective constants
for the local regularity interval $[-R,R]$.}

\subsection{Proofs of Proposition~\ref{prop:bias} and Lemma~\ref{lem:geometry}}
\label{app:proof}\label{app:bias}
\begin{proof}[{Proof of Proposition~\ref{prop:bias}}]
All expectations in the proof concern the model in
Assumption~\ref{ass:noise}. Inner products are $u^*v$, and
$\mathcal G_\delta(z)=\mathbb E G_m(z)$ denotes the population Wirtinger
gradient, not the real gradient. The latter equals $2\mathcal G_\delta$.

For fixed $a$, the difference of check losses is the integral, from zero
to $\Delta$, of $\mathbf1\{\varepsilon\leq t\}-\tau$.
The integrand is bounded, so conditional integration gives
\eqref{eq:identity}. Since $f(0)>0$ and $f$ is continuous, the integral
is strictly positive for every $\Delta\ne0$, including shifts outside
the interval where a density lower bound is available.
For Gaussian intensity sensing, $\Delta=a^*Ha$ with
$H=zz^*-x_\star x_\star^*$ and
$\mathbb E\Delta^2=(\operatorname{tr}H)^2+\operatorname{tr}(H^2)$.
Thus zero excess risk implies $H=0$, or equality of the phase orbits.
The centered smoothed risk
$\mathbb E[\rho_{\tau,\delta}(\varepsilon-\Delta)
-\rho_{\tau,\delta}(\varepsilon)]$ is also finite.
On a bounded parameter ball its derivative is dominated by a constant times
$\|a\|^2$, so differentiation under expectation is valid, without
$\mathbb E|\varepsilon|<\infty$.

The kernel $K_\delta$ integrates to one, has cdf
$H_\delta(t)=1/2+t/(2\sqrt{t^2+\delta^2})$, and
$\int |t|K_\delta(t)\,dt=\delta$. Let
\[
 m_\delta(s)=F_\delta(s)-\tau,\qquad f_\delta=f*K_\delta .
\]
\par\begingroup
The symmetry of $K_\delta$ gives $H_\delta(-t)=1-H_\delta(t)$, and
$\psi_{\tau,\delta}(u)=\tau-1+H_\delta(u)$. Hence
\begin{align*}
\mathbb E_\varepsilon[-\psi_{\tau,\delta}(\varepsilon-s)]
&=\mathbb E_\varepsilon[H_\delta(s-\varepsilon)]-\tau\\
&=(F*K_\delta)(s)-\tau=m_\delta(s).
\end{align*}
The convolution equality follows from Tonelli's theorem:
\[
\mathbb E_\varepsilon H_\delta(s-\varepsilon)
=\int_{\mathbb R}\!\int_{\mathbb R}
\mathbf1\{u\le s-t\}K_\delta(t)\,dt\,dP_\varepsilon(u)
=\int_{\mathbb R}F(s-t)K_\delta(t)\,dt .
\]
Since $Y-|a^*z|^2=\varepsilon-\Delta$, conditioning on $a$ gives the
population gradient below. At $z=x_\star$, $\Delta=0$ and
$\mathbb E aa^*=I_n$. Under the global-density reference assumption,
$f_\delta(s)=\int f(s-t)K_\delta(t)\,dt$; nonnegativity and unit mass
of $K_\delta$ imply $0\le f_\delta\le M$. Moreover,
\[
|f_\delta(s)-f_\delta(u)|
\le\int\ell|s-u|K_\delta(t)\,dt=\ell|s-u|,
\]
and $f_\delta(0)\ge f(0)-\ell\int|t|K_\delta(t)\,dt\ge\kappa-\ell\delta$.
Collecting these statements gives
\begin{equation}
\begin{gathered}
\mathcal G_\delta(z)=\mathbb E_a[m_\delta(\Delta)aa^*z],\qquad
\mathcal G_\delta(x_\star)=\beta_\delta x_\star,\\
0\le f_\delta\le M,\qquad
\operatorname{Lip}(f_\delta)\le\ell,\qquad
f_\delta(0)\ge\kappa-\ell\delta.
\end{gathered}
\label{eq:pop-gradient}
\end{equation}
These steps use only the kernel moment $\int|t|K_\delta(t)\,dt=\delta$,
the bounded score and Gaussian design moments, so they apply to noise
laws without moments. For the main theorem's local-density
assumption, Appendix~\ref{app:local-density} supplies the effective score
inequalities in place of these global density bounds.
\par\endgroup

We now prove Proposition~\ref{prop:bias}.
For $u>0$ put $R_\delta(u)=\{1-u/\sqrt{u^2+\delta^2}\}/2$.
Then
\[
 \beta_\delta=\int_0^\infty R_\delta(u)[f(u)-f(-u)]\,du,
 \qquad
 0\leq R_\delta(u)\leq\min\{1/2,\delta^2/(4u^2)\}.
\]
On $(0,1)$ use $|f(u)-f(-u)|\leq2\ell u$; on $(1,\infty)$
use $\int_1^\infty[f(u)+f(-u)]\,du\leq1$. Since
\[
 \int_0^1 uR_\delta(u)\,du
 =\frac{1-\sqrt{1+\delta^2}+
              \delta^2\operatorname{arsinh}(1/\delta)}4
 \leq\frac{\delta^2}{4}\log(3/\delta)\quad(0<\delta\leq1),
\]
the asserted upper bound follows. Symmetry makes the bias integral zero.

\par\begingroup
For the sharp expansion, choose a fixed $u_0>0$ inside a neighborhood
{where $f$ is twice continuously differentiable}, and define the Taylor remainder and the two integrals
\begin{align*}
e_f(u)&=f(u)-f(-u)-2f'(0)u,\\
E_\delta(u_0)&=\int_0^{u_0} e_f(u)R_\delta(u)\,du,\\
T_\delta(u_0)&=\int_{u_0}^\infty[f(u)-f(-u)]R_\delta(u)\,du.
\end{align*}
Then, with $I_\delta(u_0)=\int_0^{u_0} uR_\delta(u)\,du$,
\[
\beta_\delta=2f'(0)I_\delta(u_0)+E_\delta(u_0)+T_\delta(u_0).
\]
Taylor's theorem yields $|e_f(u)|\le C_{u_0}u^2$. For $0<\delta<u_0$,
\begin{align*}
|E_\delta(u_0)|
&\le C_{u_0}\left(\int_0^\delta\frac{u^2}{2}\,du
+\int_\delta^{u_0}\frac{\delta^2}{4}\,du\right)=O_{u_0}(\delta^2),\\
|T_\delta(u_0)|
&\le\frac{\delta^2}{4u_0^2}
\int_{u_0}^\infty[f(u)+f(-u)]\,du\le\frac{\delta^2}{4u_0^2}.
\end{align*}
Finally, direct integration gives
\begin{align*}
I_\delta(u_0)
&=\frac{u_0^2-u_0\sqrt{u_0^2+\delta^2}
+\delta^2\operatorname{arsinh}(u_0/\delta)}4\\
&=\frac{\delta^2}{4}\log(1/\delta)+O_{u_0}(\delta^2).
\end{align*}
Substitution proves the coefficient of the logarithmic term.
Here $E_\delta(u_0)$ is the Taylor-remainder (``error'') integral and
$T_\delta(u_0)$ is the tail integral. Under the local-density assumption,
Appendix~\ref{app:local-density} bounds the corresponding tail term by
the probability mass outside $[-R,R]$, which need not have a density.
\par\endgroup
\end{proof}

\begin{corollary}[Population displacement]\label{cor:displacement}
Under the additional smoothness in Proposition~\ref{prop:bias}, for all
sufficiently small $\delta$ there is a stationary point
$z_\delta=r_\delta x_\star$ near $x_\star$, with $r_\delta>0$, and
\[
 r_\delta-1=-\frac{f'(0)}{8f(0)}
                \delta^2\log(1/\delta)+O(\delta^2).
\]
Thus the logarithmic bias can be a parameter displacement, not only an
upper bound on the score.
\end{corollary}
\begin{proof}
For $S=|a^*x_\star|^2\sim\operatorname{Exp}(1)$, define
${\varphi}(s)=\mathbb E[m_\delta((s-1)S)S]$.
Rotational invariance gives
$\mathcal G_\delta(rx_\star)=r{\varphi}(r^2)x_\star$.
We have ${\varphi}(1)=\beta_\delta$, ${\varphi}'(1)=2f_\delta(0)$, and
$|{\varphi}'(s)-{\varphi}'(1)|\leq6\ell|s-1|$.
Hence ${\varphi}$ is strictly increasing on a fixed neighborhood of one for all
small $\delta$. The intermediate value theorem gives a unique root there,
$s_\delta-1=O(|\beta_\delta|)$, and Taylor's formula gives
$s_\delta-1=-\beta_\delta/[2f_\delta(0)]+O(\beta_\delta^2)$.
\par\begingroup
Taking the positive square root and using
$|f_\delta(0)-f(0)|\leq\ell\delta$ gives the stated expansion for the
stationary branch in this neighborhood.
\par\endgroup
\end{proof}

\begin{lemma}[Phase-aligned local geometry]\label{lem:geometry}
For $\delta,r,\mu,L$ in Theorem~\ref{thm:local}, let $h$ be the difference
between $z$ and its nearest phase representative of $x_\star$ and let
$e=\|h\|\leq r$. Then
\begin{equation}
 \operatorname{Re}\langle\mathcal G_\delta(z),h\rangle
       \geq\mu e^2-2\bar\beta_\delta e,\qquad
 \|\mathcal G_\delta(z)\|\leq Le+2\bar\beta_\delta .
 \label{eq:pop-regularity}
\end{equation}
\end{lemma}
\begin{proof}
Phase equivariance permits writing $z=x_\star+h$ with
$\alpha=x_\star^*h\in\mathbb R$. Put
$u=a^*x_\star$, $v=a^*h$, $B=\operatorname{Re}(\bar u v)$ and
$Q=|v|^2$. Then $\Delta=2B+Q$ and
$\operatorname{Re}\langle aa^*z,h\rangle=B+Q$.
Gaussian fourth moments give
\[
 \mathbb EB^2=\tfrac12e^2+\tfrac32\alpha^2,\qquad
 \mathbb EBQ=2\alpha e^2,\qquad \mathbb EQ^2=2e^4.
\]
\par\begingroup
Write $h=\alpha x_\star+h_\perp$ with $x_\star^*h_\perp=0$. Then
$v=\alpha u+w$, where $w=a^*h_\perp$ is a proper complex Gaussian
independent of $u$ with $\mathbb E|w|^2=e^2-\alpha^2$, and
\[
B=\alpha|u|^2+\operatorname{Re}(\bar uw),\qquad
Q=\alpha^2|u|^2+2\alpha\operatorname{Re}(\bar uw)+|w|^2 .
\]
Use $\mathbb E|u|^2=1$, $\mathbb E|u|^4=2$,
$\mathbb E[\operatorname{Re}(\bar uw)^2]=\mathbb E|u|^2\,\mathbb E|w|^2/2$,
and the vanishing of odd or unbalanced moments such as
$\mathbb E[|u|^2\bar uw]$ and $\mathbb E[(\bar uw)^2]$. Then
\begin{align*}
\mathbb EB^2&=2\alpha^2+\tfrac12(e^2-\alpha^2),\\
\mathbb EBQ&=2\alpha^3+\alpha(e^2-\alpha^2)+\alpha(e^2-\alpha^2),
\end{align*}
and $\mathbb EQ^2=\mathbb E|v|^4=2(\mathbb E|v|^2)^2=2e^4$, because $v$
is proper complex Gaussian with $\mathbb E|v|^2=e^2$.
\par\endgroup
In particular,
\begin{equation}
 \mathbb E[\Delta(B+Q)]
 =e^2+3\alpha^2+6\alpha e^2+2e^4
 =e^2-e^4+3(\alpha+e^2)^2\geq(1-e^2)e^2.
 \label{eq:gaussian-curvature}
\end{equation}
Global Lipschitz regularity yields
$m_\delta(\Delta)=\beta_\delta+f_\delta(0)\Delta+{\mathcal R_{\mathrm{Tay}}}$ with
$|{\mathcal R_{\mathrm{Tay}}}|\leq\ell\Delta^2/2$, even for unbounded Gaussian shifts.
To bound its contribution, put $P=|u||v|$. For $e\leq1$,
\begin{align*}
 \mathbb E[\Delta^2|B+Q|]
 &\leq\mathbb E[4P^3+8P^2Q+5PQ^2+Q^3]\\
 &\leq24e^3+48e^4+30e^5+6e^6\leq108e^3.
\end{align*}
\par\begingroup
The first line uses $|B|\le P$, so that
$\Delta^2|B+Q|\le(2P+Q)^2(P+Q)$, and expands the product.
For the second, $\mathbb E|u|^6=6$ and $\mathbb E|v|^6=6e^6$, and
H\"older's inequality with exponents $(2,2)$, $(3,3/2)$ and $(6,6/5)$
gives $\mathbb EP^3\le6e^3$, $\mathbb EP^2Q\le6e^4$ and
$\mathbb EPQ^2\le6e^5$; also $\mathbb EQ^3=6e^6$. {The bounds use their joint Gaussian moments.}
\par\endgroup
The constant bias term is at least
$-|\beta_\delta|\|z\|e\geq-2\bar\beta_\delta e$.
As $f_\delta(0)\geq\kappa/2$, $e\leq1/2$, and
$54\ell e\leq\kappa/8$, the curvature coefficient is at least
$3\kappa/8-\kappa/8=\mu$.

For the norm inequality, use
$\mathcal G_\delta(z)=\beta_\delta z+
\mathbb E[(m_\delta(\Delta)-\beta_\delta)aa^*z]$.
Since $|m_\delta(\Delta)-\beta_\delta|\leq M|\Delta|$, testing against
any unit complex vector $w$ and applying Cauchy--Schwarz gives
\[
 |\langle w,\mathcal G_\delta(z)-\beta_\delta z\rangle|
 \leq M(\mathbb E\Delta^2)^{1/2}
       (\mathbb E|a^*w|^2|a^*z|^2)^{1/2}
 \leq2M e(2+e)(1+e)\leq8Me .
\]
Here $|\Delta|\leq|a^*h||a^*(z+x_\star)|$,
and $\mathbb E|a^*v_1|^2|a^*v_2|^2
=\|v_1\|^2\|v_2\|^2+|v_1^*v_2|^2$.
Adding $|\beta_\delta|\|z\|\leq2\bar\beta_\delta$ proves the result.
\end{proof}

\subsection{Proof of Theorem~\ref{thm:local}}
\label{app:concentration}
\begin{lemma}[Uniform bounded-score gradient deviation]\label{lem:uniform}
For independent pairs and Gaussian sensing as in Assumption~\ref{ass:noise},
$0<\zeta<1/4$, and $0<\delta\leq1$, with probability at least $1-\zeta$,
\begin{equation}
 \sup_{\|z\|\leq3/2}\|G_{m_U}(z)-\mathcal G_\delta(z)\|\leq t_U,
 \label{eq:uniform}
\end{equation}
where $t_U$ is defined in \eqref{eq:deviation}.
\end{lemma}
\par\begingroup
\begin{proof}
Write $m=m_U$ and $R_0=3/2$.
\paragraph{Fixed-point concentration.}
For fixed $\|z\|\le R_0$ and unit $v$, the real projection of one
summand is
\[
X_i=-\psi_{\tau,\delta}(y_i-|a_i^*z|^2)
\operatorname{Re}(v^*a_i a_i^*z).
\]
Boundedness of the score and complex Gaussian moments give, for $k\ge1$,
\[
\mathbb E|X_i|^k\le
\{\mathbb E|a_i^*v|^{2k}\mathbb E|a_i^*z|^{2k}\}^{1/2}
\le k!R_0^k.
\]
Thus centered summands have a universal subexponential scale.
Independence of observation pairs yields the unconditioned bound
\[
\Pr\!\left(\left|m^{-1}\sum_i(X_i-\mathbb EX_i)\right|>t\right)
\le2\exp[-m\min(t^2,t)/C].
\]

\paragraph{Deterministic nets.}
Set $B=C[n+\log(m/\zeta)]$ and
$\epsilon=\delta/(CmB^2)$. Choose a deterministic $\epsilon$-net
$\mathcal N_z$ of the radius-$R_0$ ball in $\mathbb R^{2n}$ and a
deterministic $1/2$-net $\mathcal N_v$ of the unit sphere. They satisfy
\[
|\mathcal N_z|\le(1+2R_0/\epsilon)^{2n},\qquad
|\mathcal N_v|\le5^{2n}.
\]
Let $L_*=\log(4|\mathcal N_z||\mathcal N_v|/\zeta)$.
{For $t_*=C[\sqrt{L_*/m}+L_*/m]$, the union bound is
\[
\Pr\!\left(\max_{z\in\mathcal N_z,v\in\mathcal N_v}
|\operatorname{Re}\langle(G_m-\mathcal G_\delta)(z),v\rangle|>t_*\right)
\le 2|\mathcal N_z||\mathcal N_v|
\exp[-m\min(t_*^2,t_*)/C]\le\zeta/2.
\]
Denote the complementary event by $\mathcal E_{\rm net}$.}
For any complex vector $w$, approximation of a unit vector maximizing
$\operatorname{Re}(v^*w)$ gives
\[
\|w\|\le\max_{v\in\mathcal N_v}|\operatorname{Re}(v^*w)|
+\tfrac12\|w\|.
\]
Consequently the gradient deviation norm is at most $2t_*$ at every
$z\in\mathcal N_z$.

\paragraph{Extension between net points.}
Separately, Gaussian row-norm tails give
$\mathcal E_{\rm row}=\{\max_i\|a_i\|^2\le B\}$ with probability
at least $1-\zeta/2$. The deterministic derivative bound
$|\psi'_{\tau,\delta}|\le1/(2\delta)$ implies, for a summand $g_i$,
\[
\|g_i(z)-g_i(w)\|
\le\left(\|a_i\|^2+\frac{R_0^2}{\delta}\|a_i\|^4\right)\|z-w\|.
\]
On $\mathcal E_{\rm row}$ the empirical map is $CB^2/\delta$-Lipschitz.
{The same derivative bound gives
\begin{align*}
\|\mathcal G_\delta(z)-\mathcal G_\delta(w)\|
&\le [\mathbb E\|a\|^2+R_0^2\mathbb E\|a\|^4/\delta]\|z-w\|\\
&=[n+R_0^2n(n+1)/\delta]\|z-w\|
\le (CB^2/\delta)\|z-w\|.
\end{align*}}
For any $z$ and a nearest parameter-net point $z'$,
\[
\|(G_m-\mathcal G_\delta)(z)-(G_m-\mathcal G_\delta)(z')\|
\le\frac{CB^2}{\delta}\epsilon\le C/m.
\]
Intersecting the two events costs failure probability at most $\zeta$.
More explicitly, the cardinalities give
\begin{align*}
L_*&\le 2n\log(1+2R_0/\epsilon)+2n\log5+\log(4/\zeta)\\
&\le C\left\{
n\log\!\left(\frac{Cm[n+\log(m/\zeta)]^2}{\delta}\right)
+\log(C/\zeta)\right\}=C\Lambda_U .
\end{align*}
The universal constant in $t_U$ absorbs $2t_*$ and $C/m$, since
$\Lambda_U\ge1$ and $m\ge1$. This proves \eqref{eq:uniform}. Because
the nets are deterministic and the Bernstein bounds use all rows without
truncation, the row-norm event enters only through this final
intersection. The factor two from the real dimension $2n$ is absorbed
into the universal constants.
\end{proof}
\par\endgroup

\begin{proposition}[Deterministic global-phase contraction]
\label{prop:local-contraction}
Choose $\theta_z$ minimizing $\|z-{\mathrm{e}}^{\mathrm i\theta}x_\star\|_2$ and put
$h=z-{\mathrm{e}}^{\mathrm i\theta_z}x_\star$, $e=\|h\|=d(z,x_\star)$.
Suppose, for every point with phase-aligned distance at most $r$, that
\begin{equation}
 \operatorname{Re}\langle d_0(z),h\rangle\geq\mu e^2-be,\qquad
 \|d_0(z)\|\leq Le+b,\qquad 0<\mu\leq L .
 \label{eq:regularity}
\end{equation}
With $e_0=d(z_0,x_\star)$, if $0<\eta\leq\mu/(4L^2)$ and
$\max\{e_0,\sqrt3 b/\mu\}\leq r$, then every iterate of
$z^+=z-\eta d_0(z)$ remains in the ball and has distance at most
$(1-\eta\mu)^{T/2}e_0+\sqrt3 b/\mu$ after $T$ steps.
\end{proposition}
\begin{proof}
Re-aligning after an update can only decrease the distance. Therefore
\begin{align}
 d(z^+,x_\star)^2
 &\leq(1-2\eta\mu+2\eta^2L^2)e^2+2\eta be+2\eta^2b^2\\
 &\leq(1-\eta\mu)e^2+3\eta b^2/\mu .
 \label{eq:recursion}
\end{align}
The second line uses $2be\leq(\mu/2)e^2+2b^2/\mu$,
$2\eta^2L^2\leq\eta\mu/2$, and $\eta\mu\leq1/4$.
Induction bounds the squared distance by
$\max\{e_0^2,3b^2/\mu^2\}\leq r^2$.
Summing the geometric recursion gives
$d(z_T,x_\star)^2\leq(1-\eta\mu)^T e_0^2+3b^2/\mu^2$;
taking square roots completes the proof.
\end{proof}

\begin{proof}[{Proof of Theorem~\ref{thm:local}}]
Work on the single event
\eqref{eq:uniform}.
Lemma~\ref{lem:geometry} implies \eqref{eq:regularity} with
$d_0=G_{m_U}$ and $b=2\bar\beta_\delta+t_U$.
Since $r\leq1/2$, the whole phase ball lies in $\|z\|\leq3/2$.
Also $\kappa\leq M$ implies $\mu\leq L$.
Proposition~\ref{prop:local-contraction} proves the assertion simultaneously
for every qualifying starting point and every iteration count.
\end{proof}

\subsection{Proofs of Theorem~\ref{thm:assembly} and Corollary~\ref{cor:end-to-end}}
\label{app:initialization}\label{app:assembly}
\begin{lemma}[Quantitative spectral gap and direction]\label{lem:spectral}
Let $w_c(y)=\min\{\max(y,0),c\}$, $c>0$, and
$\widehat M_D=m_D^{-1}\sum_{i\in D}w_c(y_i)a_i a_i^*$.
Its population matrix has the form
$M_D=\alpha_c I+\gamma_c x_\star x_\star^*$, with gap
\eqref{eq:spectral-gap}. For
\begin{equation}
 t_D=Cc\left(\sqrt{\frac{n+\log(C/\zeta)}{m_D}}
                 +\frac{n+\log(C/\zeta)}{m_D}\right),
 \label{eq:direction-deviation}
\end{equation}
$\|\widehat M_D-M_D\|_{\rm op}\leq t_D$ with probability at least
$1-\zeta$. If $t_D\leq\gamma_c/4$, a unit leading eigenvector $v_0$ obeys
\[
 \omega:=\sqrt{1-|v_0^*x_\star|^2}\leq2t_D/\gamma_c,\qquad
 d(v_0,x_\star)\leq\sqrt2\,\omega .
\]
\end{lemma}
\begin{proof}
Let $g_c(s)=\mathbb E_\varepsilon w_c(s+\varepsilon)$.
Conditioning on $S=|a^*x_\star|^2$, independence of the orthogonal
Gaussian component gives
$\alpha_c=\mathbb E g_c(S)$ and
$\gamma_c=\mathbb E[(S-1)g_c(S)]$.
The bounded function $g_c$ has derivative
$g_c'(s)=F(c-s)-F(-s)$. Integration by parts against the exponential density
gives $\gamma_c=\mathbb E[Sg_c'(S)]$; both boundary terms
$s {\mathrm{e}}^{-s}g_c(s)$ vanish. For $s\in[b_c,2b_c]$, the interval $[-s,c-s]$
contains $[-b_c,b_c]$. On that latter interval,
$f(t)\geq\kappa-\ell b_c\geq\kappa/2$.
Thus $g_c'(s)\geq\kappa b_c$ there and
\[
 \gamma_c\geq\kappa b_c\int_{b_c}^{2b_c}s {\mathrm{e}}^{-s}\,ds
           \geq\kappa b_c^3{\mathrm{e}}^{-2b_c}>0.
\]

For fixed unit $v$, the quadratic form summand satisfies
$|w_c(y)|\,|a^*v|^2\leq c|a^*v|^2$ and hence has $k$th moment at most
$c^k k!$. {As in Lemma~\ref{lem:uniform}, use a deterministic $1/4$-net
$\mathcal N$ with $|\mathcal N|\le9^{2n}$. For
$E=\widehat M_D-M_c$, scalar Bernstein gives
\[
\Pr(\|E\|_{\rm op}>2t)
\le 2\,9^{2n}\exp[-m_D\min(t^2/c^2,t/c)/C].
\]
Taking $t$ of the order in \eqref{eq:direction-deviation} yields the stated probability.} For a Hermitian matrix $E$, such a net
satisfies $\|E\|_{\rm op}\leq2\max_v|v^*Ev|$, by approximating its
extremal unit vector and bounding the error by
$2(1/4)\|E\|_{\rm op}$. 

{Let $\widehat\lambda$ be the leading empirical eigenvalue and
$P_\perp=I-x_\star x_\star^*$. Since
$M_c=\alpha_c I+\gamma_c x_\star x_\star^*$,
\[
(\widehat\lambda-\alpha_c)P_\perp v_0
=P_\perp(\widehat M_D-M_c)v_0.
\]
The bounds $\widehat\lambda\ge\alpha_c+\gamma_c-t_D$ and
$\|\widehat M_D-M_c\|_{\rm op}\le t_D$ imply
$(\gamma_c-t_D)\omega\le t_D$, giving the angle bound.} The phase-distance formula
$d(v_0,x_\star)^2=2-2\sqrt{1-\omega^2}\leq2\omega^2$ completes the proof.
\end{proof}

\begin{lemma}[Radial calibration and second-order direction error]
\label{lem:radial}
Let $v$ be a unit vector independent of $V$, and
$\omega=\sqrt{1-|v^*x_\star|^2}$. Put
\begin{align}
 t_V&=C\left(\sqrt{\frac{\log(C/\zeta)}{m_V}}
                        +\frac{\log(C/\zeta)}{m_V}\right),&
 a_0&=\min\{1/2,\kappa/(24\ell)\},\label{eq:radial-deviation}\\
 q_v&=\frac4\kappa
     [\bar\beta_\delta+(M+2\ell)\omega^2+t_V].&&
 \label{eq:radial-radius}
\end{align}
If $0<\delta\leq\min\{1,\kappa/(2\ell)\}$,
$\omega\leq\kappa/(16\sqrt3\ell)$, and $q_v\leq a_0$,
then, conditionally on $v$, with probability at least $1-\zeta$, the
minimizer $\widehat s$ of \eqref{eq:radial-init} is unique and
\[
 |\widehat s-1|\leq q_v,\qquad
 d(\sqrt{\widehat s}\,v,x_\star)\leq\sqrt2\,\omega+q_v.
\]
The conditional assertion applies to each $v$ satisfying the conditions.
\end{lemma}
\begin{proof}
Write $b_a=|a^*v|^2$, $u_a=|a^*x_\star|^2$ and define the population
and empirical radial derivatives
\[
 H(s)=\mathbb E[m_\delta(sb_a-u_a)b_a],\qquad
 \widehat H(s)=-\frac1{m_V}\sum_{i\in V}
         \psi_{\tau,\delta}(y_i-sb_i)b_i .
\]
Both are well defined by bounded scores, regardless of the raw risk.
Gaussian moments give
\begin{equation}
 \mathbb E b_a^k=k!,\quad
 \mathbb E[(b_a-u_a)b_a]=\omega^2,\quad
 \mathbb E[(b_a-u_a)^2b_a]=4\omega^2,\quad
 \mathbb E(b_a-u_a)^2=2\omega^2 .
 \label{eq:radial-moments}
\end{equation}
For completeness, rotate $x_\star=\sqrt{1-\omega^2}\,v+\omega w$
with $w\perp v$. Conditional on $b_a$, the first two moments of $u_a$ are
$(1-\omega^2)b_a+\omega^2$ and
$(1-\omega^2)^2b_a^2+4(1-\omega^2)\omega^2b_a+2\omega^4$.
Substitution and $\mathbb E b_a^k=k!$ prove the mixed identities.

Taylor's formula for $m_\delta$ now gives
\[
 |H(1)|\leq
 |\beta_\delta|+M\omega^2+\tfrac{\ell}{2}(4\omega^2)
 \leq B_0:=\bar\beta_\delta+(M+2\ell)\omega^2 .
\]
Also, differentiating under expectation is justified by $f_\delta\leq M$,
and Cauchy--Schwarz gives
\begin{align*}
 H'(s)&=\mathbb E[f_\delta(sb_a-u_a)b_a^2]\\
 &\geq2f_\delta(0)-\ell\{
       |s-1|\mathbb E b_a^3+\mathbb E|b_a-u_a|b_a^2\}\\
 &\geq\kappa-\ell(6|s-1|+4\sqrt3\,\omega)\geq\kappa/2
 \quad\text{for }|s-1|\leq a_0 .
\end{align*}
At each of the two points $1\pm q_v$, the summand in $\widehat H$ is
{bounded in absolute value by $b_i\sim\operatorname{Exp}(1)$.
Conditionally on $v$, apply scalar Bernstein at the two endpoints and
combine their failure probabilities. With probability at least $1-\zeta$,
\[
|\widehat H_v(1+q_v)-H_v(1+q_v)|\le t_V,\qquad
|\widehat H_v(1-q_v)-H_v(1-q_v)|\le t_V.
\]}
At these endpoints the population derivative has the corresponding sign
and magnitude at least $(\kappa/2)q_v-B_0=B_0+2t_V$.
The empirical derivatives consequently have opposite signs.

Almost surely $b_i>0$ and
$\widehat H'(s)=m_V^{-1}\sum_iK_\delta(y_i-sb_i)b_i^2>0$.
{The radial objective $s\mapsto m_V^{-1}\sum_{i\in V}\rho_{\tau,\delta}(y_i-sb_i)$ is strictly convex and coercive on $[0,\infty)$}
because $\tau<1$ and its large-$s$ slope tends to
$(1-\tau)m_V^{-1}\sum_i b_i>0$.
It has a unique root of $\widehat H$ between the positive endpoints
$1-q_v$ and $1+q_v$, which is its minimizer.
Finally $|\sqrt{\widehat s}-1|\leq|\widehat s-1|$,
and the triangle inequality gives the asserted phase error.
\end{proof}

We now assemble the initialization and refinement bounds. Evaluate $t_D,t_V,t_U$ in
\eqref{eq:direction-deviation}, \eqref{eq:radial-deviation}, and
\eqref{eq:deviation} with failure argument $\zeta/3$.
Define deterministic quantities
\[
 d_D=\frac{2t_D}{\gamma_c},\qquad
 q=\frac4\kappa[\bar\beta_\delta+(M+2\ell)d_D^2+t_V],
 \qquad b=2\bar\beta_\delta+t_U .
\]
\begin{theorem}[Finite-sample assembly]\label{thm:assembly}
Under Assumption~\ref{ass:noise}, fix $0<\zeta<1/4$ and independent splits $D,V,U$,
fixed $c>0$, $0<\delta\leq\min\{1,\kappa/(2\ell)\}$, and
$0<\eta\leq\mu/(4L^2)$. Sufficient conditions are
\begin{equation}
 \begin{gathered}
 t_D\leq\gamma_c/4,\qquad d_D\leq\kappa/(16\sqrt3\ell),
 \qquad q\leq a_0,\\
 \sqrt2\,d_D+q\leq r,\qquad \sqrt3\,b/\mu\leq r .
 \end{gathered}
 \label{eq:end-conditions}
\end{equation}
With probability at least $1-\zeta$, the exact spectral--radial
initializer and all subsequent updates satisfy
\[
 d(z_T,x_\star)\leq(1-\eta\mu)^{T/2}(\sqrt2\,d_D+q)
                         +\sqrt3\,b/\mu\quad(T\geq0).
\]
\end{theorem}
\begin{proof}
On the spectral event of Lemma~\ref{lem:spectral},
$\omega\leq d_D$. Conditional on any such direction, the radial event
of Lemma~\ref{lem:radial} fails with probability at most $\zeta/3$.
Its radius $q_v$ is bounded by $q$; hence $d(z_0,x_\star)\leq r$.
Integrating the conditional failure probability and intersecting with
the uniform update event costs at most $\zeta$ altogether.
{The last condition gives $3b^2/\mu^2\le r^2$.
Writing $e_t=d(z_t,x_\star)$, Proposition~\ref{prop:local-contraction}
therefore yields
\[
e_{t+1}^2\le(1-\eta\mu)e_t^2+3\eta b^2/\mu
\le(1-\eta\mu)r^2+\eta\mu r^2=r^2
\quad\text{whenever }e_t\le r.
\]
Starting from the initializer above proves invariance by induction.}
\end{proof}

\begin{proof}[{Proof of Corollary~\ref{cor:end-to-end}}]
Hold $\kappa,M,\ell,c,p$ fixed.
The spectral gap in
\eqref{eq:spectral-gap} is then a fixed positive number.
Let $h_N=n\log(N/\zeta)/N$ and $\delta=N^{-1/2}$.
When $N\geq C_\star n\log(N/\zeta)$, increasing $C_\star$ if necessary
ensures $\delta\leq\min\{1,\kappa/(2\ell)\}$, $n\leq N$ and
$\log(1/\zeta)\leq N$. Since $m_J\geq pN$,
\[
 t_D=O(c[\sqrt{h_N}+h_N]),\qquad
 t_V=O(\sqrt{h_N}+h_N),\qquad
 \Lambda_U=O(n\log(N/\zeta)).
\]
The last relation follows by bounding
$n+\log(m_U/\zeta)\leq C N$ in the logarithm of \eqref{eq:deviation}.
Also
$\bar\beta_\delta=\ell\log(3\sqrt N)/(2N)+1/(4N)$.
All quantities on the left of \eqref{eq:end-conditions}, apart from their
fixed positive denominators, can therefore be made small enough by
choosing $C_\star$ sufficiently large.
Theorem~\ref{thm:assembly} proves the corollary and explicitly counts the
direction and radial observations.
\end{proof}

\subsection{Proofs of Theorems~\ref{thm:main} and~\ref{thm:local-density}}
\label{app:local-density}
{We first establish the score bounds for Theorem~\ref{thm:local-density},
then combine them with the initialization and refinement bounds.} Write $P_\varepsilon$ for the noise probability
measure. Its restriction near $[-R,R]$ has the stated Lipschitz density;
elsewhere it need not be absolutely continuous. Keep
\[
 F_\delta(s)=\int H_\delta(s-u)\,dP_\varepsilon(u),\qquad
 f_\delta(s)=\int K_\delta(s-u)\,dP_\varepsilon(u),\qquad
 m_\delta(s)=F_\delta(s)-\tau.
\]
For fixed $\delta>0$, these integrals are smooth as needed and
$0\leq f_\delta\leq1/(2\delta)$ globally, since $K_\delta$ is a bounded
smooth density. {This bound justifies differentiation under expectation for each fixed bandwidth.}

\begin{lemma}[Effective score regularity]\label{lem:local-score}
Under the assumptions and bandwidth restriction of
Theorem~\ref{thm:local-density}, for every $s\in\mathbb R$,
\begin{align}
 f_\delta(0)&\geq\kappa/2,&
 |\beta_\delta|&\leq\bar\beta_{\delta,R},\label{eq:local-origin}\\
 |m_\delta(s)-\beta_\delta|&\leq M_R|s|,&&\label{eq:local-linear}\\
 |m_\delta(s)-\beta_\delta-f_\delta(0)s|
       &\leq\tfrac12\ell_Rs^2,&&\label{eq:local-quadratic}\\
 f_\delta(s)&\geq f_\delta(0)-\ell_R|s|.&&\label{eq:local-lower-slope}
\end{align}

\end{lemma}
\begin{proof}
For $|s|\leq R/2$, split the convolution into $|u|\leq R$ and $|u|>R$.
The local part is bounded by $M$, whereas in the second part
$|s-u|\geq R/2$. The kernel satisfies, for $v\ne0$,
\[
 K_\delta(v)\leq\frac{\delta^2}{2|v|^3},\qquad
 |K_\delta'(v)|\leq\frac{3\delta^2}{2|v|^4}.
\]
Since the tail is a subprobability measure and $\delta\leq R/2$,
\begin{equation}
 \sup_{|s|\leq R/2}f_\delta(s)
 \leq M+\frac{4\delta^2}{R^3}\leq M+\frac1R=:\overline M.
 \label{eq:local-density-upper}
\end{equation}
For the derivative of the local part, integration by parts is valid because
a Lipschitz function is absolutely continuous:
\begin{align*}
 \int_{-R}^R K_\delta'(s-u)f(u)\,du
 &=K_\delta(s+R)f(-R)-K_\delta(s-R)f(R)\\
 &\quad+\int_{-R}^R K_\delta(s-u)f'(u)\,du .
\end{align*}
The integral is bounded by $\ell$ in absolute value.
The two boundary terms total at most $8M\delta^2/R^3$.
Differentiating the tail convolution costs at most $24\delta^2/R^4$.
Thus
\begin{equation}
 \sup_{|s|\leq R/2}|f_\delta'(s)|
 \leq\ell+\frac{8M\delta^2}{R^3}+\frac{24\delta^2}{R^4}
 \leq\ell+\frac{2M}{R}+\frac6{R^2}=:\overline\ell .
 \label{eq:local-density-lip}
\end{equation}

At zero, nonnegativity of the tail and $f(u)\geq\kappa-\ell|u|$ locally give
\[
 f_\delta(0)\geq
 \kappa\int_{-R}^R K_\delta(u)\,du-\ell\int_{-R}^R|u|K_\delta(u)\,du
 \geq\frac{\kappa R}{\sqrt{R^2+\delta^2}}-\ell\delta
 \geq\kappa(2/\sqrt5-1/4)>\kappa/2 .
\]

To bound the bias, use the absence of an atom at zero and decompose
\[
 \beta_\delta=
 \int_0^R R_\delta(u)[f(u)-f(-u)]\,du
 +\int_{|u|>R}
   [H_\delta(-u)-\mathbf1\{u\leq0\}]\,dP_\varepsilon(u).
\]
The tail term has magnitude at most $\delta^2/(4R^2)$.
The local term is bounded by $2\ell\int_0^R uR_\delta(u)\,du$, where
\[
 \int_0^R uR_\delta(u)\,du
 =\frac{R^2-R\sqrt{R^2+\delta^2}
                  +\delta^2\operatorname{arsinh}(R/\delta)}4
 \leq\frac{\delta^2}{4}\log(3R/\delta).
\]
This proves \eqref{eq:local-origin}.

For $|s|\leq R/2$, integrating
\eqref{eq:local-density-upper} and \eqref{eq:local-density-lip} gives
\eqref{eq:local-linear}--\eqref{eq:local-lower-slope}, because
$\overline M\leq M_R$ and $\overline\ell\leq\ell_R$.
For $|s|>R/2$, boundedness of a cdf instead gives
$|m_\delta(s)-\beta_\delta|=|F_\delta(s)-F_\delta(0)|\leq1
\leq2|s|/R$. Moreover,
\begin{align*}
 |m_\delta(s)-\beta_\delta-f_\delta(0)s|
 &\leq1+\overline M|s|\\
 &\leq(4/R^2+2\overline M/R)s^2\leq\tfrac12\ell_Rs^2.
\end{align*}
Finally $f_\delta(s)\geq0$ and
$\ell_R|s|\geq\ell_RR/2\geq\overline M\geq f_\delta(0)$.
This proves the global one-sided lower bound
\eqref{eq:local-lower-slope} and completes the proof.
\end{proof}

\begin{proof}[Proof of Theorem~\ref{thm:local-density}]
The identities defining the population score remain valid for the noise
{measure $P_\varepsilon$ by integration of the bounded score.} Centered risk is still finite and identified, since the density
is positive on a neighborhood of zero.

In Lemma~\ref{lem:geometry}, the only uses of global noise regularity were:
a lower bound on $f_\delta(0)$, a quadratic Taylor remainder for $m_\delta$,
and a linear bound on $m_\delta(s)-m_\delta(0)$.
These are exactly \eqref{eq:local-origin}--\eqref{eq:local-quadratic}.
Consequently its proof, including the Gaussian moment constants, applies with
\[
 r_R=\min\{1/2,\kappa/(432\ell_R)\},\qquad
 \mu=\kappa/4,\qquad L_R=8M_R,\qquad
 b_R=2\bar\beta_{\delta,R}+t_U .
\]
Lemma~\ref{lem:uniform} needs only independent pairs, Gaussian sensing,
bounded scores, and the deterministic score derivative bound
$1/(2\delta)$. It is unchanged by atoms or irregular densities away from
zero. The deterministic recursion therefore proves the local recovery
statement with $0<\eta\leq\mu/(4L_R^2)$.

For the spectral initializer, $g_c(s)=\mathbb E w_c(s+\varepsilon)$ is
bounded and Lipschitz even for a mixed noise law. Its derivative is
$F(c-s)-F(-s)$ for almost every $s$. Integration against the continuous
exponential density and integration by parts are therefore still valid.
For $s\in[b_{c,R},2b_{c,R}]$, the interval $[-s,c-s]$ contains
$[-b_{c,R},b_{c,R}]\subset[-R,R]$, on which $f\geq\kappa/2$.
Thus
\[
 \gamma_c=\mathbb E\{S[F(c-S)-F(-S)]\}
       \geq\kappa b_{c,R}^3{\mathrm{e}}^{-2b_{c,R}}>0.
\]
{The matrix concentration and eigenspace bounds now follow from Lemma~\ref{lem:spectral}.}

For radial calibration, \eqref{eq:local-quadratic} and the same mixed
Gaussian moments give
\[
 |H(1)|\leq\bar\beta_{\delta,R}+(M_R+2\ell_R)\omega^2 .
\]
{The one-sided bound \eqref{eq:local-lower-slope} gives the slope estimate}
\[
 H'(s)\geq2f_\delta(0)
       -\ell_R(6|s-1|+4\sqrt3\,\omega)
       \geq\kappa-\ell_R(6|s-1|+4\sqrt3\,\omega).
\]
Differentiation is justified by the global bound
$f_\delta\leq1/(2\delta)$ and $\mathbb E b_a^2=2$ for each fixed bandwidth.
Hence the radial conditions become
$\omega\leq\kappa/(16\sqrt3\ell_R)$ and
$q_v\leq\min\{1/2,\kappa/(24\ell_R)\}$, with the stated substitutions in
$q_v$. Endpoint concentration, strict convexity, and coercivity require
only bounded scores and positive $K_\delta$, so the rest of the radial
proof is unchanged. The three events now assemble exactly as in
Theorem~\ref{thm:assembly}, with total failure probability at most $\zeta$.

For fixed $\kappa,M,\ell,R,c$ and split fractions, the effective constants
and gap are fixed positive numbers. With $\delta=N^{-1/2}$,
\[
 \bar\beta_{\delta,R}
 =\frac{\ell\log(3R\sqrt N)}{2N}+\frac{1}{4R^2N}.
\]
Increasing the constant in $N\geq C_\star n\log(N/\zeta)$ ensures the new
bandwidth restriction and all five basin conditions.
For example the resulting all-iteration bound is
\begin{equation}
 d(z_T,x_\star)\leq r_R(1-\eta\mu)^{T/2}
 +\frac{C}{\kappa}\left[
 \sqrt{\frac{n\log(N/\zeta)}{N}}+\frac{n\log(N/\zeta)}{N}
 +\frac{\ell\log(3R\sqrt N)+R^{-2}}{N}\right],
 \label{eq:local-end-to-end-rate}
\end{equation}
where $C$ may depend on the fixed split fractions and $C_\star$ also on
the local regularity and clipping parameters.
\end{proof}

\par\begingroup\begin{proof}[Proof of Theorem~\ref{thm:main}]
For fixed model regularity and split fractions, the preceding local-density
assembly with $\delta=N^{-1/2}$ gives \eqref{eq:main-rate}. Choosing
$T$ as in the main theorem bounds its optimization term and completes the proof.
\end{proof}\par\endgroup

{If $f$ is twice continuously differentiable near zero}, the proof of the sharp expansion in
Proposition~\ref{prop:bias} uses only the local integral above; its tail
is still $O(\delta^2)$. Thus its leading coefficient is unchanged.
For the population displacement, let
$H(s)=\mathbb E[m_\delta((s-1)S)S]$ as before.
The scalar bounds give
$|H(s)-\beta_\delta-2f_\delta(0)(s-1)|
\leq3\ell_R(s-1)^2$ and
$H'(s)\geq\kappa-6\ell_R|s-1|$.
Also
\[
 |f_\delta(0)-f(0)|
 \leq\ell\delta+\frac{M\delta^2}{2R^2}
                    +\frac{\delta^2}{2R^3}=O(\delta).
\]
The same root argument proves Corollary~\ref{cor:displacement}.
For signal norm $\rho$, the local interval transforms as
$\widetilde R=R/\rho^2$; the effective constants obey
$\widetilde M_{\widetilde R}=\rho^2M_R$ and
$\widetilde\ell_{\widetilde R}=\rho^4\ell_R$.
Thus the scale conversion and the numerical-error certificates extend
with the same substitutions.

{\paragraph{Example: a mixed noise law.}
The noise law}
\[
 P_\varepsilon=
 0.6\,\operatorname{Unif}[-1,1]+0.1\,\delta_{-2}+0.3\,\delta_2
\]
has $F(0)=0.4$ and density $0.3$ on a neighborhood of
$[-1/2,1/2]$, but no global density. Here $\delta_u$ denotes a point mass,
not the smoothing bandwidth. The theorem applies with $R=1/2$,
$\kappa=M=0.3$, and any positive Lipschitz upper bound $\ell$.
Replacing each point mass at $\pm2$ by
$\sum_{k\geq1}2^{-k}\delta_{\pm2^k}$ preserves that quantile and local
density while making $\mathbb E|\varepsilon|=\infty$.
{In both constructions the observations are sampled independently from
the specified noise law.}

\subsection{Proof of Theorem~\ref{thm:lower}}
\label{app:lower}
\begin{proof}[Proof of Theorem~\ref{thm:lower}]
{Let $e_1=(1,0,\ldots,0)^*$ and let $P_x$ be the joint law of one sensing vector and response.}
The sensing distribution is the same under every parameter.
Conditional on $a$, the response laws are Cauchy distributions with
common scale $\sigma$ and a location difference
$|a^*x|^2-|a^*x'|^2$; the shift fixing the $\tau$ quantile cancels.
The equal-scale Cauchy divergence formula
\citep{chyzak2019cauchy} and $\log(1+t)\leq t$ imply, for unit signals,
\begin{align}
 {\rm KL}(P_x^{\otimes N},P_{x'}^{\otimes N})
 &\leq\frac{N}{4\sigma^2}
       \mathbb E(|a^*x|^2-|a^*x'|^2)^2\\
 &=\frac{N}{2\sigma^2}(1-|x^*x'|^2).
 \label{eq:kl-intensity}
\end{align}

Put $d_1=n-1\geq32$. Greedily packing the binary cube
$\{-1,1\}^{d_1}$ with Hamming distance greater than
$\lfloor d_1/8\rfloor$ yields $M_0$ words with
\[
 \log M_0\geq d_1[\log2-h(1/8)]>0.3d_1,\qquad
 h(t)=-t\log t-(1-t)\log(1-t).
\]
Indeed each greedy deletion removes at most
$\sum_{j\leq d_1/8}\binom{d_1}{j}\leq\exp[d_1h(1/8)]$ words.
The binomial bound follows, for $p=1/8$, by multiplying the sum by
$p^{pd_1}(1-p)^{(1-p)d_1}$ and bounding it by
$\sum_j\binom{d_1}{j}p^j(1-p)^{d_1-j}=1$.
Normalize each retained word to a unit vector $v_j$ and set
\[
 r_1=\frac1{10}\min\{r_0,\sigma\sqrt{d_1/N}\},\qquad
 x_j=(\sqrt{1-r_1^2},r_1v_j)\in\mathbb R^n\subset\mathbb C^n .
\]
Then $d(x_j,e_1)\leq\sqrt2 r_1\leq r_0$.
All pairwise real inner products are at least $1-2r_1^2>0$, so phase
distance equals ordinary Euclidean distance between these signals.
The Hamming separation gives
$d(x_j,x_k)\geq r_1/\sqrt2$ for $j\ne k$.
By \eqref{eq:kl-intensity} with $x'=e_1$,
\[
 \frac1{M_0}\sum_j {\rm KL}(P_{x_j}^{\otimes N},P_{e_1}^{\otimes N})
 \leq\frac{Nr_1^2}{2\sigma^2}\leq0.005d_1 .
\]

To state the information step explicitly, choose the index $J$ uniformly
and let $Z$ contain all observed pairs.
Its mutual information satisfies
$I(J;Z)\leq M_0^{-1}\sum_j{\rm KL}(P_{x_j}^{\otimes N},Q)$ for any
reference law $Q$: subtracting $I(J;Z)$ leaves the nonnegative divergence
of the mixture from $Q$. For any decoder with error probability $p_e$,
conditioning also on its error indicator gives
{$\mathrm{Ent}(J\mid Z)\leq\log2+p_e\log M_0$, where $\mathrm{Ent}$ denotes Shannon entropy.}
Hence
\[
 p_e\geq1-\frac{0.005d_1+\log2}{0.3d_1}>\frac12 .
\]
This is the usual finite-set Fano inequality, with its constants made explicit.

Decode any estimator $\widehat x$ by its nearest packed phase orbit.
If $d(\widehat x,x_J)<r_1/(2\sqrt2)$, the triangle inequality forces
correct decoding. Thus the average, and hence maximal, probability of
error at least $r_1/(2\sqrt2)$ exceeds $1/2$.
Taking $c_0=1/(20\sqrt2)$ proves \eqref{eq:lower}.
Finally, the shifted Cauchy cdf gives $F_\varepsilon(0)=\tau$ and
$f_\varepsilon(0)=1/[\pi\sigma(1+\tan^2\{\pi(\tau-1/2)\})]
=\sin^2(\pi\tau)/(\pi\sigma)$.
The same probability bound also implies an expected-distance lower bound
of one half the displayed threshold.
\end{proof}

\section{Numerical Guarantees}
\label{app:numerics}

\subsection{Proofs of Proposition~\ref{prop:inexact} and Lemma~\ref{lem:radial-solver}}
For a unit direction $v$ independent of $V$, let $\widehat H_v$ be the
empirical radial derivative in Lemma~\ref{lem:radial}. Its constrained
first-order residual is
\begin{equation}
 {\cal R}_v(s)=
 \begin{cases}
 |\widehat H_v(s)|,&s>0,\\
 \max\{0,-\widehat H_v(0)\},&s=0 .
 \end{cases}
 \label{eq:radial-kkt}
\end{equation}
The boundary case matters: a constrained minimizer at zero need not have
zero derivative.

\begin{proposition}[Certified inexact recovery]
\label{prop:inexact}
Fix deterministic budgets
$\epsilon_{\rm eig},\epsilon_{\rm rad},\epsilon_{\rm grad}\geq0$.
The unit direction $\widetilde v$ must depend only on $D$ and, if used,
randomness independent of all three samples. Suppose the solver outputs
satisfy, almost surely,
\begin{equation}
 \lambda_1(\widehat M_D)-\widetilde v^*\widehat M_D\widetilde v
       \leq\epsilon_{\rm eig},\qquad
 \widetilde s\geq0,\qquad {\cal R}_{\widetilde v}(\widetilde s)
       \leq\epsilon_{\rm rad}.
 \label{eq:numerical-certificates}
\end{equation}
Start from $\widetilde z_0=\sqrt{\widetilde s}\,\widetilde v$ and assume
every computed update direction differs from $G_{m_U}$ at that iterate
by at most $\epsilon_{\rm grad}$. Define
\begin{align}
 \widetilde d_D&=\frac{2t_D}{\gamma_c}
                      +\sqrt{\frac{2\epsilon_{\rm eig}}{\gamma_c}},&
 \widetilde b&=2\bar\beta_\delta+t_U+\epsilon_{\rm grad},\nonumber\\
 \widetilde q&=\frac4\kappa[
 \bar\beta_\delta+(M+2\ell)\widetilde d_D^2+t_V+\epsilon_{\rm rad}].
 &&\label{eq:inexact-radii}
\end{align}
Under the assumptions of Theorem~\ref{thm:assembly}, with $d_D,q,b$
replaced by $\widetilde d_D,\widetilde q,\widetilde b$ in its five
conditions, with probability at least $1-\zeta$,
\begin{equation}
 d(\widetilde z_T,x_\star)
 \leq(1-\eta\mu)^{T/2}(\sqrt2\,\widetilde d_D+\widetilde q)
                                  +\sqrt3\,\widetilde b/\mu
 \quad(T\geq0).
 \label{eq:inexact-recovery}
\end{equation}
The conclusion also holds with all local-density substitutions of
Theorem~\ref{thm:local-density}.
\end{proposition}
\begin{proof}
For $n\geq2$, on the spectral event the empirical eigengap is at least
$\gamma_c-2t_D\geq\gamma_c/2$.
Expansion in the empirical eigenbasis bounds the sine angle of
$\widetilde v$ from an exact leading direction by
$\sqrt{2\epsilon_{\rm eig}/\gamma_c}$.
For rank-one unit projectors the operator distance equals the sine angle;
its triangle inequality therefore gives
$\omega=\sqrt{1-|\widetilde v^*x_\star|^2}\leq\widetilde d_D$.
For $n=1$ the direction error is zero, so this bound is automatic.

Conditional on $\widetilde v$, the two endpoints $1\pm\widetilde q$
are deterministic and radial Bernstein concentration remains valid.
Their empirical derivative magnitudes are at least
\[
 \frac{\kappa\widetilde q}{2}
       -[\bar\beta_\delta+(M+2\ell)\omega^2]-t_V
 \geq\bar\beta_\delta+(M+2\ell)\widetilde d_D^2+t_V
                                      +2\epsilon_{\rm rad}
 >\epsilon_{\rm rad},
\]
with opposite signs. Since $1-\widetilde q\geq1/2$ and
$\widehat H_{\widetilde v}$ is increasing, the residual condition excludes
$\widetilde s=0$ and all points outside these endpoints.
Thus $|\widetilde s-1|\leq\widetilde q$ and
$d(\widetilde z_0,x_\star)\leq\sqrt2\,\widetilde d_D+\widetilde q$.
The gradient error changes the two regularity inequalities by at most
$\epsilon_{\rm grad}e$ and $\epsilon_{\rm grad}$, respectively.
The same deterministic recursion, intersected with the three statistical
events, gives \eqref{eq:inexact-recovery}.
The local-density proof uses only the scalar inequalities already proved
in Lemma~\ref{lem:local-score}, so the substitutions remain valid.
\end{proof}

A fixed eigensolver iteration count is not a certificate. Neither is a small
eigenvector residual alone: for $\widehat M=\operatorname{diag}(2,1)$,
$v=(0,1)^*$ has zero eigenvector residual but Rayleigh deficit one.
One sufficient computable upper bound is obtained from a unitary basis $Q$:
with $B=Q^*\widehat M_DQ$,
\[
 U_Q=\max_j\left(B_{jj}+\sum_{k\ne j}|B_{jk}|\right)
       \geq\lambda_1(\widehat M_D).
\]
Indeed, apply the eigenvector equation of $B$ at a coordinate of largest
modulus. Checking $U_Q-\widetilde v^*\widehat M_D\widetilde v
\leq\epsilon_{\rm eig}$ therefore suffices. A numerically near-eigenbasis
can make this upper bound tight. {The certificates are stated in exact arithmetic; a floating-point
implementation includes roundoff in its error budget.}

\begin{lemma}[Data-computable radial calibration]\label{lem:radial-solver}
For any finite real responses, $b_i=|a_i^*v|^2>0$, $\delta>0$,
and $0<\tau<1$, the constrained radial problem has a unique minimizer.
For every $\epsilon_{\rm rad}>0$, it can be solved to residual
\eqref{eq:radial-kkt} at most $\epsilon_{\rm rad}$ in finitely many
scalar evaluations, without knowing $x_\star$, its norm, or the proof basin.
\end{lemma}
\begin{proof}
The strictly increasing derivative $\widehat H_v$ satisfies
\[
 0<\widehat H_v'(s)\leq
 \widehat L_V:=\frac1{2\delta m_V}\sum_{i\in V}b_i^2,\qquad
 \lim_{s\to\infty}\widehat H_v(s)
       =(1-\tau)m_V^{-1}\sum_i b_i>0 .
\]
If $\widehat H_v(0)\geq0$, return zero, whose constrained residual is zero.
Otherwise the unique minimizer is the positive root. The score vanishes at
\[
 u_\tau=\frac{\delta(1-2\tau)}{2\sqrt{\tau(1-\tau)}} .
\]
Consequently the finite, observable upper endpoint
\[
 S_V=1+\max\left\{0,\max_{i\in V}\frac{y_i-u_\tau}{b_i}\right\}
\]
has $y_i-S_Vb_i<u_\tau$ for all $i$ and hence
$\widehat H_v(S_V)>0$. Bisection on $[0,S_V]$ preserves the root bracket.
After $k$ refinements its midpoint $s_k$ satisfies
$|\widehat H_v(s_k)|\leq\widehat L_VS_V\,2^{-k-1}$.
Thus $k\geq\lceil\log_2^+(\widehat L_VS_V/\epsilon_{\rm rad})\rceil$
suffices, where $\log_2^+(u)=\max\{0,\log_2 u\}$.
If an evaluated point has zero derivative, return it immediately.
All quantities are finite for the stated inputs.
\end{proof}
{Gaussian sensing and independence of $v$ from $V$ give $b_i>0$ almost
surely. An alternative bracket is obtained by doubling a positive trial
endpoint until the derivative becomes positive.}

\subsection{Proof of Corollary~\ref{cor:finite-computation}}
\begin{corollary}[A finite-iteration statistical schedule]
\label{cor:finite-computation}
Fix the regularity parameters, clipping level, and split fractions as in
Corollary~\ref{cor:end-to-end}, or its local-density extension.
For sufficiently large $N\geq C_\star n\log(N/\zeta)$, use
\begin{equation}
 \delta=N^{-1/2},\quad
 \epsilon_{\rm eig}\leq N^{-1},\quad
 \epsilon_{\rm rad},\epsilon_{\rm grad}\leq N^{-1/2},\quad
 T=\left\lceil\frac{\log[N\max\{1,\kappa\}^2]}{\eta\mu}\right\rceil ,
 \label{eq:finite-schedule}
\end{equation}
with fixed admissible $\eta$. If the certificates in
Proposition~\ref{prop:inexact} hold, with probability at least $1-\zeta$
the output obeys
\begin{equation}
 d(\widetilde z_T,x_\star)\leq\frac{C}{\kappa}
 \left[\sqrt{\frac{n\log(N/\zeta)}{N}}+
       \frac{n\log(N/\zeta)}{N}+B_N\right],
 \label{eq:computed-rate}
\end{equation}
where $B_N=[\ell\log(3\sqrt N)+1]/N$ in the global-density case and
$B_N=[\ell\log(3R\sqrt N)+R^{-2}]/N$ in the local-density case.
Here $C$ may depend on the fixed split fractions, and $C_\star$ also on
the fixed model and tuning parameters.
\end{corollary}
\begin{proof}
The positive spectral gap is fixed.
The additional direction error is $O(N^{-1/2})$ and the two other
numerical tolerances are $O(N^{-1/2})$.
As in Appendix~\ref{app:assembly}, increasing $C_\star$ makes all five
inexact basin conditions hold. Moreover
$(1-\eta\mu)^{T/2}\leq[\max\{1,\kappa\}\sqrt N]^{-1}$.
The initial error is at most the applicable basin radius, which is at
most $1/2$. Its optimization contribution is therefore at most
$1/(\kappa\sqrt N)$, absorbed by the leading term in
\eqref{eq:computed-rate}. The gradient tolerance contributes at most
$4\sqrt3/(\kappa\sqrt N)$ and is absorbed in the same way.
The remaining terms follow from the same concentration and bias bounds.
\end{proof}

\par\begingroup
Appendix~\ref{app:theory-protocol} collects the experimental protocol
for this numerical specification, including data generation, fixed tuning,
and certificate reporting. It distinguishes a check of theorem conditions
from the finite-budget empirical comparisons.
\par\endgroup

For $\rho=\|x_\star\|>0$, introduce
$\widetilde x=x_\star/\rho$, $\widetilde z=z/\rho$,
$\widetilde y=y/\rho^2$, and $\widetilde\varepsilon=\varepsilon/\rho^2$.
The normalized tuning parameters and density bounds are
\[
 \widetilde c=c/\rho^2,\quad \widetilde\delta=\delta/\rho^2,\quad
 \widetilde f(t)=\rho^2 f(\rho^2t),\quad
 \widetilde\kappa=\rho^2\kappa,\quad
 \widetilde M=\rho^2M,\quad \widetilde\ell=\rho^4\ell .
\]
The score is invariant under simultaneous scaling of its residual and
bandwidth. Thus
$G_{m,\delta}(\rho\widetilde z)=
 \rho\widetilde G_{m,\widetilde\delta}(\widetilde z)$,
and the same $\eta$ implements the normalized update.
The clipped spectral matrix scales by $\rho^2$ without changing its
eigenvectors, and the radial objective is multiplied by $\rho^2$ after
$s=\rho^2\widetilde s$.
Consequently the preceding results apply with the tilded constants and
yield relative error $d(z,x_\star)/\rho$.
In particular the leading density multiplier becomes $1/(\rho^2\kappa)$.
{This change of variables describes how the tuning and regularity
constants transform with signal energy.}
Uniform guarantees over an energy range require the transformed constants
to be controlled throughout that range.

The guarantee covers the fixed-tuning, split-sample, ungated estimator.
Data-adaptive clipping, bandwidth selection, gates, and oracle stopping
require separate analysis.

{\subsection{Open problem: sparse recovery}
\label{app:sparse-program}
Extending the moment-free quantile guarantee to sparse complex signals
requires support-adaptive initialization and refinement. Two questions
are to control screening under a stated minimum-coordinate condition,
and to obtain recovery rates under approximate sparsity without exact
support selection. Establishing matching lower bounds over the same
parameter class is a further direction.}
{\section{Theoretical Comparison}
\label{app:related-detail}
We compare the response functional, noise assumptions, and algorithmic
guarantee. Here $n$ is signal dimension, $N$ sample size, $s$ sparsity,
and $d_t$ error up to sign or phase. Rates are stated under the parameter
and probability conditions of the cited results.}

\subsection{Clean and corrupted models}
Table~\ref{tab:related-detail} separates the results grouped in the short
main-text table. A corruption model with an exact or bounded-noise
inlier majority is different from a dense random-noise model in which
every observation is perturbed.

\begin{table}[H]
\caption{Clean and corruption-robust theory. Bounds are stated for the
analyzed setting, not for our complex experimental adaptations.}
\label{tab:related-detail}
\centering
\begingroup
\small
\setlength{\tabcolsep}{4pt}
\renewcommand{\arraystretch}{1.15}
\begin{tabular}{@{}>{\raggedright\arraybackslash}p{.19\linewidth}>{\raggedright\arraybackslash}p{.35\linewidth}>{\raggedright\arraybackslash}p{.41\linewidth}@{}}
\toprule
Method & Analyzed model & Sample / algorithm guarantee\\
\midrule
WF \citep{candes2015phase} &
Complex Gaussian sensing; noiseless intensities. &
$N\gtrsim n\log n$; spectral initialization and geometric convergence
(Theorem 3.3).\\[3pt]
Median-TWF \citep{zhang2018median} &
Real Gaussian theory; a small constant outlier fraction and dense
noise $w$ bounded in $\ell_\infty$. &
$N\gtrsim n\log n$; initialization plus
$d_t\lesssim (1-\rho)^t\|x_\star\|+
\|w\|_\infty/\|x_\star\|$ (Theorems 1--2).
A complex extension is stated.\\[3pt]
Duchi--Ruan \citeyearpar{duchi2019solving} &
Real/complex clean models; the outlier theorem uses real Gaussian
sensing and corruption models M1/M2. &
$N\gtrsim n$ under the respective assumptions; spectral--radial
initialization and quadratic prox-linear convergence with exact
subproblems (Theorems 2--3).\\[3pt]
SRPR {\citep{zheng2024smoothed}} &
Real Gaussian landscape theory; sparse arbitrary corruption, with
a bounded dense-noise extension. &
$N\gtrsim n\log n$ with bandwidth-dependent constants; local
minimizer localization (Theorems 5--6), and clean local linear
gradient convergence (Theorem 1).\\[3pt]
AdaIPL {\citep{zheng2024adaptive}} &
Real sub-Gaussian sensing, small-ball/sharpness conditions, and
sparse corrupted responses. &
$N\gtrsim n$ gives residual-quantile control under fixed model
constants. Given a local start, LAC/HAC yield geometric outer
convergence and inner-work bounds (Section 6).\\
\bottomrule
\end{tabular}
\endgroup
\end{table}

Median-TWF's bounded-noise floor depends on $\|w\|_\infty$ rather than
a shrinking random-noise estimation term. Duchi--Ruan's outlier
Theorem 3 permits corruption fractions below $1/\pi$ under M1 and
$1/4$ under M2, subject to its sampling conditions; this is not a
dense Cauchy-noise theorem. Its real/complex clean result must not be
read as a complex counterpart of that outlier theorem.
SRPR further localizes minimizers within
$O(\delta\alpha/(1-\alpha))$ when the corruption fraction is $\alpha$
and inliers are exact. With bounded dense noise $\gamma$, the radius
becomes $O(\max\{\sqrt{\delta\gamma},\delta\alpha/(1-\alpha)\})$
under its small-noise and bandwidth conditions. These are landscape
statements, not a moment-free statistical rate or a guarantee for
every practical initialization. AdaIPL uses a quantile of absolute
residuals to choose a step size for an $\ell_1$ objective; that quantile
does not specify $Q_\tau(Y\mid a)$.

\subsection{Dense noise and quantile models}
Table~\ref{tab:related-statistical} makes the moment and signal-class
distinctions explicit. In particular, a sparse rate cannot be compared
with a dense rate merely by replacing $n$ with $s$.

{\citet{shen2022quantile} use asymmetric check loss for sparse real phase
retrieval. The present result joins prescribed-quantile identification,
spectral--radial initialization, smoothing and refinement in a dense
complex finite-sample guarantee.}

\begin{table}[H]
\caption{Statistical scope and target. $\sigma_1$ denotes a bound on
the sub-exponential noise norm and $\sigma_q=\|\varepsilon\|_{L_q}$.}
\label{tab:related-statistical}
\centering
\begingroup
\small
\setlength{\tabcolsep}{4pt}
\renewcommand{\arraystretch}{1.15}
\begin{tabular}{@{}>{\raggedright\arraybackslash}p{.19\linewidth}>{\raggedright\arraybackslash}p{.35\linewidth}>{\raggedright\arraybackslash}p{.41\linewidth}@{}}
\toprule
Method & Signal, noise, and target & Statistical guarantee / scope\\
\midrule
Shen et al.\ \citeyearpar{shen2022quantile} &
Real sparse signal; check loss with an $L_{1/2}$ penalty. &
ADMM and numerical recovery under bounded/Laplace noise; no
complex end-to-end statistical recovery rate is provided.\\[3pt]
Thresholded WF \citep{cai2016thresholded} &
Real $s$-sparse signal; Gaussian sensing and independent,
centered sub-exponential noise. &
Error $O(\sigma_1\|x_\star\|^{-1}\sqrt{s\log n/N})$ after
contraction; initialization requires
$N\gtrsim(1+\sigma_1^2/\|x_\star\|^4)s^2\log(Nn)$
(Theorem 3.1).\\[3pt]
Buna--Rebeschini \citeyearpar{buna2025robust} &
Real signal; fourth-moment-bounded noise and adversarial
contamination of sensing vectors and responses. &
Robust initialization/descent; statistical and contamination
errors. Handles a corruption model not covered by our theorem.\\[3pt]
Huang et al.\ \citeyearpar{huang2025stable} &
Complex sub-Gaussian sensing; $\mathbb E(\varepsilon\mid a)=0$,
$\sigma_q<\infty$, $q>2$; design-dependent noise allowed. &
$N\gtrsim n$; NCVX-LS/CVX-LS statistical bounds, including
$O(\sigma_q\|x_\star\|^{-1}\sqrt{n/N})$ in the high-energy
regime (Theorem 4); minimax lower bounds.\\[3pt]
RQWF &
Complex Gaussian sensing; independent additive noise,
$F(0)=\tau$, positive locally Lipschitz density; no noise moments. &
$N\gtrsim n\log(N/\zeta)$; split initialization and refinement
give $O_{\mathbb P}(\kappa^{-1}\sqrt{n\log N/N})$ for fixed
model parameters; Cauchy submodel lower bound.\\
\bottomrule
\end{tabular}
\endgroup
\end{table}

{For complex finite-moment theory, let $r=\|x_\star\|>0$.
The NCVX-LS bound of \citet[Theorem 4]{huang2025stable} is
\[
d(\widehat x,x_\star)\lesssim
\min\{(\sigma_q/r)\sqrt{n/N},\sqrt{\sigma_q}(n/N)^{1/4}\}.
\]
Their mean model permits broader sensing and design-dependent noise
with $q>2$. Our quantile model yields an explicit initialization-to-refinement
guarantee under Gaussian sensing and independent noise with local
density regularity, including Cauchy noise. These are complementary
statistical settings; the dimension--sample dependence agrees up to logarithms.}

The RQWF guarantee and its limitations can be summarized as follows.
With fixed admissible model parameters and $\delta=N^{-1/2}$,
Theorem~\ref{thm:main} separates three contributions:
\[
 d(z_T,x_\star)\ \lesssim\
 \underbrace{{\mathrm{e}}^{-c_{\rm opt}T}}_{\text{optimization}}
 +\underbrace{\frac{1}{\kappa}
       \sqrt{\frac{n\log(N/\zeta)}{N}}}_{\text{sampling}}
 +\underbrace{\frac{\ell\log(3R\sqrt N)+R^{-2}}{\kappa N}}
       _{\text{smoothing}},
\]
where the smaller $n\log(N/\zeta)/N$ term is absorbed under the
theorem's sample condition and $c_{\rm opt}>0$ depends on the
admissible step and density constants. The guarantee starts from
data: $N=m_D+m_V+m_U$ counts directional initialization, independent
radial calibration, and refinement.
\par\begingroup
The same $U$ is reused at every update.
Proposition~\ref{prop:full-reuse} extends the guarantee to the
same fixed-parameter algorithm with all observations used in every stage.
\par\endgroup

Key proof steps are a moment-free clipped spectral gap, second-order
directional error in quantile calibration, and a uniform gradient
bound for reused update data. Pseudo-Huber smoothing additionally
creates $O(\delta^2\log(1/\delta))$ bias under asymmetry.

{Theorem~\ref{thm:lower} matches the dimension--sample dependence on a
shifted-Cauchy submodel at fixed scale and interior $\tau$, up to logarithms.
Proposition~\ref{prop:full-reuse} additionally treats reuse across all
stages for the fixed-parameter algorithm.}

\par\begingroup
\subsection{Complex geometry and the sensing distribution}
\label{app:complex-sensing}
The real and complex models have different equivalence classes:
$\{x_\star,-x_\star\}$ versus $\{{\mathrm{e}}^{\mathrm i\theta}x_\star\}$.
Complex phase retrieval and its stability already have established
analyses \citep{candes2015phase,duchi2019solving,sun2018geometric}.
Our proof uses phase alignment so that $z=x_\star+h$ has
$x_\star^*h\in\mathbb R$, and controls curvature transverse to this orbit
(Lemma~\ref{lem:geometry}). With $a=u+\mathrm iv$ and $z=p+\mathrm iq$,
\[
|a^*z|^2=(u^\top p+v^\top q)^2+(u^\top q-v^\top p)^2.
\]
Thus realification gives a sum of two related squares, rather than the
single rank-one real measurement to which a real theorem directly applies.
Proper complex Gaussian moments also give
$\mathbb E(a^*Ha)^2=(\operatorname{tr}H)^2+\operatorname{tr}(H^2)$ for
Hermitian $H$, whereas the real symmetric identity has coefficient two
on $\operatorname{tr}(H^2)$. These identities enter curvature and radial
calibration; the spectral step uses a Hermitian matrix and
$|a^*x_\star|^2\sim\operatorname{Exp}(1)$.

For non-Gaussian sensing, three parts need to be reconsidered:
identifiability and population curvature; the form and positivity of the
preprocessed spectral gap; and design-tail bounds for empirical gradients.
General stability conditions in \citet{duchi2019solving} provide relevant
background, but isotropy alone is insufficient. For example, independent
Rademacher coordinates have covariance $I_n$, yet $e_1$ and $e_2$ give
the same noiseless intensity for every sensing vector when $n\ge2$.
For a specified new ensemble, suitable small-ball or rank-two
identifiability conditions, a spectral separation argument, and design
moment/tail control would replace the Gaussian calculations. We leave a
complete statistical guarantee for such ensembles to future work.

\subsection{Prescribed response quantiles and calibration}
\label{app:quantile-calibration}
The condition $Q_\tau(\varepsilon\mid a)=0$ is the identifying restriction
of the response model, following conditional quantile regression
\citep{koenker1978regression,he2023smoothed}; phase-retrieval check-loss
methods already appear in \citet{shen2022quantile}.
The level $\tau$ is prescribed before reconstruction. For raw responses
$Y_{\rm raw}=|a^*x_\star|^2+E$, suppose $E$ has a stable additive error
law independent of $a$. If independent reference measurements determine
a known offset $c_\tau=Q_\tau(E)$, define
$Y=Y_{\rm raw}-c_\tau$ and $\varepsilon=E-c_\tau$.
Then $Q_\tau(Y\mid a)=|a^*x_\star|^2$ and
$Q_\tau(\varepsilon\mid a)=0$. Skewness alone does not determine this
calibration. An estimated offset introduces additional error requiring
separate control. The recorded optical study tests prediction with
injected noise; it does not include this independent reference calibration.

\paragraph{An additive-noise idealization within the present assumptions.}
Camera noise models distinguish temporal dark/readout components from
signal-dependent photon noise \citep{emva2021linear,foi2008practical}.
For the additive model above, assume that the detector/background error
has a common law independent of the sensing vector and independent
across observations, with the local regularity in Assumption~\ref{ass:local}.
It need not be symmetric. With a fixed population offset $c_\tau$, this
idealization satisfies the present assumptions.
Independent dark or background frames can estimate that law and prescribe
$\tau$ before reconstruction, for example using its estimated density
near the target quantile. Both estimated offset and level add calibration
error outside the current bound.
Pixel-dependent laws require a separate extension. Residual photon noise
also requires separate analysis: dominance of a signal-independent
component alone does not establish exact independence from the design.
We have not performed this instrument calibration.

\paragraph{A non-median target from single-look speckle.}
Fully developed polarized speckle has negative-exponential irradiance
statistics \citep[Eq.~(5)]{goodman1976speckle}.
Related speckle effects and negative-exponential despeckling occur in
reflective Fourier ptychography \citep{tian2023remote}.
For an idealized multiplicative model, suppose the conditional mean
intensity is $\mu_i=|a_i^*x_\star|^2$ and
\[
Y_i=\mu_iS_i,\qquad S_i\mid a_i\sim\operatorname{Exp}(1).
\]
For $\mu_i>0$, direct calculation gives
\[
Q_\tau(Y_i\mid a_i)=-\mu_i\log(1-\tau),\qquad
\tau_\star=1-{\mathrm{e}}^{-1},\qquad Q_{\tau_\star}(Y_i\mid a_i)=\mu_i .
\]
At $\mu_i=0$, the last identity holds for the degenerate zero response.
Thus the assumed gain law specifies a non-median target before reconstruction.
Averaging $L$ independent looks with a common mean gives
$S_i\mid a_i\sim\operatorname{Gamma}(L,1/L)$ with shape $L$ and scale
$1/L$. The matching level is then
\[
\tau_\star(L)=\Pr\{\operatorname{Gamma}(L,1/L)\le1\},
\]
so $\tau_\star(1)=1-{\mathrm{e}}^{-1}$, while
$\tau_\star(2),\tau_\star(4),\tau_\star(8)\approx0.594,0.567,0.547$,
approaching $1/2$ as $L\to\infty$. The number of looks, not the data,
sets the level.

This model differs from Assumption~\ref{ass:local}:
$\varepsilon_i=\mu_i(S_i-1)$ has
$\operatorname{Var}(\varepsilon_i\mid a_i)=\mu_i^2$ and
$f_{\varepsilon\mid a}(0\mid a_i)={\mathrm{e}}^{-1}/\mu_i$ for $\mu_i>0$,
rather than a common additive-error law independent of the design.
The rank-one mean-intensity map and independence between speckle
pixels must also be justified for a given optical setup.
The example motivates the conditional target; it is outside the
present recovery guarantee.

\paragraph{Future work.}
Extending the guarantee requires conditional-density analysis for
multiplicative heteroscedastic errors, including low-intensity
measurements, and control of structured sensing and speckle dependence.
An instrument-specific study should validate the mean-intensity map
and gain law with independent reference measurements. Averaging
changes the target level as above, and a different gain law can also
change it; estimating that law introduces calibration error requiring
separate analysis.
\par\endgroup

\par\begingroup
\subsection{Source of the smoothed quantile loss}
\label{app:smoothing-source}
The square-root function $l_\delta(u)=\sqrt{u^2+\delta^2}$ is the
pseudo-Huber choice listed in {\citet[Section 2.2]{zheng2024smoothed}}
and used in their numerical experiments (Section 5.1).
The loss in \eqref{eq:smooth-loss} is
$\rho_{\tau,\delta}(u)=(\tau-1/2)u+l_\delta(u)/2$;
it applies the standard quantile tilt to this smooth absolute loss.
At $\tau=1/2$, it is one half of $l_\delta$.
Equivalently, $\rho_{\tau,\delta}=\rho_\tau*K_\delta$ is the
convolution-smoothed check loss with the kernel $K_\delta$ of
Appendix~\ref{app:proof}, the density of $(\delta/\sqrt2)\,T$ for a
Student-$t$ variable $T$ with two degrees of freedom. Indeed,
$\rho_\tau(u)=(\tau-1/2)u+|u|/2$; convolution leaves the linear part
unchanged because $K_\delta$ is symmetric with finite mean, and
$\int|u-t|K_\delta(t)\,dt=\sqrt{u^2+\delta^2}$. Differentiating gives
$\psi_{\tau,\delta}=\tau-1+H_\delta$. The loss therefore belongs to the
convolution-smoothing approach to quantile regression
\citep{he2023smoothed,tan2022high}; for the check loss, see
\citet{koenker1978regression}.
\par\endgroup

\clearpage

\section{Synthetic Experiments}
\label{app:synthetic-experiments}

\subsection{Bridge and baseline implementations}
\label{app:bridge-baselines}
This study is separate from the fixed-scale v2 suite in
Appendix~\ref{app:fixed-scale}. It uses 42 complete cells: two dimensions
$n=128,256$, three ratios $N/n=4,8,16$, three symmetric noise families at
two fixed scales $\sigma=0.05,0.20$, and six noiseless controls. Each cell
contains 20 independent problems shared by all 15 methods/variants.
All signals are complex unit vectors and sensing is proper complex Gaussian.
The principal endpoint is 2,400 charged matrix-product equivalents;
600 and 1,200 are predeclared intermediate checkpoints. The pilot uses a
different seed namespace and is excluded. Parameters are frozen before
production and no reconstruction error enters a solver or selects an endpoint.

The endpoints reproduce the existing T/P implementations at identical
updates, data, and initialization seeds. Starting from T, the bridge is:
\begin{enumerate}
\item B1: replace disjoint $D,V,U$ by all observations in every stage.
\item B2: replace fixed cap 4 by the empirical 0.95 quantile of $y_+$,
      capped at $9\med(y_+)/\log 2$.
\item B3: replace the smoothed quantile radial solve by squared radius
      $s_0=\med(y_+)/\log 2$.
\item B4: replace the full leading eigensolve by 50 power iterations,
      with shared random initialization across power-based variants.
\item B5: replace step 0.02 by $2\delta\mu/s_0$, $\mu=0.25$,
      where $s_0$ denotes the frozen initial squared norm.
\item B6: add P's normalized-amplitude gate $[0.3,5]$ and 0.95
      centered-residual gate, retaining its declared fallback rules.
\item B7: replace $\delta=N^{-1/2}$ by the fixed value $0.25s_0$.
\item P: replace this bandwidth by
      $s_0\max\{10^{-8},0.25/(1+t/150)^2\}$.
\end{enumerate}
The nine nodes are complemented by P without gates and by Median-TWF,
SRPR-SI, SRPR-RI, AdaIPL-LAC, and AdaIPL-HAC, giving 15 methods.
B7 is also P without annealing. All nodes retain the same fitted
quantile $\tau=1/2$. T uses a radial KKT tolerance of $10^{-9}$ and a
{full Hermitian eigensolve with a floating-point residual check.}

Table~\ref{tab:bridge-effects} summarizes all 42 cells, including clean
controls. Its pointwise confidence intervals are not adjusted for
multiple comparisons.

The reuse edge changes the sample information available to initialization,
radial calibration, and refinement as a block. It also changes per-update
cost under the work cap. The annealing edge changes both bandwidth and
effective step. {The bridge compares this specified sequence of implementation changes.} Gates and annealing frequently increase
the median error along this path, and those results are retained.

SRPR-SI and SRPR-RI implement the two-stage structure in
{\citet{zheng2024smoothed}}: pseudo-Huber smoothing with $\delta=0.25$
and monotone accelerated proximal-gradient updates, followed by nonsmooth
inexact prox-linear (IPL) refinement. SI uses the smallest eigenvector of
the covariance restricted to responses below their median, followed by
the nonnegative weighted-median radial minimizer, following
\citet{duchi2019solving}. RI uses an isotropic complex direction and an
independent $\mathrm{Unif}(0,4)$ radius. Both acceleration terms and the
reference-gradient candidate are retained. Smooth backtracking starts at
0.05, shrinks by 0.5, and uses Armijo coefficient $10^{-4}$.
The smooth stage receives a predeclared 300 matrix-product equivalents
after initialization, then IPL uses the remaining allowance. {This switch rule and line-search initialization define our complex
implementation. The same two-stage pipeline is used for the clean controls.}

AdaIPL uses the adaptive step and LAC/HAC criteria of
{\citet{zheng2024adaptive}}. With $L=2\|A\|_2^2/N$, its step is
$t=\min\{1/L,Gq_{0.5}(|\,|Az|^2-y|)\}$, using the median order statistic
and $G=8(100)/(L^2\|z_0\|_2^2)$. The IPL stage of SRPR uses $t=1/L$.
Both acceptance parameters are 0.24. {The comparisons use the complex implementations specified here.}

For complex vectors viewed as real Euclidean vectors, define
\[
 Bd=\frac{2}{N}{\operatorname{Re}}\{\overline{Az}\odot Ad\},\qquad
 B^*\lambda=\frac{2}{N}A^*((Az)\odot\lambda),\qquad
 b=\frac{y-|Az|^2}{N}.
\]
Each inner solve minimizes
$H(d)=\|Bd-b\|_1+\|d\|_2^2/(2t)$, whose dual is
$D(\lambda)=-t\|B^*\lambda\|_2^2/2-\lambda^{{\top}}b$ with
$\|\lambda\|_\infty\leq1$. Projected accelerated gradient uses the
conservative Lipschitz bound
$4t\max_i|(Az)_i|^2\|A\|_2^2/N^2$ and returns
$d=-tB^*\lambda$. Acceptance requires
\[
 H(d)-D(\lambda)\leq
 \begin{cases}
  0.24[H(0)-H(d)] & \text{LAC},\\
  0.24\|d\|_2^2/(2t) & \text{HAC},
 \end{cases}
\]
up to a logged roundoff allowance $10^{-12}\max\{1,H(0)\}$.
Every accepted certificate is saved. A budget-limited inner solve does
not commit an uncertified outer step. At budget 600, zero accepted IPL
steps occur in 839/840 SRPR-SI, 779/840 SRPR-RI, 154/840 AdaIPL-LAC,
and 270/840 AdaIPL-HAC runs. At 2,400 these counts are all zero; median
accepted step counts are respectively 2, 3, 8, and 6. {These checkpoints compare finite-budget behavior.}

\subsection{Budget accounting and results}
A forward or adjoint product on $m$ rows costs $m/N$ equivalents.
Constructing a weighted Gram matrix costs $nm/N$, including T's
initialization and each baseline's separate SI and spectral-norm work.
Every Jacobian product, rejected line-search trial, and incomplete inner
iteration is charged. Eigensolves and scalar arithmetic are timed but
are not represented by this metric: equal allowance means neither equal
FLOPs nor equal runtime. Shared-machine timing is descriptive only.
The older v2 budget excludes Gram construction, so identical numerical
budget labels across suites are not comparable.

Checkpoints retain the last committed iterate available within each cap.
Numerical failures would receive infinite error without filtering; none
occurs in the 12,600 fits. Within each cell, the same 20 problem indices
are resampled jointly across methods for 2,000 bootstrap draws. Intervals
for medians and differences of medians are pointwise, not simultaneous.
The median-win counts in the main text are descriptive summaries.
All 37,800 checkpoint errors are recomputed from saved estimates, all
work caps are checked, and all 18,437 accepted IPL certificates satisfy
their logged criterion. Five representative datasets regenerated from
their seeds reproduce their data hashes.
Independent code checks cover the complex real-adjoint identity,
finite-difference gradients, a tiny dual optimum solved by active-set
enumeration, endpoint parity, checkpoint noninterference, and clean
real/complex recovery. 

\begin{table}[p]
\centering\scriptsize
\setlength{\tabcolsep}{3pt}
\caption{Complete primary-budget medians, $n=128$. G, $t_3$, C, and
Clean denote Gaussian, Student-$t_3$, Cauchy, and noiseless data.
All methods share 20 problems per row. T/P abbreviate RQWF-T/P;
SRPR/AdaIPL are the complex extensions defined above.}
\label{tab:bridge-full-128}

\begin{tabular}{llrrrrrrr}
\toprule
$N/n$ & Noise / scale & T & P & Med.-TWF & SRPR-SI & SRPR-RI & Ada-LAC & Ada-HAC\\
\midrule
4 & C / 0.05 & 1.19 & 0.629 & 0.281 & 1.09 & 1.26 & 1.16 & 1.16\\
4 & C / 0.2 & 1.48 & 0.857 & 1.03 & 1.32 & 1.4 & 1.36 & 1.36\\
4 & G / 0.05 & 1.1 & 0.234 & 0.0563 & 0.101 & 1.24 & 0.858 & 0.868\\
4 & G / 0.2 & 1.17 & 0.453 & 0.233 & 0.74 & 1.2 & 0.995 & 0.998\\
4 & Clean / 0 & 1.1 & 0.258 & 7.96e-15 & 0.00224 & 1.22 & 0.826 & 0.837\\
4 & $t_3$ / 0.05 & 1.12 & 0.29 & 0.0911 & 0.115 & 1.27 & 0.851 & 0.852\\
4 & $t_3$ / 0.2 & 1.2 & 0.709 & 0.348 & 0.703 & 1.29 & 1.01 & 1.01\\
8 & C / 0.05 & 0.37 & 0.0515 & 0.104 & 0.058 & 0.0614 & 0.0642 & 0.0706\\
8 & C / 0.2 & 1 & 0.213 & 0.411 & 0.227 & 0.516 & 0.299 & 0.305\\
8 & G / 0.05 & 0.0629 & 0.0321 & 0.0316 & 0.0267 & 0.0273 & 0.0287 & 0.0296\\
8 & G / 0.2 & 0.308 & 0.128 & 0.12 & 0.102 & 0.106 & 0.117 & 0.122\\
8 & Clean / 0 & 0.000727 & 1e-15 & 3e-16 & 2.34e-12 & 1.14e-11 & 1.3e-10 & 1.84e-05\\
8 & $t_3$ / 0.05 & 0.094 & 0.0365 & 0.0464 & 0.0334 & 0.0341 & 0.0354 & 0.0384\\
8 & $t_3$ / 0.2 & 0.488 & 0.146 & 0.183 & 0.132 & 0.141 & 0.15 & 0.15\\
16 & C / 0.05 & 0.0672 & 0.0259 & 0.0575 & 0.0288 & 0.0289 & 0.0285 & 0.0304\\
16 & C / 0.2 & 0.307 & 0.113 & 0.229 & 0.118 & 0.121 & 0.123 & 0.124\\
16 & G / 0.05 & 0.0301 & 0.0204 & 0.0202 & 0.0173 & 0.0172 & 0.018 & 0.0181\\
16 & G / 0.2 & 0.127 & 0.0781 & 0.0804 & 0.0644 & 0.0642 & 0.0677 & 0.0685\\
16 & Clean / 0 & 0.0016 & 3.25e-16 & 2.14e-16 & 1.7e-12 & 1.69e-12 & 1.75e-12 & 0.00536\\
16 & $t_3$ / 0.05 & 0.0371 & 0.0208 & 0.0291 & 0.0202 & 0.0202 & 0.0201 & 0.0206\\
16 & $t_3$ / 0.2 & 0.169 & 0.0861 & 0.117 & 0.08 & 0.0805 & 0.0829 & 0.0832\\
\bottomrule
\end{tabular}

\end{table}
\begin{table}[p]
\centering\scriptsize
\setlength{\tabcolsep}{3pt}
\caption{Complete primary-budget medians, $n=256$; conventions as in
Table~\ref{tab:bridge-full-128}. Large finite errors are retained.}
\label{tab:bridge-full-256}

\begin{tabular}{llrrrrrrr}
\toprule
$N/n$ & Noise / scale & T & P & Med.-TWF & SRPR-SI & SRPR-RI & Ada-LAC & Ada-HAC\\
\midrule
4 & C / 0.05 & 1.3 & 0.65 & 0.546 & 1.13 & 1.38 & 1.17 & 1.17\\
4 & C / 0.2 & 1.54 & 0.93 & 1.21 & 1.39 & 1.45 & 1.36 & 1.35\\
4 & G / 0.05 & 1.12 & 0.345 & 0.0549 & 0.115 & 1.27 & 0.934 & 0.939\\
4 & G / 0.2 & 1.23 & 0.565 & 0.228 & 0.939 & 1.39 & 1.08 & 1.09\\
4 & Clean / 0 & 1.16 & 0.439 & 6.93e-14 & 1.04 & 1.31 & 1.18 & 1.18\\
4 & $t_3$ / 0.05 & 1.15 & 0.288 & 0.0847 & 0.991 & 1.31 & 1.1 & 1.1\\
4 & $t_3$ / 0.2 & 1.18 & 0.619 & 0.341 & 1.01 & 1.35 & 1.14 & 1.14\\
8 & C / 0.05 & 0.392 & 0.0516 & 0.101 & 0.0597 & 0.0894 & 0.0662 & 0.0804\\
8 & C / 0.2 & 1.1 & 0.213 & 0.42 & 0.226 & 0.943 & 0.363 & 0.368\\
8 & G / 0.05 & 0.0682 & 0.0326 & 0.0316 & 0.0263 & 0.0287 & 0.0288 & 0.0324\\
8 & G / 0.2 & 0.307 & 0.131 & 0.124 & 0.103 & 0.12 & 0.121 & 0.123\\
8 & Clean / 0 & 0.00261 & 1.21e-15 & 3.92e-16 & 1.66e-10 & 2.8e-09 & 7.25e-09 & 0.00322\\
8 & $t_3$ / 0.05 & 0.0945 & 0.0365 & 0.045 & 0.0328 & 0.0372 & 0.0376 & 0.0391\\
8 & $t_3$ / 0.2 & 0.441 & 0.148 & 0.18 & 0.134 & 0.174 & 0.159 & 0.163\\
16 & C / 0.05 & 0.0695 & 0.027 & 0.0576 & 0.0299 & 0.0295 & 0.0292 & 0.0329\\
16 & C / 0.2 & 0.298 & 0.11 & 0.226 & 0.115 & 0.119 & 0.122 & 0.123\\
16 & G / 0.05 & 0.0298 & 0.0199 & 0.0202 & 0.0168 & 0.0168 & 0.0174 & 0.0177\\
16 & G / 0.2 & 0.131 & 0.0811 & 0.0797 & 0.0669 & 0.0675 & 0.0706 & 0.071\\
16 & Clean / 0 & 0.00311 & 3.72e-16 & 2.62e-16 & 1.69e-12 & 1.71e-12 & 1.78e-12 & 0.00523\\
16 & $t_3$ / 0.05 & 0.0397 & 0.0211 & 0.0292 & 0.0202 & 0.0206 & 0.021 & 0.0214\\
16 & $t_3$ / 0.2 & 0.169 & 0.0855 & 0.115 & 0.0792 & 0.0818 & 0.0827 & 0.0852\\
\bottomrule
\end{tabular}

\end{table}

\begin{figure}[p]
\centering
\includegraphics[width=\linewidth]{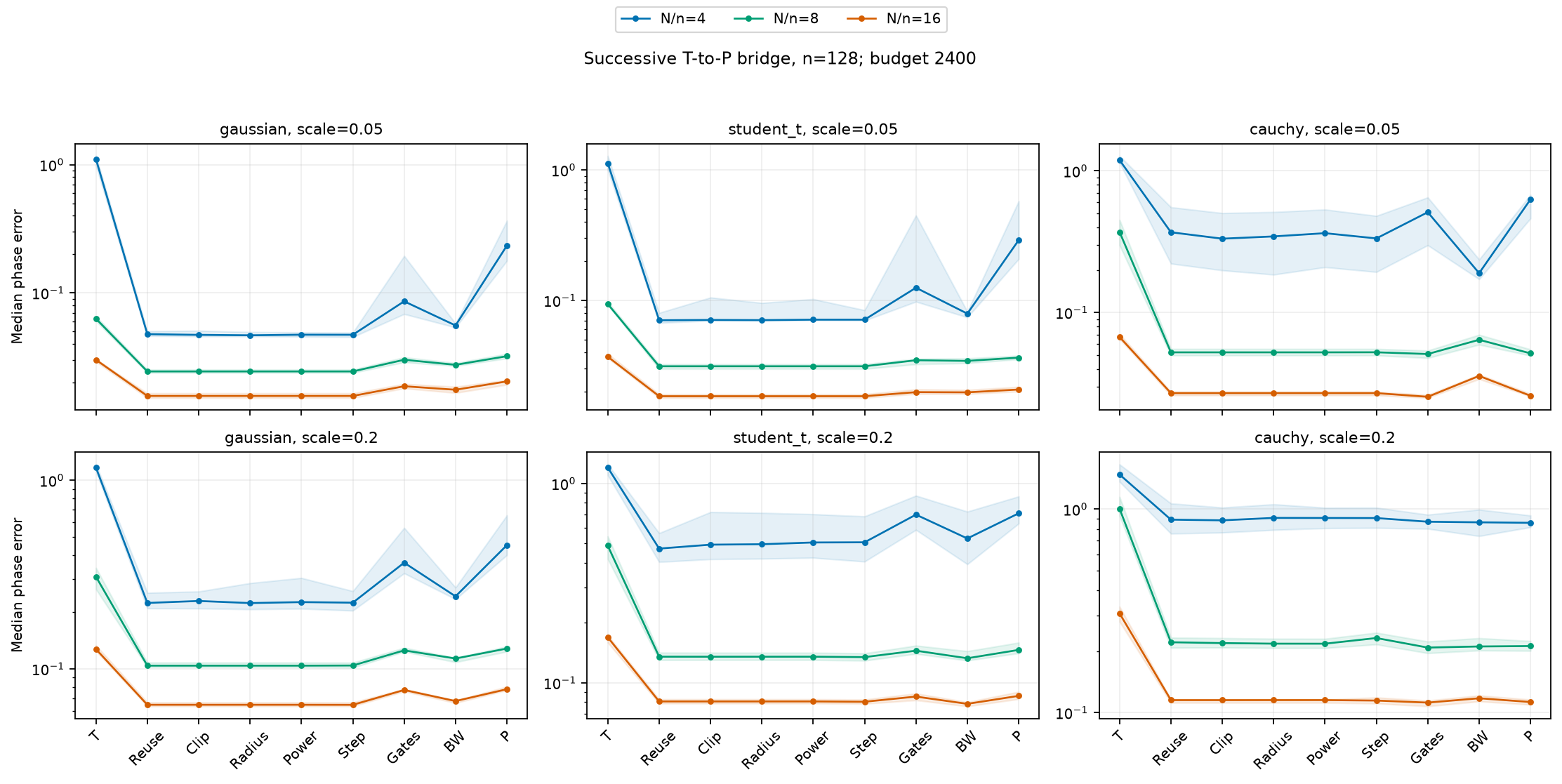}
\caption{Complete sequential bridge at $n=128$, budget 2,400. Bands are
pointwise 95\% bootstrap intervals for cell medians. BW is the fixed
scaled-bandwidth node B7.}
\end{figure}
\begin{figure}[p]
\centering
\includegraphics[width=\linewidth]{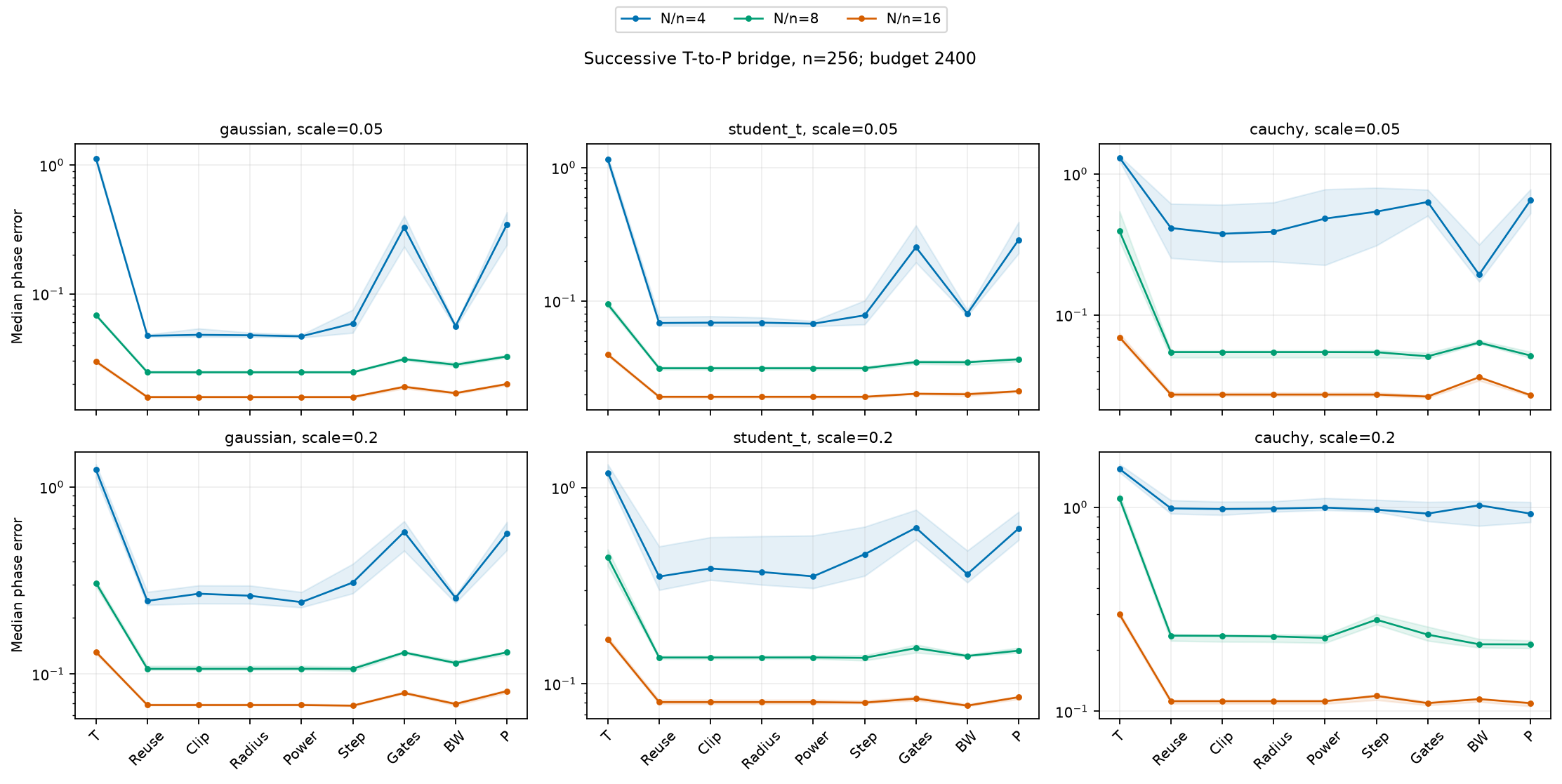}
\caption{Complete sequential bridge at $n=256$; same conventions as above.}
\end{figure}
\begin{figure}[p]
\centering
\includegraphics[width=\linewidth]{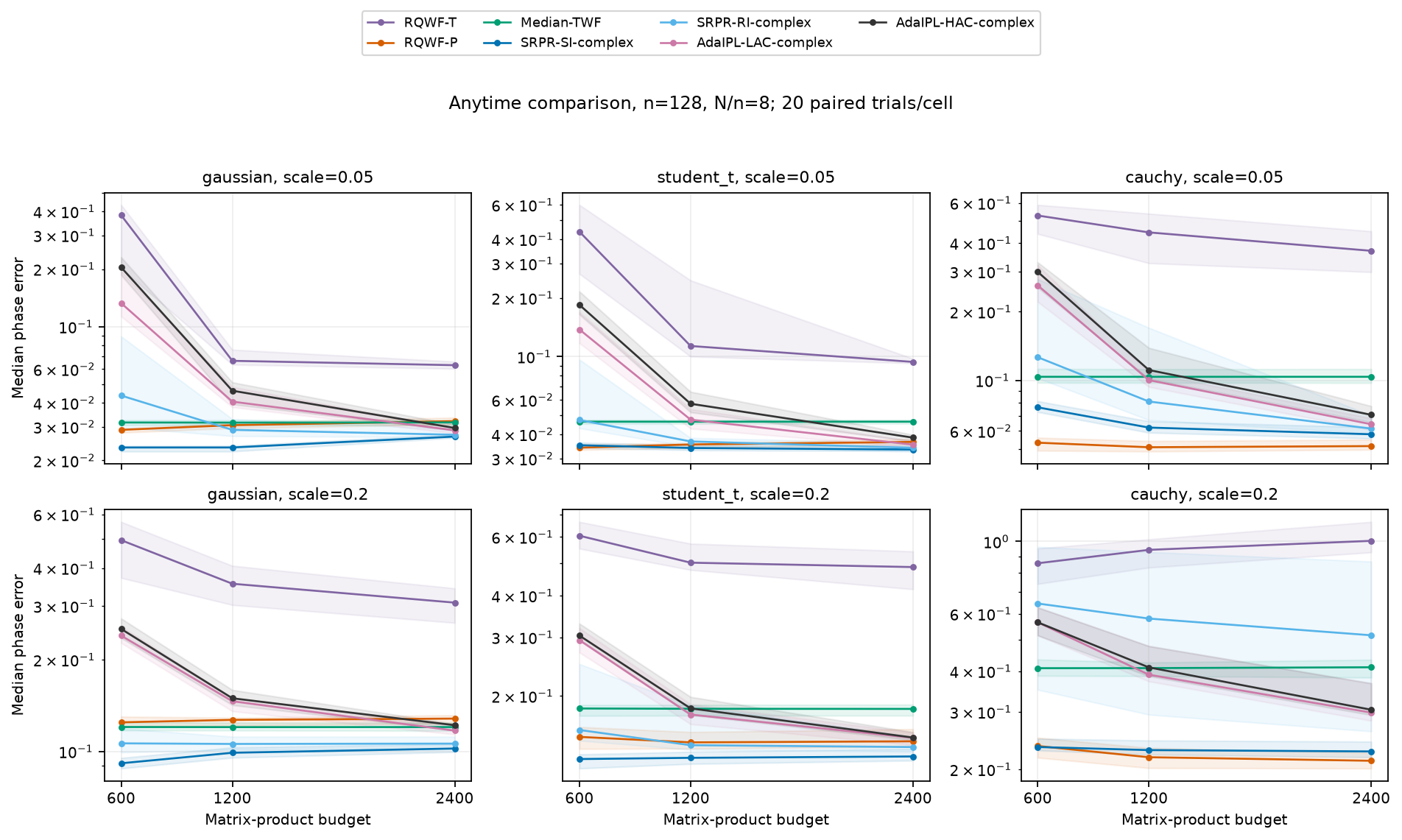}
\caption{Budget--error curves at $n=128$, $N/n=8$. Points use the last
committed iterate, not the best error seen so far. Bands are pointwise
95\% bootstrap intervals. Other ratios remain in the released cell summaries.}
\end{figure}
\begin{figure}[p]
\centering
\includegraphics[width=\linewidth]{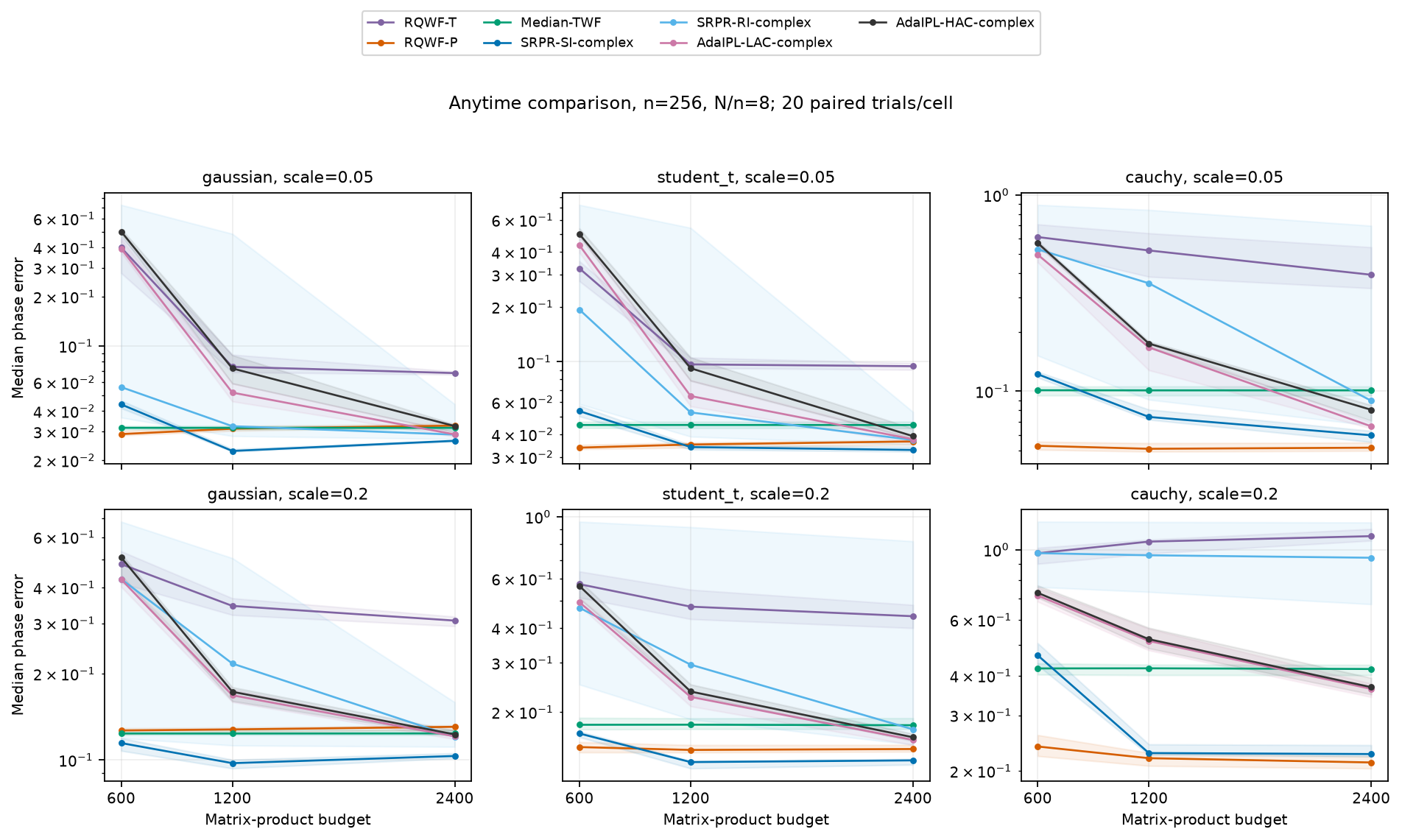}
\caption{Budget--error curves at $n=256$, $N/n=8$; same conventions as above.}
\end{figure}

\clearpage
\subsection{Fixed-scale protocol and diagnostics}
\label{app:fixed-scale}
The fixed-scale v2 suite contains 90 complete cells, each with 50 paired
problems. The dense-noise grid has 54 cells (2,700 problems, six methods);
the noiseless/small-noise controls have 12 cells (600 problems, six methods);
quantile matching has eight cells (400 problems, two versions and two
fitted quantiles); sample-size and density diagnostics each have eight
cells (400 problems, two versions). Thus there are 4,500 problems and
23,000 fits. Results are not pooled with the historical archives below.
They are also not pooled with the new matched-budget study in
Appendix~\ref{app:bridge-baselines}, whose work accounting includes
Gram construction. This earlier suite retains the smooth-only SRPR-s
comparator and the original 600 optimization-call cap.

\begin{figure}[t]
\centering
\includegraphics[width=\linewidth]{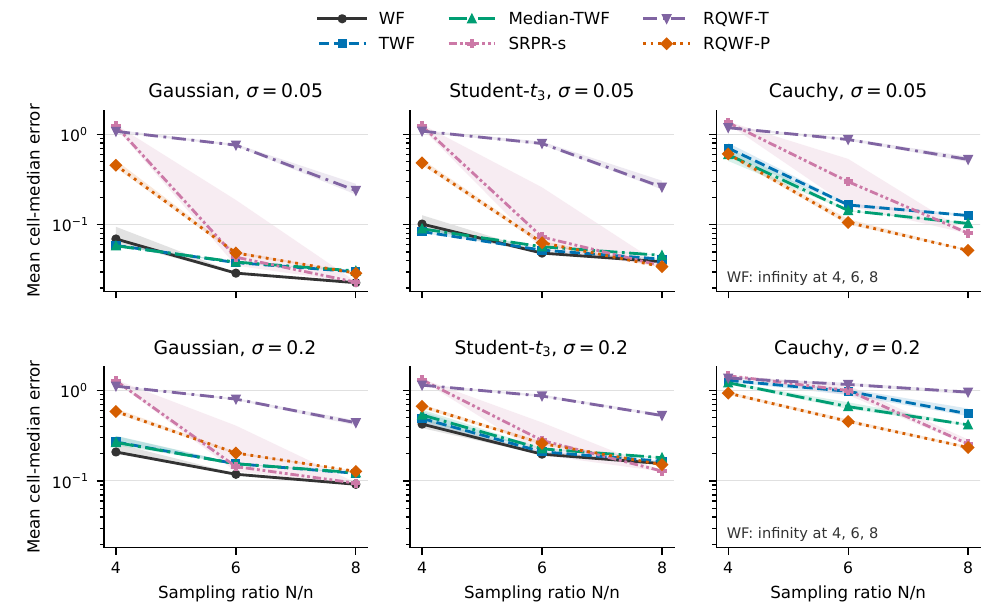}
\caption{Earlier fixed-scale v2 grid at its optimization budget of 600,
which excludes Gram construction. Each point averages three
dimension-specific cell medians (50 paired problems each); shading gives
pointwise 95\% stratified paired-bootstrap intervals. All 54 dense-noise
cells and all methods are included; infinite WF summaries are annotated.
SRPR-s is a smooth-only complex adaptation, not the complete pipeline.}
\label{fig:fixed-grid}
\end{figure}

All sensing rows are independent proper complex Gaussians, and the true
signal is an isotropic complex unit vector. Noise is independent of sensing.
For asymmetric Laplace noise, draw $u\sim\mathrm{Unif}(0,1)$ and set
$\varepsilon=\sigma\log(u/\tau)/(1-\tau)$ for $u<\tau$, and
$\varepsilon=-\sigma\log((1-u)/(1-\tau))/\tau$ otherwise.
Then $Q_\tau(\varepsilon)=0$ and $f(0)=\tau(1-\tau)/\sigma$.
Lognormal noise is
$\sigma[\exp(Z)-\exp\{\Phi^{-1}(\tau)\}]$, $Z\sim N(0,1)$,
with $f(0)=\phi(q)/(\sigma{\mathrm e}^{q})$, $q=\Phi^{-1}(\tau)$.
No fitted quantile is chosen using reconstruction error.
{Quantile and scaling studies use 1,000 updates and report the predeclared
500-update checkpoint as an additional accuracy diagnostic.}

The RQWF-T implementation forms the clipped Hermitian matrix on $D$, computes its full
eigendecomposition, selects the largest eigenvalue, and checks decomposition
residual and orthogonality.  Radial bisection on $V$ uses KKT tolerance
$10^{-9}$. The shared bandwidth is $N^{-1/2}$ and step is $0.02$.
The independent $D/V/U$ fractions are $0.4/0.2/0.4$, with fixed cap 4
and no gates or annealing. The theorem's step and basin conditions are
not certified at the tested ratios.
RQWF-P uses 50 spectral power steps, 0.95 empirical clipping capped at
$9\med(y_+)/\log 2$, median-based scale, amplitude gates $[0.3,5]$,
0.95 residual trimming, update coefficient 0.25, and annealing factor
$\max\{10^{-8},0.25/(1+t/150)^2\}$ multiplying the frozen scale.
WF, TWF, and Median-TWF use 50 power steps and the declared complex
adaptations of their updates; all settings are in the archived configuration.

The optimization budget sums the number of rows processed by each
forward or adjoint operation divided by total $N$. Initialization,
radial projections, rejected line-search trials, and incomplete last
steps consume budget; the returned iterate is the last complete one.
Full matrix construction, eigendecomposition, and scalar solving are timed
separately. Offline diagnostic calls are also separately counted and
included in total time, but not in the 600 optimization-call cap.
Shared-machine parallel execution prevents strong wall-time speed claims.
{For RQWF-P, the logged loss and gradient evaluate the ungated score at
the current bandwidth.}

The smooth-only SRPR-s comparator uses complex isotropic random direction and an independent
$\mathrm{Unif}(0,4)$ radius, smoothing 0.25, and monotone accelerated
proximal-gradient steps with both extrapolation terms retained.
Backtracking uses real gradient equal to twice the Wirtinger derivative,
initial step 0.05, shrink factor 0.5, and Armijo coefficient $10^{-4}$.
{This is the complex smooth-stage adaptation of {\citet{zheng2024smoothed}}
used in this auxiliary study.} Spectral initialization and the
subsequent IPL corruption stage are absent. Neither this comparator nor
the historical locally implemented SRPR variant establishes superiority
to the complete published pipeline.

For failure accounting, nonfinite or overflow runs, including the norm safeguard $10^{100}$,
receive error $+\infty$. Large finite errors remain in every summary.
The 90th percentile is an order statistic (inverse empirical CDF), avoiding
interpolation through infinity. All 672 numerical failures occur in WF
under Cauchy noise: 265/450 at scale 0.05 and 407/450 at scale 0.20.
Within-cell intervals resample the same 50 problem keys jointly across
methods/quantiles, 2,000 times. Figure~\ref{fig:fixed-grid} independently
resamples within each dimension and averages the three cell medians.
Intervals are pointwise, not simultaneous comparisons; an observed
50/50 win count is not a population guarantee.
Raw records retain problem/seed identifiers, shared data hashes, source and
configuration hashes, initialization, operator counts, numerical diagnostics,
failure reasons, and saved trajectories. The frozen source snapshot, not
an uncommitted-worktree label alone, identifies the executed implementation.
Every reported median and 90th percentile was recomputed from all raw
method records, and pairing was checked by per-problem data hashes.

An independent 4,096-row test sample per problem is shared across its
four fits. Coverage estimates $\mathbb P(Y\leq |a^*\widehat x|^2)$.
Centered target check loss averages
$\rho_\tau(Y-|a^*\widehat x|^2)-\rho_\tau(Y-|a^*x_\star|^2)$;
centering uses the true signal only for evaluation, never optimization.
Table~\ref{tab:fixed-test} reports means across the 50 problems.
Closer target coverage, lower target check loss, and lower phase error
are distinct criteria, as the upper-target lognormal cases demonstrate.
\begin{table}[h]
\centering\small
\caption{Independent-test metrics for every quantile-matching cell.
P/T denote RQWF-P/T; loss differences are relative to the true signal.}
\label{tab:fixed-test}

\begin{tabular}{lrrrrrr}
\toprule
Noise & $\tau$ & $N/n$ & Version & \multicolumn{2}{c}{Test coverage} & Loss difference\\
 & & & & Matched & Median & Matched / median\\
\midrule
ALD & 0.25 & 8 & P & 0.291 & 0.396 & 0.0416 / 0.0757\\
ALD & 0.25 & 8 & T & 0.371 & 0.464 & 0.2179 / 0.3418\\
ALD & 0.25 & 32 & P & 0.261 & 0.384 & 0.0047 / 0.0215\\
ALD & 0.25 & 32 & T & 0.294 & 0.408 & 0.0157 / 0.0444\\
ALD & 0.75 & 8 & P & 0.689 & 0.604 & 0.0316 / 0.0521\\
ALD & 0.75 & 8 & T & 0.627 & 0.583 & 0.2207 / 0.1570\\
ALD & 0.75 & 32 & P & 0.742 & 0.623 & 0.0047 / 0.0183\\
ALD & 0.75 & 32 & T & 0.716 & 0.610 & 0.0145 / 0.0325\\
Lognormal & 0.25 & 8 & P & 0.299 & 0.394 & 0.0078 / 0.0189\\
Lognormal & 0.25 & 8 & T & 0.366 & 0.455 & 0.1622 / 0.2271\\
Lognormal & 0.25 & 32 & P & 0.258 & 0.380 & 0.0010 / 0.0060\\
Lognormal & 0.25 & 32 & T & 0.285 & 0.403 & 0.0035 / 0.0131\\
Lognormal & 0.75 & 8 & P & 0.670 & 0.592 & 0.0206 / 0.0194\\
Lognormal & 0.75 & 8 & T & 0.588 & 0.539 & 0.2620 / 0.1250\\
Lognormal & 0.75 & 32 & P & 0.720 & 0.619 & 0.0030 / 0.0083\\
Lognormal & 0.75 & 32 & T & 0.716 & 0.624 & 0.0095 / 0.0111\\
\bottomrule\end{tabular}

\end{table}

\begin{figure}[h]
\centering
\includegraphics[width=\linewidth]{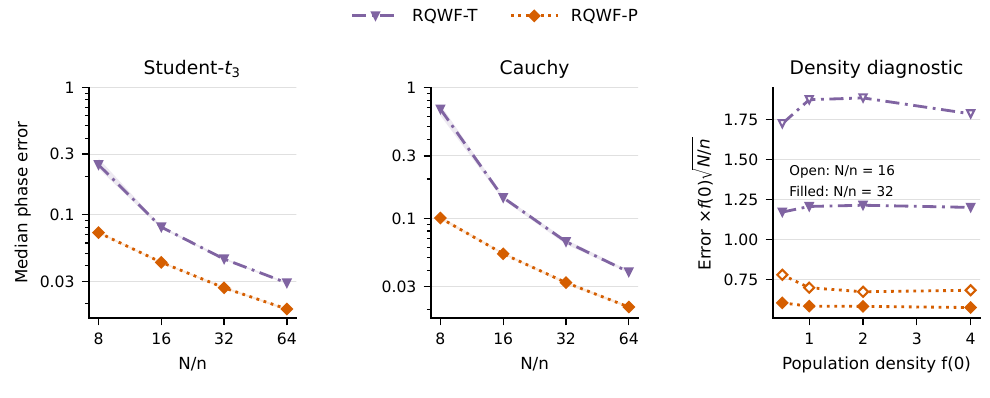}
\caption{Squared-intensity scaling diagnostics at the fixed 1,000-update
endpoint, $n=128$. Left/middle: fixed scale 0.10, 50 problems per point,
with pointwise 95\% bootstrap intervals. Right: Cauchy scales
$\sigma=1/(\pi f(0))$ for $f(0)=0.5,1,2,4$; normalized cell medians.
These are empirical diagnostics, not fitted or certified theoretical rates.}
\label{fig:fixed-scaling}
\end{figure}

At ratio 8, RQWF-T's Student-$t_3$ median improves from 0.428 to 0.247
between 500 and 1,000 updates, with 48/50 problems improving by over 10\%.
Under Cauchy noise at ratio 16 it improves from 0.161 to 0.144 (27/50).
At ratio 64, the respective 1,000-update median gradient norms are
$1.22\times10^{-8}$ and $7.88\times10^{-7}$, versus $0.0259$ and $0.0284$
at ratio 8. {The low-ratio results retain optimization error. The normalized-density
plots compare noise laws whose other regularity constants also vary.} Complete 500/1,000 diagnostics and
per-cell intervals accompany the raw source-indexed results.

\clearpage
\subsection{Full grids and controls}
Each table retains every dimension, ratio, scale, and method. Parentheses
contain 90th-percentile error; superscripts count numerical failures among
50 runs, already included as $+\infty$ in both error summaries.

\begin{table}[H]\centering\small
\caption{Fixed-scale Gaussian: median relative error (90th percentile), 50 trials per cell. Superscripts give failed runs; failures contribute $+\infty$. SRPR-s is the smooth-stage complex RI adaptation.}
\begin{tabular}{rrrllllll}
\toprule
$n$ & $N/n$ & $\sigma$ & WF & TWF & Median-TWF & SRPR-s & RQWF-T & RQWF-P\\
\midrule
128 & 4 & 0.05 & 0.0553 & 0.0586 & 0.0575 & 1.08 & 1.01 & 0.389\\
 & & & (0.892) & (0.95) & (0.677) & (1.36) & (1.27) & (0.79)\\
128 & 6 & 0.05 & 0.029 & 0.0377 & 0.0383 & 0.0308 & 0.693 & 0.0488\\
 & & & (0.0311) & (0.0404) & (0.0405) & (0.21) & (1.05) & (0.074)\\
128 & 8 & 0.05 & 0.0229 & 0.0297 & 0.0306 & 0.0231 & 0.226 & 0.0291\\
 & & & (0.0248) & (0.0323) & (0.0333) & (0.0255) & (0.471) & (0.0321)\\
\addlinespace
256 & 4 & 0.05 & 0.0634 & 0.0601 & 0.0592 & 1.26 & 1.06 & 0.461\\
 & & & (0.584) & (0.641) & (0.762) & (1.47) & (1.22) & (0.824)\\
256 & 6 & 0.05 & 0.0293 & 0.0384 & 0.039 & 0.0382 & 0.781 & 0.0485\\
 & & & (0.0312) & (0.0406) & (0.0409) & (1.21) & (1.03) & (0.0709)\\
256 & 8 & 0.05 & 0.0228 & 0.0301 & 0.0308 & 0.0231 & 0.241 & 0.0291\\
 & & & (0.0241) & (0.0324) & (0.0328) & (0.0261) & (0.467) & (0.031)\\
\addlinespace
512 & 4 & 0.05 & 0.09 & 0.0586 & 0.0587 & 1.37 & 1.15 & 0.513\\
 & & & (1.02) & (0.771) & (0.894) & (1.48) & (1.26) & (0.767)\\
512 & 6 & 0.05 & 0.0291 & 0.0383 & 0.0385 & 0.0624 & 0.799 & 0.0489\\
 & & & (0.0304) & (0.0396) & (0.04) & (1.26) & (0.945) & (0.0662)\\
512 & 8 & 0.05 & 0.0229 & 0.0306 & 0.0311 & 0.0232 & 0.248 & 0.0291\\
 & & & (0.0239) & (0.032) & (0.0326) & (0.0291) & (0.447) & (0.0303)\\
\addlinespace
128 & 4 & 0.2 & 0.192 & 0.247 & 0.232 & 1.17 & 1.05 & 0.504\\
 & & & (0.656) & (0.882) & (0.883) & (1.42) & (1.17) & (0.797)\\
128 & 6 & 0.2 & 0.12 & 0.156 & 0.155 & 0.126 & 0.744 & 0.196\\
 & & & (0.13) & (0.169) & (0.169) & (0.853) & (0.989) & (0.247)\\
128 & 8 & 0.2 & 0.0923 & 0.121 & 0.123 & 0.0938 & 0.406 & 0.128\\
 & & & (0.0973) & (0.128) & (0.132) & (0.0994) & (0.697) & (0.139)\\
\addlinespace
256 & 4 & 0.2 & 0.203 & 0.268 & 0.258 & 1.3 & 1.11 & 0.624\\
 & & & (0.738) & (0.859) & (0.849) & (1.41) & (1.25) & (0.771)\\
256 & 6 & 0.2 & 0.117 & 0.154 & 0.154 & 0.125 & 0.837 & 0.206\\
 & & & (0.126) & (0.162) & (0.164) & (1.11) & (1.07) & (0.243)\\
256 & 8 & 0.2 & 0.0915 & 0.121 & 0.123 & 0.0942 & 0.444 & 0.127\\
 & & & (0.0968) & (0.126) & (0.128) & (0.101) & (0.712) & (0.135)\\
\addlinespace
512 & 4 & 0.2 & 0.231 & 0.294 & 0.309 & 1.36 & 1.18 & 0.628\\
 & & & (0.909) & (0.921) & (0.844) & (1.48) & (1.33) & (0.801)\\
512 & 6 & 0.2 & 0.118 & 0.155 & 0.155 & 0.181 & 0.829 & 0.209\\
 & & & (0.124) & (0.163) & (0.162) & (1.32) & (1.03) & (0.243)\\
512 & 8 & 0.2 & 0.0915 & 0.122 & 0.124 & 0.0951 & 0.469 & 0.128\\
 & & & (0.0958) & (0.127) & (0.129) & (0.194) & (0.669) & (0.134)\\
\addlinespace
\bottomrule\end{tabular}\end{table}

\clearpage

\begin{table}[H]\centering\small
\caption{Fixed-scale Student-$t_3$: median relative error (90th percentile), 50 trials per cell. Superscripts give failed runs; failures contribute $+\infty$. SRPR-s is the smooth-stage complex RI adaptation.}
\begin{tabular}{rrrllllll}
\toprule
$n$ & $N/n$ & $\sigma$ & WF & TWF & Median-TWF & SRPR-s & RQWF-T & RQWF-P\\
\midrule
128 & 4 & 0.05 & 0.0912 & 0.084 & 0.0906 & 1.13 & 1.04 & 0.456\\
 & & & (0.401) & (0.313) & (0.391) & (1.43) & (1.19) & (0.81)\\
128 & 6 & 0.05 & 0.0476 & 0.0518 & 0.0564 & 0.046 & 0.735 & 0.0612\\
 & & & (0.0552) & (0.0566) & (0.0641) & (0.0576) & (1.1) & (0.0879)\\
128 & 8 & 0.05 & 0.039 & 0.0417 & 0.0458 & 0.0352 & 0.249 & 0.0347\\
 & & & (0.0455) & (0.0446) & (0.0491) & (0.039) & (0.566) & (0.0374)\\
\addlinespace
256 & 4 & 0.05 & 0.0901 & 0.0822 & 0.0878 & 1.21 & 1.07 & 0.445\\
 & & & (0.197) & (0.876) & (0.713) & (1.47) & (1.19) & (0.684)\\
256 & 6 & 0.05 & 0.0487 & 0.0526 & 0.0577 & 0.0495 & 0.797 & 0.0644\\
 & & & (0.0546) & (0.0568) & (0.0632) & (1.21) & (1.02) & (0.0937)\\
256 & 8 & 0.05 & 0.0394 & 0.0417 & 0.0458 & 0.0353 & 0.258 & 0.0344\\
 & & & (0.0444) & (0.0441) & (0.0489) & (0.0396) & (0.63) & (0.0369)\\
\addlinespace
512 & 4 & 0.05 & 0.124 & 0.0853 & 0.0919 & 1.37 & 1.15 & 0.546\\
 & & & (1.06) & (0.959) & (0.928) & (1.47) & (1.3) & (0.793)\\
512 & 6 & 0.05 & 0.0494 & 0.0527 & 0.0572 & 0.124 & 0.838 & 0.064\\
 & & & (0.0541) & (0.0547) & (0.0597) & (1.24) & (1.02) & (0.0759)\\
512 & 8 & 0.05 & 0.0387 & 0.0415 & 0.0457 & 0.0346 & 0.274 & 0.034\\
 & & & (0.0429) & (0.0429) & (0.0479) & (0.0376) & (0.492) & (0.0361)\\
\addlinespace
128 & 4 & 0.2 & 0.328 & 0.381 & 0.393 & 1.25 & 1.11 & 0.63\\
 & & & (0.724) & (0.91) & (0.882) & (1.42) & (1.33) & (0.846)\\
128 & 6 & 0.2 & 0.192 & 0.208 & 0.227 & 0.178 & 0.815 & 0.247\\
 & & & (0.252) & (0.229) & (0.252) & (0.737) & (1.08) & (0.397)\\
128 & 8 & 0.2 & 0.154 & 0.166 & 0.181 & 0.128 & 0.517 & 0.153\\
 & & & (0.188) & (0.181) & (0.2) & (0.146) & (0.745) & (0.176)\\
\addlinespace
256 & 4 & 0.2 & 0.381 & 0.458 & 0.519 & 1.32 & 1.14 & 0.625\\
 & & & (0.86) & (0.859) & (0.825) & (1.45) & (1.3) & (0.783)\\
256 & 6 & 0.2 & 0.201 & 0.21 & 0.226 & 0.184 & 0.905 & 0.256\\
 & & & (0.238) & (0.221) & (0.242) & (1.3) & (1.17) & (0.333)\\
256 & 8 & 0.2 & 0.157 & 0.165 & 0.179 & 0.128 & 0.519 & 0.15\\
 & & & (0.175) & (0.174) & (0.195) & (0.137) & (0.859) & (0.163)\\
\addlinespace
512 & 4 & 0.2 & 0.567 & 0.634 & 0.695 & 1.37 & 1.19 & 0.749\\
 & & & (0.991) & (0.987) & (1.03) & (1.49) & (1.31) & (0.959)\\
512 & 6 & 0.2 & 0.199 & 0.212 & 0.226 & 0.478 & 0.884 & 0.276\\
 & & & (0.221) & (0.221) & (0.244) & (1.33) & (1.08) & (0.328)\\
512 & 8 & 0.2 & 0.155 & 0.165 & 0.182 & 0.129 & 0.549 & 0.15\\
 & & & (0.181) & (0.171) & (0.189) & (0.203) & (0.755) & (0.158)\\
\addlinespace
\bottomrule\end{tabular}\end{table}

\clearpage

\begin{table}[H]\centering\small
\caption{Fixed-scale Cauchy: median relative error (90th percentile), 50 trials per cell. Superscripts give failed runs; failures contribute $+\infty$. SRPR-s is the smooth-stage complex RI adaptation.}
\begin{tabular}{rrrllllll}
\toprule
$n$ & $N/n$ & $\sigma$ & WF & TWF & Median-TWF & SRPR-s & RQWF-T & RQWF-P\\
\midrule
128 & 4 & 0.05 & $\infty$$^{25}$ & 0.497 & 0.497 & 1.28 & 1.12 & 0.547\\
 & & & ($\infty$) & (0.945) & (0.999) & (1.5) & (1.32) & (0.866)\\
128 & 6 & 0.05 & 0.741$^{17}$ & 0.157 & 0.146 & 0.117 & 0.804 & 0.11\\
 & & & ($\infty$) & (0.269) & (0.174) & (0.152) & (1) & (0.25)\\
128 & 8 & 0.05 & 0.623$^{12}$ & 0.119 & 0.102 & 0.0807 & 0.439 & 0.0518\\
 & & & ($\infty$) & (0.184) & (0.113) & (0.0906) & (0.712) & (0.0603)\\
\addlinespace
256 & 4 & 0.05 & $\infty$$^{29}$ & 0.704 & 0.527 & 1.33 & 1.19 & 0.638\\
 & & & ($\infty$) & (1.21) & (1.19) & (1.44) & (1.3) & (0.905)\\
256 & 6 & 0.05 & $\infty$$^{26}$ & 0.169 & 0.143 & 0.166 & 0.886 & 0.103\\
 & & & ($\infty$) & (0.266) & (0.157) & (1.34) & (1.13) & (0.179)\\
256 & 8 & 0.05 & $\infty$$^{30}$ & 0.128 & 0.103 & 0.0796 & 0.575 & 0.0528\\
 & & & ($\infty$) & (0.168) & (0.116) & (0.0853) & (0.843) & (0.0572)\\
\addlinespace
512 & 4 & 0.05 & $\infty$$^{46}$ & 0.908 & 0.761 & 1.42 & 1.23 & 0.633\\
 & & & ($\infty$) & (1.36) & (1.25) & (1.5) & (1.39) & (0.786)\\
512 & 6 & 0.05 & $\infty$$^{42}$ & 0.17 & 0.142 & 0.614 & 0.932 & 0.104\\
 & & & ($\infty$) & (0.84) & (0.157) & (1.27) & (1.13) & (0.162)\\
512 & 8 & 0.05 & $\infty$$^{38}$ & 0.132 & 0.105 & 0.0813 & 0.565 & 0.0516\\
 & & & ($\infty$) & (0.171) & (0.114) & (0.0857) & (0.83) & (0.0565)\\
\addlinespace
128 & 4 & 0.2 & $\infty$$^{37}$ & 1.17 & 1.11 & 1.36 & 1.33 & 0.905\\
 & & & ($\infty$) & (1.44) & (1.34) & (1.55) & (1.52) & (1.12)\\
128 & 6 & 0.2 & $\infty$$^{38}$ & 0.868 & 0.609 & 0.715 & 1.1 & 0.435\\
 & & & ($\infty$) & (1.28) & (1.09) & (1.35) & (1.38) & (0.705)\\
128 & 8 & 0.2 & $\infty$$^{38}$ & 0.492 & 0.405 & 0.239 & 0.898 & 0.231\\
 & & & ($\infty$) & (0.793) & (0.478) & (0.273) & (1.11) & (0.288)\\
\addlinespace
256 & 4 & 0.2 & $\infty$$^{49}$ & 1.32 & 1.24 & 1.48 & 1.37 & 0.94\\
 & & & ($\infty$) & (1.47) & (1.43) & (1.57) & (1.5) & (1.1)\\
256 & 6 & 0.2 & $\infty$$^{48}$ & 0.907 & 0.653 & 0.974 & 1.16 & 0.441\\
 & & & ($\infty$) & (1.27) & (1.18) & (1.32) & (1.35) & (0.68)\\
256 & 8 & 0.2 & $\infty$$^{47}$ & 0.554 & 0.423 & 0.259 & 0.977 & 0.233\\
 & & & ($\infty$) & (1.15) & (0.736) & (1.17) & (1.22) & (0.314)\\
\addlinespace
512 & 4 & 0.2 & $\infty$$^{50}$ & 1.39 & 1.3 & 1.53 & 1.4 & 0.958\\
 & & & ($\infty$) & (1.48) & (1.45) & (1.61) & (1.5) & (1.16)\\
512 & 6 & 0.2 & $\infty$$^{50}$ & 1.16 & 0.727 & 1.3 & 1.24 & 0.489\\
 & & & ($\infty$) & (1.37) & (1.3) & (1.44) & (1.38) & (0.749)\\
512 & 8 & 0.2 & $\infty$$^{50}$ & 0.61 & 0.423 & 0.272 & 1 & 0.24\\
 & & & ($\infty$) & (1.34) & (0.467) & (1.02) & (1.15) & (0.273)\\
\addlinespace
\bottomrule\end{tabular}\end{table}

\clearpage
For the clean and small-noise controls, Table~\ref{tab:fixed-controls} retains all 12 negative-control cells.
All six methods returned finite estimates on these 600 problems.
Large errors at low sampling and residual optimization error remain
{visible in the reported phase errors.}
\begin{table}[h]
\centering\small
\caption{Negative controls: median relative phase error, 50 paired
problems per cell, optimization budget 600. No numerical failures occurred.}
\label{tab:fixed-controls}

\begin{tabular}{rrllllll}
\toprule
$n$ & $N/n$ & WF & TWF & Median-TWF & SRPR-s & RQWF-T & RQWF-P\\
\midrule
\multicolumn{8}{l}{Noiseless}\\
128 & 4 & 0.0356 & 0.00122 & $5.6\!\times\!10^{-4}$ & 1.15 & 1.03 & 0.421\\
128 & 6 & $8.5\!\times\!10^{-4}$ & $3.7\!\times\!10^{-8}$ & $1.5\!\times\!10^{-8}$ & 0.00652 & 0.696 & 0.00942\\
128 & 8 & $5.7\!\times\!10^{-5}$ & $2.4\!\times\!10^{-11}$ & $8.6\!\times\!10^{-12}$ & $5.3\!\times\!10^{-4}$ & 0.175 & $2.9\!\times\!10^{-4}$\\
256 & 4 & 0.0532 & 0.00343 & 0.0022 & 1.33 & 1.06 & 0.498\\
256 & 6 & 0.00107 & $6.0\!\times\!10^{-8}$ & $2.1\!\times\!10^{-8}$ & 0.0239 & 0.751 & 0.00994\\
256 & 8 & $6.0\!\times\!10^{-5}$ & $2.5\!\times\!10^{-11}$ & $9.1\!\times\!10^{-12}$ & $8.9\!\times\!10^{-4}$ & 0.197 & $3.1\!\times\!10^{-4}$\\
512 & 4 & 0.093 & 0.011 & 0.00569 & 1.34 & 1.13 & 0.474\\
512 & 6 & 0.00101 & $5.8\!\times\!10^{-8}$ & $2.0\!\times\!10^{-8}$ & 0.0386 & 0.823 & 0.013\\
512 & 8 & $7.1\!\times\!10^{-5}$ & $3.2\!\times\!10^{-11}$ & $1.2\!\times\!10^{-11}$ & 0.00177 & 0.231 & $3.6\!\times\!10^{-4}$\\
\addlinespace
\multicolumn{8}{l}{Gaussian scale $10^{-4}$}\\
256 & 4 & 0.0429 & 0.00295 & 0.00163 & 1.24 & 1.07 & 0.5\\
256 & 6 & 0.00102 & $7.6\!\times\!10^{-5}$ & $7.7\!\times\!10^{-5}$ & 0.0346 & 0.742 & 0.0117\\
256 & 8 & $7.7\!\times\!10^{-5}$ & $6.2\!\times\!10^{-5}$ & $6.2\!\times\!10^{-5}$ & $7.9\!\times\!10^{-4}$ & 0.265 & $3.5\!\times\!10^{-4}$\\
\addlinespace
\bottomrule\end{tabular}

\end{table}

The fixed smoothing, sample split, and conservative initialization of
RQWF-T differ substantially from the practical solver, so these controls
do not isolate a single causal mechanism for their performance gap.
Conversely, the noiseless model does not have the positive local noise
density assumed by the main theorem. {It serves as a computational negative control.}

\clearpage
\section{Real-Data Experiments}
\label{app:real-measurements}
\subsection{Data and evaluation}
The measurement archive uses the \texttt{AmpSLM\_16x16} subset of
Rice's coherent transmission-matrix collection \citep{metzler2017coherent}.
Its loader reads
\texttt{XH\_train.mat} and \texttt{YH\_squared\_train.mat} as unsigned
8-bit values, transposes the recorded input patterns, and divides the
input values by 255. The input dimension is 256. The first 2,048
patterns are used for fitting and the next 1,024 for evaluation; this
{is the fixed sequential acquisition split.}
Fifty fixed detector indices are obtained by rounding 50 equally
spaced values from 512 to 65,024. They share the same input patterns
and acquisition, and are not assumed to be independent replications.

For each detector and each of 12 noise/SNR conditions, a Gaussian,
Student-$t_3$, or Cauchy vector $e$ is generated and transformed to
\[
 \widetilde e=
 \frac{\|y^{\rm meas}_{\rm fit}\|_2}{10^{\mathrm{SNR}/20}}
 \frac{e}{\|e\|_2},\qquad
 y_{\rm fit}=y^{\rm meas}_{\rm fit}+\widetilde e.
\]
The SNR grid is 15, 25, 35, and 45 dB. The per-realization normalization
couples the injected coordinates and does not preserve the fixed-scale
i.i.d. noise model used by the theorem or the new synthetic study.
All four methods share each perturbed training vector. The deterministic
seed is $20260923+17p+1009s+100003j$, where $p$ is detector index,
$s$ is SNR in dB, and $j=1,2,3$ indexes the noise family above.
Measured validation responses are not additionally perturbed, but their
native acquisition noise and possible model mismatch remain.

For an estimate $z$, the reported endpoint is
\[
 E_{\rm val}(z)=
 \frac{\big\||A_{\rm val}z|^2-y^{\rm meas}_{\rm val}\big\|_2}
 {\|y^{\rm meas}_{\rm val}\|_2},
\]
with the implementation's $10^{-12}$ denominator floor. We summarize
the median across the 50 detector pixels, not phase error, image PSNR,
or error relative to an independently measured complex transmission vector.
The archive's word ``clean'' denotes absence of the additional simulated
noise; it does not imply noise-free physical observations.

\subsection{Implementation details}
The suffix RD is introduced only to distinguish the archived algorithms
from the synthetic T/P recipes and from canonical published baselines.
No fit is changed or rerun in the integration. Each method uses 40 power
iterations initialized at $\mathbf 1/\sqrt n$. WF-RD uses positive
response weights; the other methods cap these at their empirical 0.95
quantile. With direction $v$, the squared initial radius is
$\sum_i |a_i^{{\top}}v|^2w_i/\sum_i |a_i^{{\top}}v|^4$ with numerical floors.
This weighted least-squares scale is not T's quantile radial solve or
P's median scale.

Write $u=Az$, $r=|u|^2-y$, and $b_0=\max\{\med(y),1\}$.
The common gradient form is $A^*(q\odot u)/N$, where
\[
 q_i=\begin{cases}
 r_i & \text{WF-RD},\\
 r_i\mathbf 1\{|r_i|\leq5\operatorname{mean}|r|\} & \text{TWF-RD},\\
 r_i\mathbf 1\{|r_i|\leq12\med|r|\} & \text{Median-TWF-RD},\\
 -b_0\psi_{1/2,\delta_t}(-r_i) & \text{RQWF-RD},
 \end{cases}
 \qquad
 \delta_t=b_0\max\{0.02,0.25/(1+t/50)^2\}.
\]
The TWF-RD labels therefore designate local residual-trimmed WF recipes,
not verified reproductions of canonical TWF or Median-TWF.
Backtracking starts at $0.1/b_0$ for the three reference recipes and
$0.5/b_0$ for RQWF-RD, halving up to 12 times. The reference recipes
accept against squared training residual, whereas RQWF-RD accepts against
the unsmoothed median check loss. Failure to accept terminates fitting.
Only training criteria drive the update and termination in the supplied code.
Iteration ceilings are 2,500 for WF-RD/RQWF-RD and 1,000 for the other two;
neither operator work nor time is matched. Recorded median attempted
iteration counts are 2,500, 62.5, 504.5, and 1,298, respectively.
The TWF-RD recipe reaches its ceiling in none of the 600 fits, so its
prediction error must be interpreted with this early termination behavior.

{The real input matrix and real power initialization keep the updates
in the real subspace. The study therefore evaluates a real intensity
predictor for held-out measurements.} Moreover real sensing entails conjugation ambiguity
for a general complex signal. The physical quantile model is not calibrated:
$\tau=1/2$ specifies the robust training loss, not a verified quantile of
the acquisition process. Native-noise-only controls, independent acquisitions,
and matched-compute SRPR/AdaIPL comparisons are absent from this archive.

\subsection{Results and validation}
Table~\ref{tab:real-complete} retains all 12 conditions and all four
methods, including the Student-$t_3$, 15 dB condition where Median-TWF-RD
has lower median error than RQWF-RD. The latter has lower medians than
WF-RD and TWF-RD in 12/12 conditions and than Median-TWF-RD in 11/12.
Its Cauchy medians remain near 0.33--0.34 across SNR levels, so the
results do not establish consistent signal recovery as injected noise
vanishes. We report descriptive medians and paired detector wins, without
independence-based significance claims across the 50 pixels.

\begin{table}[htbp]
\centering\small
\caption{All measured-data prediction results: median held-out relative
intensity RMSE across 50 fixed detector pixels. RD methods are defined
above and are not compute-matched.}
\label{tab:real-complete}

\begin{tabular}{llrrrr}
\toprule
Noise & SNR (dB) & WF-RD & TWF-RD & Med.-TWF-RD & RQWF-RD\\
\midrule
Gaussian & 15 & 0.35238 & 0.40385 & 0.35147 & 0.34643\\
Gaussian & 25 & 0.34426 & 0.41145 & 0.34375 & 0.33628\\
Gaussian & 35 & 0.34355 & 0.40608 & 0.34279 & 0.34031\\
Gaussian & 45 & 0.34263 & 0.41207 & 0.34224 & 0.33830\\
Student-$t_3$ & 15 & 0.34836 & 0.40483 & 0.34691 & 0.34763\\
Student-$t_3$ & 25 & 0.34334 & 0.41631 & 0.34183 & 0.33613\\
Student-$t_3$ & 35 & 0.34265 & 0.41064 & 0.34229 & 0.33926\\
Student-$t_3$ & 45 & 0.34261 & 0.41196 & 0.34224 & 0.33683\\
Cauchy & 15 & 0.35736 & 0.41945 & 0.35372 & 0.33278\\
Cauchy & 25 & 0.34556 & 0.41538 & 0.34590 & 0.33882\\
Cauchy & 35 & 0.34281 & 0.40640 & 0.34248 & 0.33379\\
Cauchy & 45 & 0.34276 & 0.41119 & 0.34238 & 0.33388\\
\bottomrule
\end{tabular}

\end{table}

The supplied archive contains R source, 2,400 fit records (600 paired
pixel/condition problems), 273,985 trace rows, 48 method-level summary
rows, metadata, and its original plot. Checks establish unique complete
keys, identical per-condition noise metadata across methods, declared
dimensions and ceilings, finite metrics, monotone trace indices, and
SNR consistency from the logged norms. All three supplied validation
metrics are reaggregated: the largest absolute discrepancy from the
supplied summary is $5.56\times10^{-16}$.
The original raw MAT files and fitted vectors are not included in this
archive. {These checks establish consistency of the supplied logs. Refitting
requires the original MAT measurements and recorded solver configuration.} Original source files and their hashes are retained separately
from the redrawn manuscript figure and derived tables.

\clearpage

\par\begingroup
\section{Implementing the theoretical specification}
\label{app:theory-protocol}
This protocol instantiates the fixed-parameter theoretical algorithm.
It fixes normalization, noise centering, data use, tuning, and numerical
accuracy before reconstruction errors are examined. It is separate from
the finite-budget empirical benchmark.
\begin{enumerate}
\item Generate proper $\mathcal{CN}(0,I_n)$ sensing, unit-energy signals,
and population-centered errors $\varepsilon=\sigma[Z-Q_\tau(Z)]$ at fixed
$\sigma$. Retain signed responses. State whether the experiment uses the
independent blocks of Algorithm~\ref{alg:rqwf} or the all-observation
variant of Proposition~\ref{prop:full-reuse}.
\item Fix $c,\delta,\eta$ and the update count in advance. For T, obtain
direction from $D$, calibrate on $V$, and update on $U$; for the full-reuse
variant, use all observations for these same operations. The prescribed
step must satisfy the applicable density-bound condition.
\item For numerical approximations, record eigenvector and radial
certificates and the gradient error required by the corresponding
numerical theorem. The full-reuse proposition as stated uses exact
initialization and exact gradients; numerical tolerance transfer to that
variant needs its own explicit error conditions.
\item Report all failures and the conditions checked. The deterministic
schedule \eqref{eq:finite-schedule} is a sufficient split-sample reference.
For a separately predeclared empirical budget, retain the optimization
term rather than replacing it by an asymptotic statistical floor.
\end{enumerate}
\par\endgroup

\clearpage
\section{Supplementary Results}
\label{app:audit}

\subsection{Historical experiments}
This section concerns earlier, separately configured experiments, not the
fixed-scale v2 suite in the main text. Most archived intensity suites set
\begin{equation}
 \varepsilon=\xi\frac{\|(|a_i^*x_\star|^2)_{i=1}^m\|_2}
                       {\|\xi\|_2\,10^{\mathrm{SNR}/20}}.
 \label{eq:snr}
\end{equation}
This empirical energy-SNR normalization introduces a shared random scale
depending on clean responses, unlike the independent fixed-scale noise
in our theorem and new experiments. Cross-law rankings are protocol-specific.

\begin{figure}[t]
\centering
\includegraphics[width=\linewidth]{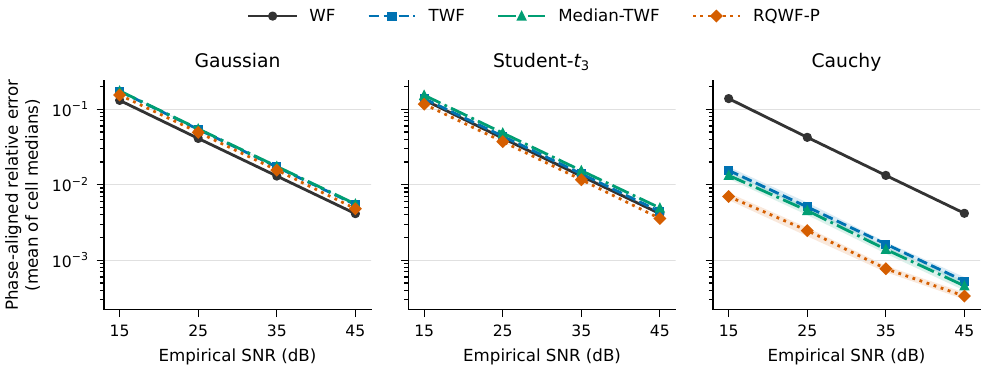}
\caption{Historical SNR-normalized recovery; unequal iteration ceilings.
These observations are separate from the fixed-scale main comparison.}
\label{fig:noise}
\end{figure}
\begin{figure}[t]
\centering
\includegraphics[width=\linewidth]{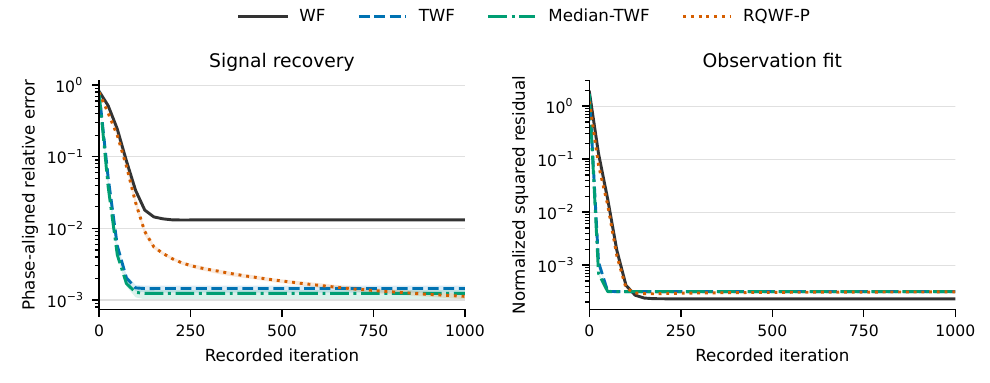}
\caption{Historical Cauchy trajectories: common iterations, not common
operator work. Squared residual is an observation-fit diagnostic, not
every method's training objective.}
\label{fig:trajectories}
\end{figure}
Tables~\ref{tab:noise} and \ref{tab:loss} preserve the original numerical
summaries, now represented by Figures~\ref{fig:noise} and
\ref{fig:trajectories} in this appendix. The figure script reproduces every
entry to the reported six decimal places.
Table~\ref{tab:noise} averages nine cell medians at 25 dB, each from 50 trials;
WF/RQWF-P use 2,500-step ceilings and TWF/Median-TWF use 1,000.
Table~\ref{tab:loss} pools 450 paired Cauchy problems at iteration 1,000.
Its normalized squared residual is
$\sum_i(y_i-|a_i^*z_k|^2)^2/\sum_i|a_i^*x_\star|^4$.
{The common-iteration checkpoints report recovery accuracy; the matched-work
comparison is given in Section~\ref{sec:experiments}.}

For the bootstrap intervals in Figure~\ref{fig:noise}, each replicate draws 50 trial keys with
replacement within each of the nine fixed cells, shares the draw across
the four methods, and averages the nine resulting medians. Cells are not
resampled or weighted by their error. For Figure~\ref{fig:trajectories},
each replicate draws 450 problem keys with replacement from the pooled
study and retains each selected problem's entire recorded trajectory,
both diagnostics, and all four methods. Thus pairing is preserved across
methods, time, and diagnostics. Each figure uses its own NumPy PCG64 stream
initialized at seed 20260914 and 2,000 replicates; the bands are the
2.5th and 97.5th percentiles at each plotted point, not simultaneous bands
or a multiple-comparison significance test.

The script checks $(n,m,m/n,\mathrm{SNR},\mathrm{trial},\mathrm{seed})$,
shared noise metadata, unique method/time records, and finite outcomes.
The common noise slice has 1,800 problems per noise law, with no missing
method records. All 450 trajectory problems have every common 25-step
record through 1,000. The duplicated method-name column agrees exactly.
The noise archive copies differ only in text serialization and contain
identical parsed records; the full trajectory copies are byte-identical.
Only one source per study is analyzed. The two figures use existing
{observations, with bootstrap uncertainty computed by resampling problem IDs.}
\begin{table}[t]
\caption{Recovery error at 25 dB.}
\label{tab:noise}
\centering\small
\begin{tabular}{lrrrr}
\toprule
Noise & WF & TWF & Median-TWF & RQWF-P\\
\midrule
Gaussian & 0.040946 & 0.054026 & 0.054850 & 0.049350\\
Student-$t_3$ & 0.041246 & 0.043837 & 0.048351 & 0.037168\\
Cauchy & 0.042356 & 0.005074 & 0.004543 & 0.002468\\
\bottomrule
\end{tabular}
\end{table}
\begin{table}[t]
\caption{Cauchy recovery at 1,000 iterations.}
\label{tab:loss}
\centering\small
\begin{tabular}{lrr}
\toprule
Method & Phase error & Normalized squared residual\\
\midrule
WF & 0.013134 & 0.000231\\
TWF & 0.001446 & 0.000316\\
Median-TWF & 0.001236 & 0.000316\\
RQWF-P & 0.001124 & 0.000312\\
\bottomrule
\end{tabular}
\end{table}

\subsection{Archive coverage and limitations}
{This section records the configurations of the historical RQWF-P
implementations; Appendix~\ref{app:e0-pilot} describes the structure-aligned pilot.} The intensity grids
and trajectory archive use their supplied configurations; the repository
follow-up studies use a separate configurable implementation.
Their result files and configurations must be identified separately.
The legacy code name \texttt{run\_rqwf\_theory} does not designate RQWF-T:
its clipping threshold is empirical, radial and update bandwidths depend on
data and can differ, and its finite power iteration and bounded radial search
do not provide the certificates in Appendix~\ref{app:numerics}.
Its optional truth-based stopping also differs from a fixed iteration count.

The production archives use all-data spectral initialization, amplitude
gates, optional residual gates, and/or annealing. In the archived intensity
RQWF-P, $q_{\rm trim}=1$ disables residual-quantile trimming while retaining
amplitude gates. {The archived radius uses the marginal-response quantile heuristic.} Data-selected clipping and bandwidth, a fixed
number of power iterations, and iterate-dependent gates require separate
{analysis beyond the fixed-parameter algorithm.}

The additional Student-$t_3$ comparison with SRPR contains 2,820 paired problems and
14,100 method records, including dimensions up to 2,048. {The available grid omits $n=2048$, $m/n\in\{12,16\}$.}
All methods use truth-based early stopping at phase error 0.045, checked
once every 25 iterations. At $m/n=4$, archived SRPR reaches that threshold in
351/360 problems (97.50\%), compared with 207/360 (57.50\%) for RQWF-P.
The archived SRPR baseline is a local pseudo-Huber gradient method with
backtracking, not a verified reproduction of the full published solver.
{The complete two-stage SRPR comparisons are reported in the matched-budget study.}

Table~\ref{tab:coverage} counts parameter/noise configurations with trial
keys after within-suite deduplication. {Each suite is deduplicated by its own parameter/noise and trial keys.}
\begin{table}[h]
\caption{Archive coverage.}
\label{tab:coverage}
\centering\small
\begin{tabular}{lrrl}
\toprule
Suite & Problems & Method records & Audit status\\
\midrule
Noiseless intensity & 900 & 3,600 & Complete supplied grid\\
Gaussian intensity & 3,600 & 14,400 & Complete supplied grid\\
Student-$t_3$ intensity & 1,800 & 7,200 & Complete supplied grid\\
Cauchy intensity & 1,800 & 7,200 & Complete supplied grid\\
Cauchy plus positive outliers & 1,350 & 5,400 & Complete supplied grid\\
Noiseless plus positive outliers & 1,775 & 7,100 & Partial extension\\
Student-$t_3$ with SRPR & 2,820 & 14,100 & Missing cells; 43 errors\\
Cauchy loss trajectories & 450 & 1,800 & Duplicate ZIP copy removed\\
Repository follow-up studies & 190 & 620 & Small matched studies\\
\bottomrule
\end{tabular}
\end{table}
The original four-method intensity grid uses 50 trials per cell. Noiseless
and Gaussian experiments have ratios 3--8; the heavy-tail grid has ratios
6, 7, 8. Noisy grids use 15, 25, 35, and 45 dB. WF and RQWF-P have 2,500-step
ceilings, whereas TWF and Median-TWF have 1,000-step ceilings. The separate
SRPR suite changes RQWF-P's ceiling to 1,000 and uses threshold 0.045 for
truth-based stopping. {Results are grouped by their respective iteration and stopping protocols.}

The two supplied full trajectory files have identical SHA-256 hashes; they
are one study. The noiseless-outlier ``full'' and ``fractions'' files overlap
on 3,600 method records with exactly matching errors. Their union has 7,100
records. Despite the directory name, there are no 30\% contamination records;
the 20\% condition has only 25 of 50 trials at $n=512,m/n=8$. The SRPR suite
has 38 of 40 planned dimension/ratio cells: 100 trials per cell at
$n\leq512$ and 30 at larger $n$. Its 43 error records are all WF runs at
ratios 2, 2.5, or 3.

Response contamination is a separate stress test.
The supplied outlier generator adds positive uniform values, scaled by
signal energy, at randomly selected indices. {The contamination indices and amplitudes are sampled by this fixed generator.} With dense Cauchy noise normalized
to 35 dB before adding outliers, the 10\% condition gives success at
phase error 0.045 in 449/450 RQWF-P trials, 399/450 Median-TWF trials,
291/450 TWF trials, and 0/450 WF trials. All four methods have zero success
at 50\% and 100\% contamination. The noiseless-outlier union has RQWF-P
success 365/425 at the incomplete 20\% condition. Because these runs stop
using truth-based error, successful final errors are stopping outcomes,
not fully optimized precision measurements.

\subsection{Pilot study}
\label{app:e0-pilot}
A separate implementation, RQWF-T/1.0, uses disjoint data-independent
$D/V/U$ blocks, fixed response cap $c=4$, a shared bandwidth
$\delta=N^{-1/2}$ for radial calibration and refinement, radial bisection,
and ungated updates on the same $U$, without unit-sphere projection or
truth-based stopping. Implementation checks include 45 complex directional
finite differences at $\tau\in\{0.25,0.5,0.75\}$; the maximum scaled
discrepancy is $1.079\times10^{-7}$. 

The pilot uses unit signals, $n=64$, $N/n\in\{4,8\}$, two paired seeds
per cell, and independent Gaussian, Student-$t_3$, or Cauchy errors with
fixed population scale $\sigma=0.05$ and $\tau=1/2$.
There is no realized-SNR normalization. RQWF-T/1.0 uses split fractions
$0.4/0.2/0.4$, step $\eta=0.02$, and 150 updates; RQWF-P/1.0 is a
separately configured empirical comparator.
Table~\ref{tab:e0-pilot} reports all six cells, without selecting
favorable outcomes. {All 24 method runs returned the phase errors reported in the table.}

\begin{table}[H]
\caption{Fixed-scale pilot.}
\label{tab:e0-pilot}
\centering\small
\begin{tabular}{lrrr}
\toprule
Noise & $N/n$ & RQWF-T/1.0 & RQWF-P/1.0\\
\midrule
Gaussian & 4 & 1.0617 & 0.7360\\
Gaussian & 8 & 0.5912 & 0.0306\\
Student-$t_3$ & 4 & 0.9045 & 0.3610\\
Student-$t_3$ & 8 & 0.6713 & 0.0419\\
Cauchy & 4 & 0.9045 & 0.6147\\
Cauchy & 8 & 0.7648 & 0.0839\\
\bottomrule
\end{tabular}
\end{table}

Entries are median relative phase errors over two seeds, not a
well-powered ranking. Equivalent operator budgets are recorded but not
matched. The pilot also fails the main theorem's step-size condition:
since $\kappa\leq f(0)\leq M_R$, its sufficient bound obeys
$\kappa/(1024M_R^2)\leq1/[1024f(0)]<0.000154$ for these three laws,
whereas the implemented step is $0.02$.
The eigensolver checks a relative eigenvector residual, not the
leading-eigenvalue deficit required by Proposition~\ref{prop:inexact}.
Radial bisection also allows interval-width stopping, so the returned
KKT residual must be checked separately.
{The pilot records this computational path and its remaining recovery error.}

\subsection{Linear-model diagnostics}
\label{sec:density-scaling-experiments}

We examine density and sample-size effects in an auxiliary complex-linear
quantile model,
\[
q_x(a)=\operatorname{Re}(a^*x),
\]
implemented through the equivalent real design
$X=[\operatorname{Re}(A),-\operatorname{Im}(A)]$.
The noise follows a population-quantile-centered Student-$t_3$ distribution.
We use $n\in\{128,256,512\}$, sampling ratios
$m/n\in\{4,6,8,12\}$, target densities
$\kappa_\tau\in\{0.5,1,2,4\}$, and quantile levels
$\tau\in\{0.25,0.50,0.75\}$. Each cell contains 30 paired trials, with
WF, TWF, Median-WF, and RQWF evaluated on the same simulated problems.
{This auxiliary study examines density and sample-size effects in the
complex-linear response model above.}

\begin{figure}[H]
\centering
\includegraphics[width=\linewidth]{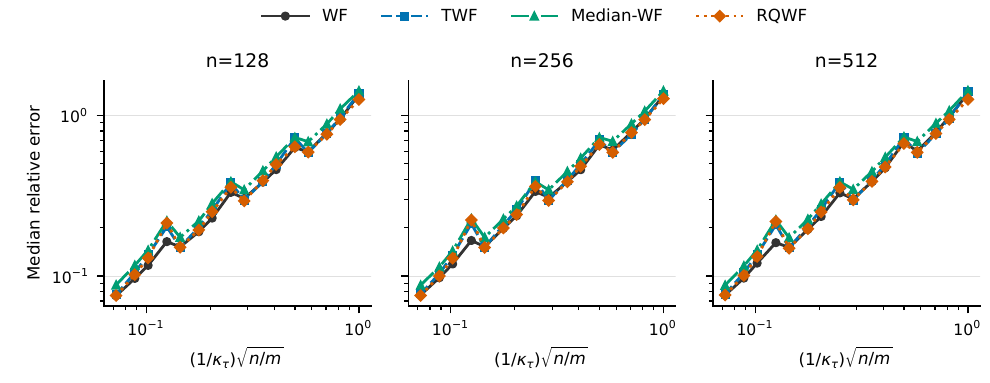}
\caption{Linear-model scaling at $\tau=0.25$.}
\label{fig:linear-0p25-scaling}
\end{figure}

\medskip
Figure~\ref{fig:linear-0p25-scaling} reports the scaling diagnostic at $\tau=0.25$.
The horizontal axis is $(1/\kappa_\tau)\sqrt{n/m}$, and the vertical axis is
the median relative parameter error over 30 paired trials per cell. The panels
correspond to $n=128,256,512$ and retain all tested density and sampling
settings. The alignment across dimensions is approximate and is used only as
a scaling diagnostic.

\begin{figure}[H]
\centering
\includegraphics[width=\linewidth]{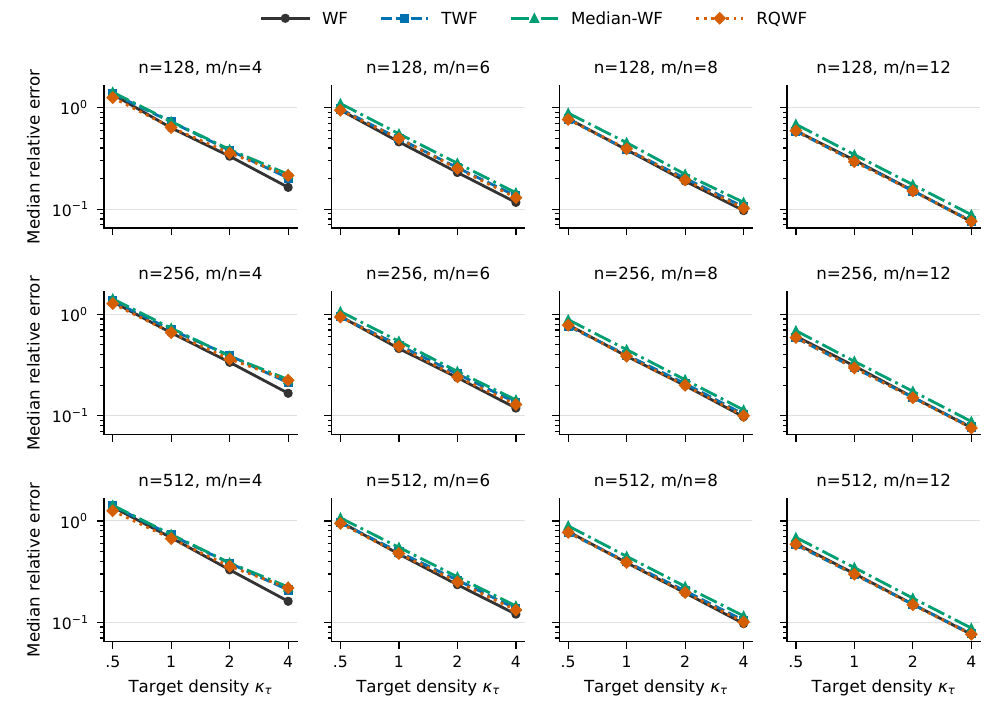}
\caption{Linear-model density grid at $\tau=0.25$.}
\label{fig:linear-0p25-density}
\end{figure}

\medskip
Figure~\ref{fig:linear-0p25-density} reports the density grid at $\tau=0.25$.
Rows correspond to $n=128,256,512$, columns correspond to
$m/n=4,6,8,12$, and each curve varies $\kappa_\tau$ over
$\{0.5,1,2,4\}$. Errors decrease as the sampling ratio increases, while
smaller target density generally corresponds to a harder estimation problem.
No cells are removed or cropped.

\begin{figure}[H]
\centering
\includegraphics[width=\linewidth]{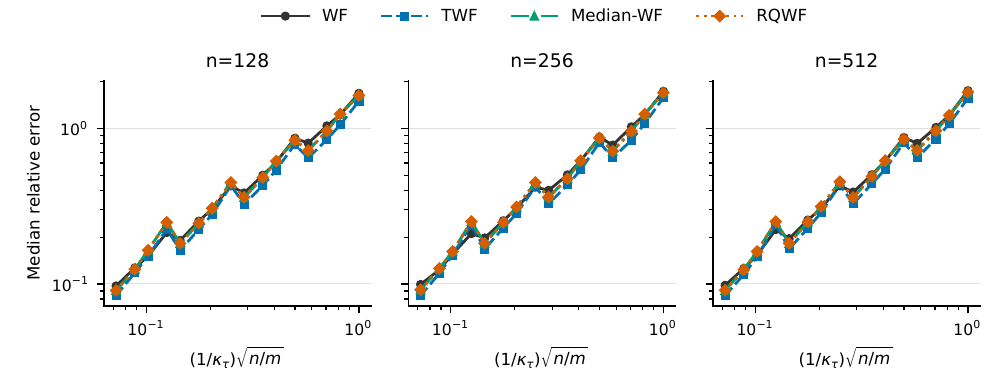}
\caption{Linear-model scaling at $\tau=0.50$.}
\label{fig:linear-0p50-scaling}
\end{figure}

\medskip
Figure~\ref{fig:linear-0p50-scaling} reports the scaling diagnostic at $\tau=0.50$.
Median relative parameter error is plotted against
$(1/\kappa_\tau)\sqrt{n/m}$ for $n=128,256,512$. Every plotted value is the
median of 30 paired trials. RQWF and Median-WF target the same conditional
quantile in this setting, and their paired outputs coincide in the supplied
implementation.

\begin{figure}[H]
\centering
\includegraphics[width=\linewidth]{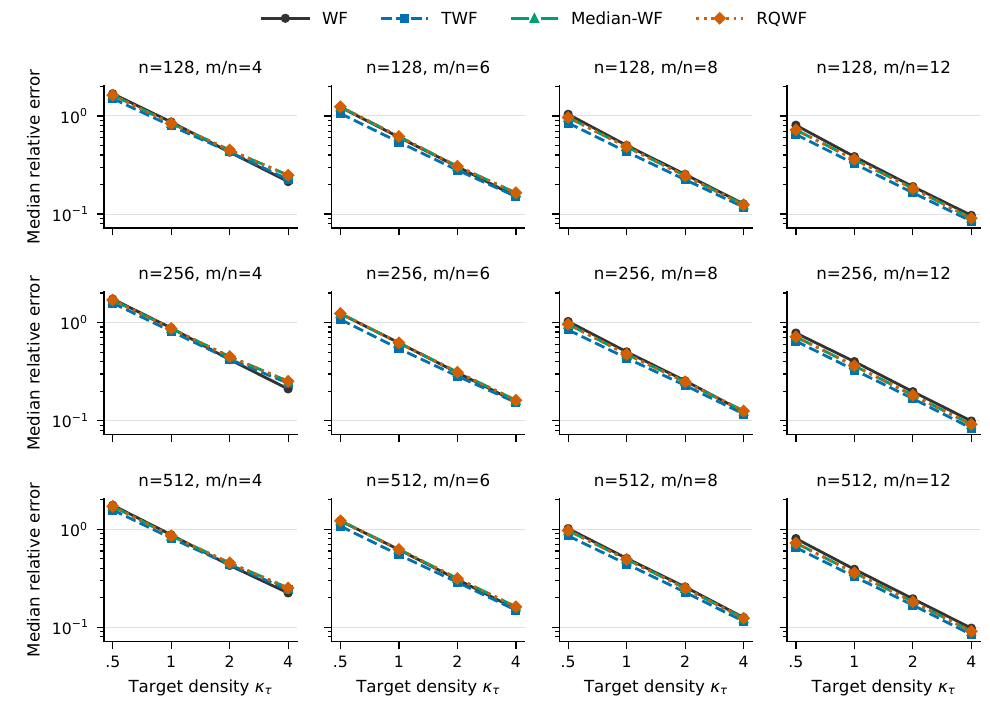}
\caption{Linear-model density grid at $\tau=0.50$.}
\label{fig:linear-0p50-density}
\end{figure}

\medskip
Figure~\ref{fig:linear-0p50-density} reports the density grid at $\tau=0.50$.
Each panel fixes $(n,m/n)$ and reports the median relative parameter error as
$\kappa_\tau$ varies. The cellwise display confirms that the aggregate trend
is not determined by one dimension or sampling ratio, although density,
finite-sample variation, and optimization error have not fully separated.

\begin{figure}[H]
\centering
\includegraphics[width=\linewidth]{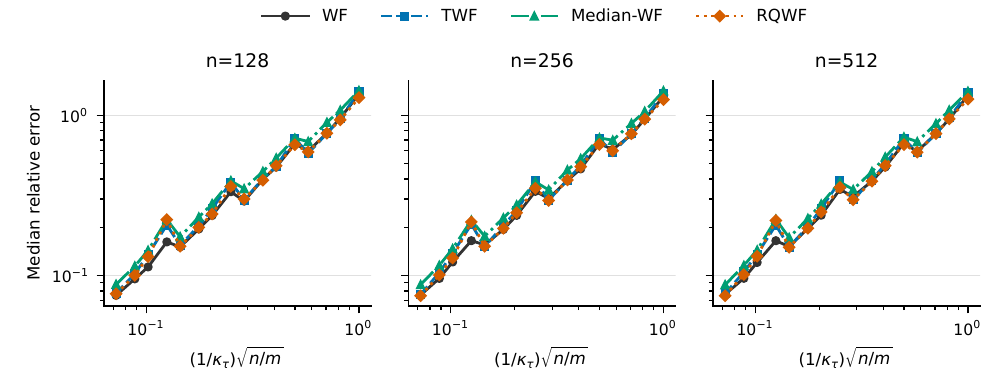}
\caption{Linear-model scaling at $\tau=0.75$.}
\label{fig:linear-0p75-scaling}
\end{figure}

\medskip
Figure~\ref{fig:linear-0p75-scaling} reports the scaling diagnostic at $\tau=0.75$.
The upper-quantile experiment uses the same dimensions, sampling ratios,
density levels, and 30 paired trials per cell. The rescaled curves exhibit
similar sample-size trends across dimensions, but their discrepancies remain
visible and are retained in the interpretation.

\begin{figure}[H]
\centering
\includegraphics[width=\linewidth]{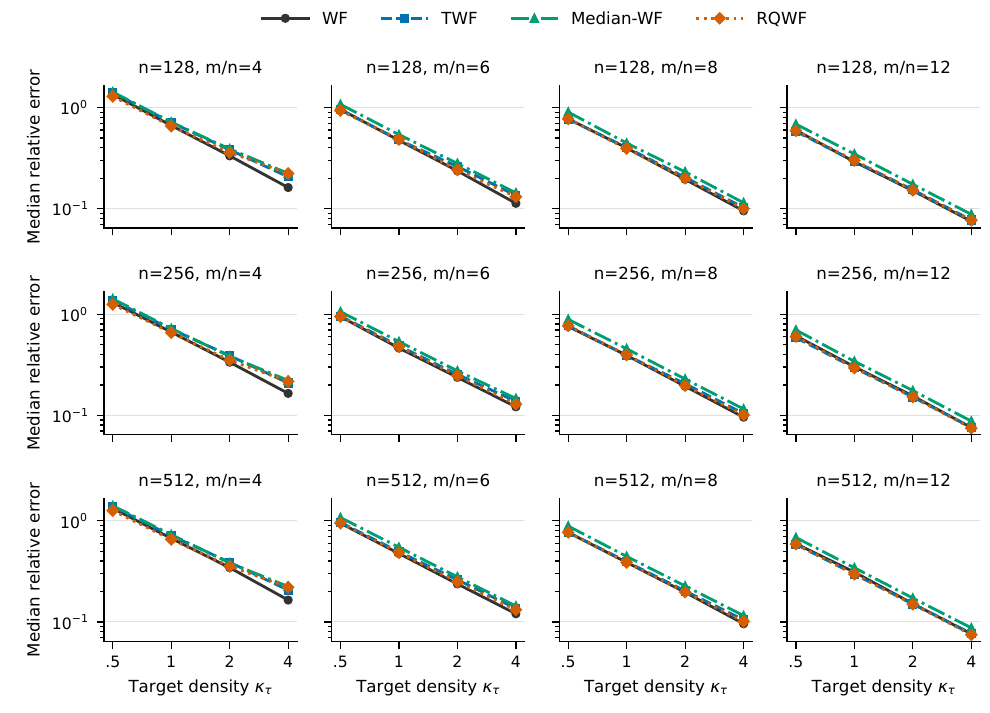}
\caption{Linear-model density grid at $\tau=0.75$.}
\label{fig:linear-0p75-density}
\end{figure}

\medskip
Figure~\ref{fig:linear-0p75-density} reports the density grid at $\tau=0.75$.
The panels show all 12 dimension--sampling-ratio combinations and all four
target-density levels. Methods are compared on identical paired trials within
each cell. Error decreases with increasing sample size, but the density
dependence is not identical across methods and cells.

\medskip
Taken together, the six plots support a decreasing-error trend with increasing
sample size and show a persistent dependence on the target density. They do
not establish an exact $m^{-1/2}$ law: the fixed-condition results remain
affected by finite-sample and optimization error. The collapse plots summarize
the joint trend, while the complete-grid plots retain the individual
dependence on $n$, $m/n$, $\kappa_\tau$, and $\tau$.

Across the full empirical program, the matched-budget bridge/baseline suite
shows RQWF-P's Cauchy advantage and identifies data reuse as a key practical
gain; the real-measurement study adds held-out intensity-prediction
improvements under injected noise. The independent fixed-scale suite shows
that prescribed non-median fits can improve selected asymmetric-noise cases.
{Together, these results support the practical relevance of conditional
quantiles. The finite-sample guarantees apply under the stated tuning,
initialization and sample conditions; Appendices~\ref{app:step-sensitivity}
and~\ref{app:small-step-long} report the corresponding step-size diagnostics.}

\clearpage

\par\begingroup
\section{Full observation reuse with fixed parameters}
\label{app:full-reuse}
All stages use the same independent observation pairs: direction
estimation, radial calibration, and refinement. We analyze the exact-solve
B1-reuse variant, retaining the original radial objective and ungated
updates. The additional adaptive modifications in RQWF-P are outside
this specification.

Use all $N$ observations to form
\[
\widehat M=N^{-1}\sum_{i=1}^Nw_c(Y_i)a_i a_i^*,
\]
choose a unit leading eigenvector $v_0$, and solve
\[
\widehat s=\arg\min_{s\ge0}N^{-1}\sum_{i=1}^N
\rho_{\tau,\delta}(Y_i-s|a_i^*v_0|^2),\qquad z_0=\sqrt{\widehat s}\,v_0.
\]
The updates use $z_{t+1}=z_t-\eta G_N(z_t)$ with this same data.
The clipping cap, bandwidth, and step are deterministic.

\subsection{Finite-sample statement under local noise regularity}
Under Assumption~\ref{ass:local}, use the effective constants
$M_R,\ell_R,\bar\beta_{\delta,R}$ in
\eqref{eq:effective-local}--\eqref{eq:local-bias}, and set
\[
\mu=\kappa/4,\quad L_R=8M_R,\quad
r_R=\min\{1/2,\kappa/(432\ell_R)\},\quad
a_R=\min\{1/2,\kappa/(24\ell_R)\}.
\]
Let $\zeta_0=\zeta/2$. With $m_D=N$ in
\eqref{eq:direction-deviation}, choose the spectral deviation bound
\[
t_D=C_c\left[\sqrt{\frac{n+\log(1/\zeta_0)}N}
+\frac{n+\log(1/\zeta_0)}N\right].
\]
For the same observations, write the gradient deviation bound from
\eqref{eq:deviation} with $m_U=N$ as
\begin{align*}
\Lambda_N&=n\log\!\left(
\frac{N[n+\log(N/\zeta_0)]^2}{\delta}\right)+\log(1/\zeta_0),\\
t_N&=C\left(\sqrt{\Lambda_N/N}+\Lambda_N/N\right).
\end{align*}
Choose $C_c$, depending only on the prescribed clipping cap $c$, and a
universal $C$ sufficiently large to dominate the respective concentration
bounds. The population spectral gap $\gamma_c$ has the positive
local-density lower bound in Theorem~\ref{thm:local-density}.
Define
\begin{align*}
d_D&=2t_D/\gamma_c,\qquad b_N=2\bar\beta_{\delta,R}+t_N,\\
q_N&=\frac4\kappa\left[
\bar\beta_{\delta,R}+(M_R+2\ell_R)d_D^2+\sqrt2\,t_N\right].
\end{align*}

\begin{proposition}[Fixed-parameter all-observation recovery]
\label{prop:full-reuse}
Suppose Assumption~\ref{ass:local} holds, $N\ge n$, $0<\zeta<1/4$,
$c>0$, and
\[
0<\delta\le\min\{1,R/2,\kappa/(4\ell)\},\qquad
0<\eta\le\mu/(4L_R^2).
\]
Assume the following sufficient conditions:
\begin{equation}
\begin{gathered}
t_D\le\gamma_c/4,\qquad
d_D\le\kappa/(16\sqrt3\ell_R),\qquad q_N\le a_R,\\
\sqrt2\,d_D+q_N\le r_R,\qquad
\sqrt3\,b_N/\mu\le r_R.
\end{gathered}
\label{eq:full-reuse-conditions}
\end{equation}
With probability at least $1-\zeta$, the scalar minimizer is unique,
the full-reuse initializer lies in the local basin, and simultaneously
for every integer $T\ge0$,
\begin{equation}
d(z_T,x_\star)
\le(1-\eta\mu)^{T/2}(\sqrt2\,d_D+q_N)
+\frac{\sqrt3}{\mu}(2\bar\beta_{\delta,R}+t_N).
\label{eq:full-reuse-recovery}
\end{equation}
\end{proposition}

\subsection{Uniform control of the radial problem}
For each deterministic unit direction $v$, let $b_a=|a^*v|^2$ and
$u_a=|a^*x_\star|^2$, and define
\begin{align*}
\widehat H_v(s)&=-N^{-1}\sum_i
\psi_{\tau,\delta}(Y_i-s|a_i^*v|^2)|a_i^*v|^2,\\
H_v(s)&=\mathbb E[m_\delta(sb_a-u_a)b_a].
\end{align*}
The latter is a deterministic population function indexed by $v$.
Direct substitution into the Wirtinger gradient gives
\begin{equation}
\widehat H_v(s)=\frac{\operatorname{Re}(v^*G_N(\sqrt{s}v))}{\sqrt{s}},
\qquad
H_v(s)=\frac{\operatorname{Re}(v^*\mathcal G_\delta(\sqrt{s}v))}{\sqrt{s}}.
\label{eq:radial-gradient-projection}
\end{equation}
The chain rule gives the same identity: the real gradient is $2G_N$,
whereas $d(\sqrt{s}v)/ds=v/(2\sqrt{s})$.

Let
\[
\mathcal E_G=\left\{
\sup_{\|z\|\le3/2}\|G_N(z)-\mathcal G_\delta(z)\|\le t_N\right\}.
\]
For $|s-1|\le a_R\le1/2$, we have $s\ge1/2$ and
$\|\sqrt{s}v\|\le\sqrt{3/2}<3/2$. On this single event,
\begin{equation}
\sup_{\|v\|=1}\sup_{|s-1|\le a_R}
|\widehat H_v(s)-H_v(s)|\le\sqrt2\,t_N.
\label{eq:uniform-radial-full-reuse}
\end{equation}
The bound therefore applies to the data-selected $v_0$.
Here $H_{v_0}$ is the population function $H_v$ evaluated at that
random direction; its definition uses the unconditional expectation.

For a deterministic direction of error
$\omega=\sqrt{1-|v^*x_\star|^2}$, the Gaussian moment calculation of
Lemma~\ref{lem:radial} and the effective score bounds in
Lemma~\ref{lem:local-score} give
\begin{align*}
|H_v(1)|&\le B_v:=\bar\beta_{\delta,R}+(M_R+2\ell_R)\omega^2,\\
H_v'(s)&\ge\kappa-\ell_R(6|s-1|+4\sqrt3\,\omega)
\ge\kappa/2
\end{align*}
when $|s-1|\le a_R$ and $\omega\le\kappa/(16\sqrt3\ell_R)$.
For completeness, the ingredients are
\[
\mathbb E[(b_a-u_a)b_a]=\omega^2,\quad
\mathbb E[(b_a-u_a)^2b_a]=4\omega^2,\quad
\mathbb E b_a^3=6,
\]
the quadratic remainder for $m_\delta$, and the one-sided slope bound
$f_\delta(t)\ge f_\delta(0)-\ell_R|t|$.
Differentiation under the expectation uses $f_\delta\le1/(2\delta)$ for
each fixed bandwidth; the slope bound itself relies only on the local
constants $M_R$ and $\ell_R$.

Set $q_v=4(B_v+\sqrt2t_N)/\kappa$. If $q_v\le a_R$, the slope bound gives
\[
H_v(1+q_v)\ge B_v+2\sqrt2t_N,\qquad
H_v(1-q_v)\le-B_v-2\sqrt2t_N.
\]
Equation~\eqref{eq:uniform-radial-full-reuse} preserves the strict signs
of these two derivatives. Since a Gaussian matrix with $N\ge n$ has
full column rank almost surely, at least one $b_i=|a_i^*v|^2$ is positive
for every nonzero direction, including a direction chosen from the data.
Consequently
\[
\widehat H_v'(s)=N^{-1}\sum_iK_\delta(Y_i-sb_i)b_i^2>0.
\]
Also $\widehat H_v(s)\to(1-\tau)N^{-1}\sum_i b_i>0$ as $s\to\infty$,
so the finite-sample scalar loss is strictly convex and coercive.
Its unique nonnegative minimizer lies in $[1-q_v,1+q_v]$.

\begin{proof}[Proof of Proposition~\ref{prop:full-reuse}]
Let $\mathcal E_D$ be the spectral deviation event with probability at
least $1-\zeta_0$. On this event,
$\omega_0=\sqrt{1-|v_0^*x_\star|^2}\le d_D$ by
Lemma~\ref{lem:spectral}. Lemma~\ref{lem:uniform} gives
$\Pr(\mathcal E_G)\ge1-\zeta_0$ under local density assumptions as well.
The events may depend on each other, but their intersection has
probability at least $1-\zeta$ by a union bound.

On this intersection, the radial argument above applies to $v_0$, with
$q_{v_0}\le q_N$. The phase-distance triangle inequality yields
\[
d(z_0,x_\star)\le\sqrt2\,\omega_0+|\sqrt{\widehat s}-1|
\le\sqrt2\,d_D+q_N\le r_R.
\]
For any point in this basin, $\|z\|\le3/2$. The population geometry and
$\mathcal E_G$ give, for the nearest-phase error $h$ with $e=\|h\|$,
\[
\operatorname{Re}\langle G_N(z),h\rangle\ge\mu e^2-b_Ne,
\qquad \|G_N(z)\|\le L_Re+b_N.
\]
Proposition~\ref{prop:local-contraction} is deterministic on this event
and applies simultaneously to every admissible initial point. Its
recursion
\[
e_{t+1}^2\le(1-\eta\mu)e_t^2+3\eta b_N^2/\mu
\]
keeps the iterates in the basin under \eqref{eq:full-reuse-conditions}
and proves \eqref{eq:full-reuse-recovery}. The argument therefore
allows the initializer to depend on the same observations as the
updates.
\end{proof}

\begin{corollary}[Dimension--sample rate with full reuse]
\label{cor:full-reuse-rate}
Fix the local regularity parameters and $c>0$. For sufficiently large
$C_\star$ depending only on those quantities, if
$N\ge C_\star n\log(N/\zeta)$, the full-reuse algorithm with
$\delta=N^{-1/2}$ and $0<\eta\le\kappa/(1024M_R^2)$ satisfies, with
probability at least $1-\zeta$, simultaneously for all $T\ge0$,
\begin{align}
d(z_T,x_\star)&\le r_R(1-\eta\kappa/4)^{T/2}\nonumber\\
&\quad+\frac C\kappa\left[
\sqrt{\frac{n\log(N/\zeta)}N}+\frac{n\log(N/\zeta)}N
+\frac{\ell\log(3R\sqrt N)+R^{-2}}N\right].
\label{eq:full-reuse-rate}
\end{align}
\end{corollary}
\begin{proof}
The spectral gap is bounded below by a positive constant fixed by the
model parameters. Retaining the failure-probability dependence gives
$t_D=O_c(\sqrt{(n+\log(1/\zeta))/N}+(n+\log(1/\zeta))/N)$, where the implicit constant depends only on the fixed cap $c$.
With $h_N=n\log(N/\zeta)/N$, the sample condition implies
$n+\log(N/\zeta)\le CN$ and therefore
$\Lambda_N=O(n\log(N/\zeta))$,
$t_D=O_c(\sqrt{h_N}+h_N)$, and $t_N=O(\sqrt{h_N}+h_N)$.
Moreover
\[
\bar\beta_{\delta,R}=\frac{\ell\log(3R\sqrt N)}{2N}
+\frac1{4R^2N}.
\]
Increasing $C_\star$ enforces the bandwidth restriction and every
condition in \eqref{eq:full-reuse-conditions}. Substitution into
\eqref{eq:full-reuse-recovery} proves the rate.
\end{proof}

The independent-direction proof has a dimension-free scalar radial
fluctuation, while the reused-data proof uses the larger uniform
quantity $t_N$. The leading recovery order remains the same; this
does not establish better finite-sample constants. The statements
concern exact spectral and scalar solutions with fixed parameters.
Empirical clipping, median-radius replacement, gates, annealing,
and numerical error tolerances require additional analysis.
\par\endgroup

\clearpage

\par\begingroup
\section{Targeted initialization and refinement comparison}
\label{app:revision-stage}
To distinguish the initialization gap from subsequent progress, we
report the archived paired diagnostic at $n=256$, $N=2048$,
$\tau=1/2$, and Cauchy scale $0.05$. The 20 problems use the production
problem IDs, seeds, fixed configuration, and unchanged T/B1/P kernels.
All three methods use the same problem in each pair. The diagnostic
{was reproduced with Python 3.12.14 and NumPy 2.3.5 for this condition.}

\begin{table}[htbp]

\centering\small
\caption{Median relative phase error over 20 paired problems. Budgets
are charged full-data matrix-vector equivalents, including initialization.}
\label{tab:revision-stage}
\begin{tabular}{lrrrr}
\toprule
Method & After initialization & 600 & 1200 & 2400\\
\midrule
RQWF-T & 0.955499 & 0.610729 & 0.521952 & 0.392328\\
B1-reuse & 0.709503 & 0.354654 & 0.058098 & 0.054569\\
RQWF-P & 0.789209 & 0.052730 & 0.050905 & 0.051576\\
\bottomrule
\end{tabular}
\end{table}

An initialization gap is already visible. Refinement trajectories differ
as well: P starts with a larger median error than B1 but improves much
faster at the early checkpoint, while B1 is close to P by budget 2400.
T continues to improve at each reported checkpoint. Median initialization
costs are 102.575, 257, and 100, and the corresponding median numbers of
committed refinement updates at budget 2400 are 2868, 1071, and 1150.
Thus matched operator budget is distinct from matched update count or
wall-clock time. All 60 fits have finite endpoints; none was removed
based on its error.

These observations describe the tested trajectories and do not assign
an order-independent causal percentage to initialization versus
refinement. The experimental step $0.02$ is not certified by the
sufficient step restriction, and these runs are not a numerical
verification of Proposition~\ref{prop:full-reuse}. In the stated Cauchy
cell $f(0)=1/(\pi\,0.05)$, so the theorem's admissible upper step is at
most $1/[1024f(0)]\simeq1.534\times10^{-4}$. The reported median
initial distances also exceed the guaranteed basin upper bound $1/2$.
Appendix~\ref{app:integrated-results} reports a separate R component
study with 50 main-condition problems and 11 additional Cauchy conditions.
Its records and summaries are kept separate from this Python diagnostic.
\par\endgroup

\clearpage

\par\begingroup
\section{Paired component and full-reuse experiments}
\label{app:integrated-results}
\subsection{Design and reporting}
We report a separate R study with 50 paired problems at $n=256$,
$N=2048$, Cauchy scale $0.05$, and $\tau=1/2$. Each problem uses
eight direction/radius/refinement combinations, a reuse-only control,
two degraded starts, and three common-scale controls: 700 fits.
An additional 11 Cauchy conditions use $n\in\{128,256\}$,
$N/n\in\{4,8,16\}$, and scales $\{0.05,0.20\}$, excluding the main
condition, with 20 problems and five methods per condition: 1,100 fits.
The supplied records contain 1,800 fits and 21,600 checkpoints, all
with finite recorded errors and status \texttt{ok}. This status denotes
computational completion, not successful statistical recovery.
The archived Python diagnostic in Appendix~\ref{app:revision-stage}
is a separate study; its problems are not pooled with these R records.

In a three-letter label, the choices refer to direction, radius and
refinement, respectively. T uses a fixed cap $4$, an eigendecomposition,
the scalar radial fit with $\delta=N^{-1/2}$, a fixed step $0.02$,
and ungated updates on the update split. The split fractions are
$(0.4,0.2,0.4)$. P uses the response-based cap, 50 power updates,
the median-response radius, and full-data gated refinement with
annealing. B1-reuse uses all observations at every stage while
retaining the T choices. A degraded start uses five P direction
updates and half the P radius.

Checkpoints comprise total operator budgets 600/1200/2400, the same
refinement-only budgets, and 0/50/100/250/500/1000 updates.
The work proxy charges Gram construction and matrix-vector products;
it does not equate eigendecomposition or scalar work with elapsed time.
Total budgets include initialization. Medians average the central
two order statistics for even sample sizes; quartiles use linear
interpolation (R type 7). These summaries are recomputed from the
individual records; the supplied R summaries used inverse-ecdf
quantiles (type 1). Algorithmic type-8 clipping quantiles are unchanged.
Paired intervals use 20,000 problem-level percentile bootstrap draws.

\begin{table}[htbp]

\centering\small
\caption{Main R condition: median relative phase error over 50 paired
problems. Last column: updates completed at total operator budget 2400.}
\label{tab:integrated-main}
\begin{tabular}{lrrrrr}
\toprule
Method & Initial & 600 & 1200 & 2400 & Updates\\
\midrule
\texttt{TTT} & 0.93558 & 0.58305 & 0.44596 & 0.37331 & 2868\\
\texttt{TTP} & 0.93558 & 0.13465 & 0.05611 & 0.05451 & 1148\\
\texttt{TPT} & 1.04675 & 0.60867 & 0.47656 & 0.39507 & 2869\\
\texttt{TPP} & 1.04675 & 0.12683 & 0.05496 & 0.05377 & 1148\\
\texttt{PTT} & 0.71771 & 0.34389 & 0.30032 & 0.30665 & 2871\\
\texttt{PTP} & 0.71771 & 0.05156 & 0.05166 & 0.05230 & 1149\\
\texttt{PPT} & 0.78860 & 0.33225 & 0.29201 & 0.29927 & 2872\\
\texttt{PPP} & 0.78860 & 0.05229 & 0.05137 & 0.05193 & 1150\\
\texttt{B1-reuse} & 0.71485 & 0.37341 & 0.05863 & 0.05433 & 1071\\
\texttt{D-T} & 0.97418 & 1.03079 & 1.05287 & 1.06262 & 2984\\
\texttt{D-P} & 0.97418 & 0.77421 & 0.70260 & 0.64320 & 1195\\
\bottomrule
\end{tabular}
\end{table}

\subsection{Initialization, refinement and component contrasts}
At total budget 2400, TTT, PPP and B1-reuse have median errors
$0.37331$, $0.05193$ and $0.05433$, respectively.
Both PPP and B1-reuse improve on TTT in all 50 pairs. The median
paired differences are $-0.31970$ and $-0.31853$, with 95\% bootstrap
intervals $[-0.38773,-0.28518]$ and $[-0.38458,-0.28342]$.

TT initialization has median error $0.93558$, versus $0.78860$ for PP.
Holding TT initialization and using P refinement gives TTP error
$0.05451$; PP initialization with T refinement gives PPT error
$0.29927$. Under these module definitions and finite budgets,
changing refinement gives a larger improvement than changing
initialization alone. P refinement bundles full-data use, gates and
annealing; this comparison does not isolate their individual effects.
The reuse-only control separately shows that full reuse can retain
much of the observed gain. The refinement-only and fixed-update
comparisons are shown in Figure~\ref{fig:integrated-main}.

For each problem, we average log-error contrasts across the four
contexts of each factor in the native $2^3$ design, then exponentiate
their mean across problems. The resulting error ratios for direction,
radius and refinement are $0.655$, $0.997$ and $0.177$.
Pairwise and three-way contrasts are retained in the analysis records.
These ratios describe the tested module substitutions, rather than
additive percentages of the algorithm's total gain.

The degraded D-T and D-P median errors are $1.06262$ and $0.64320$;
P refinement does not fully repair these starts at the tested budget.
For the common-scale controls, the initial vector is unchanged and
P bandwidth uses the same response-derived reference scale.
Median paired changes from the native TTP, PTP and D-P configurations
are $-0.00027$, $-0.00042$ and $-0.00658$. Thus the normal-start
comparisons are little affected by this bandwidth-scale control.

\subsection{Across-condition comparison and scope}
Table~\ref{tab:integrated-grid} gives conditionwise medians.
Across all 12 conditions, PPP--TTT, B1-reuse--TTT and TTP--TTT
have negative median paired differences in every condition and
269 wins in 270 condition--problem pairs. PPP--PPT has 270 wins.
These counts summarize the tested conditions; no pooled
cross-condition confidence interval is used. Some seeds are shared
between different conditions. Figure~\ref{fig:integrated-grid}
shows the medians and interquartile ranges.

\begin{table}[htbp]

\centering\small
\caption{Median errors at total operator budget 2400. The
$n=256$, $N/n=8$, scale-$0.05$ condition uses 50 pairs;
each other condition uses 20. All use Cauchy noise and $\tau=1/2$.}
\label{tab:integrated-grid}
\begin{tabular}{rrr|rrrrr}
\toprule
$n$ & $N/n$ & Scale & TTT & TTP & PPT & PPP & B1-reuse\\
\midrule
128 & 4 & 0.05 & 1.30412 & 0.96845 & 1.09787 & 0.55280 & 0.28456\\
128 & 8 & 0.05 & 0.36011 & 0.05360 & 0.26939 & 0.04980 & 0.05100\\
128 & 16 & 0.05 & 0.06855 & 0.02713 & 0.06855 & 0.02691 & 0.02732\\
256 & 4 & 0.05 & 1.28885 & 1.06738 & 1.06287 & 0.58720 & 0.33460\\
256 & 8 & 0.05 & 0.37331 & 0.05451 & 0.29927 & 0.05193 & 0.05433\\
256 & 16 & 0.05 & 0.06883 & 0.02635 & 0.06883 & 0.02617 & 0.02682\\
128 & 4 & 0.20 & 1.50072 & 1.14969 & 1.35407 & 0.90386 & 0.92776\\
128 & 8 & 0.20 & 1.05038 & 0.37028 & 0.86501 & 0.21372 & 0.22779\\
128 & 16 & 0.20 & 0.28904 & 0.10839 & 0.29111 & 0.10785 & 0.11291\\
256 & 4 & 0.20 & 1.47922 & 1.14902 & 1.31937 & 0.91311 & 0.94312\\
256 & 8 & 0.20 & 1.12910 & 0.41284 & 0.93572 & 0.21052 & 0.22755\\
256 & 16 & 0.20 & 0.30097 & 0.10885 & 0.29643 & 0.10912 & 0.11202\\
\bottomrule
\end{tabular}
\end{table}

The step $0.02$ and observed initial errors are not certified by the
sufficient conditions of Proposition~\ref{prop:full-reuse}.
The experiments provide an empirical comparison of specified
implementations, rather than a numerical verification of that proposition.

\clearpage
\begin{figure}[p]

\centering
\fbox{\includegraphics[width=.97\linewidth]{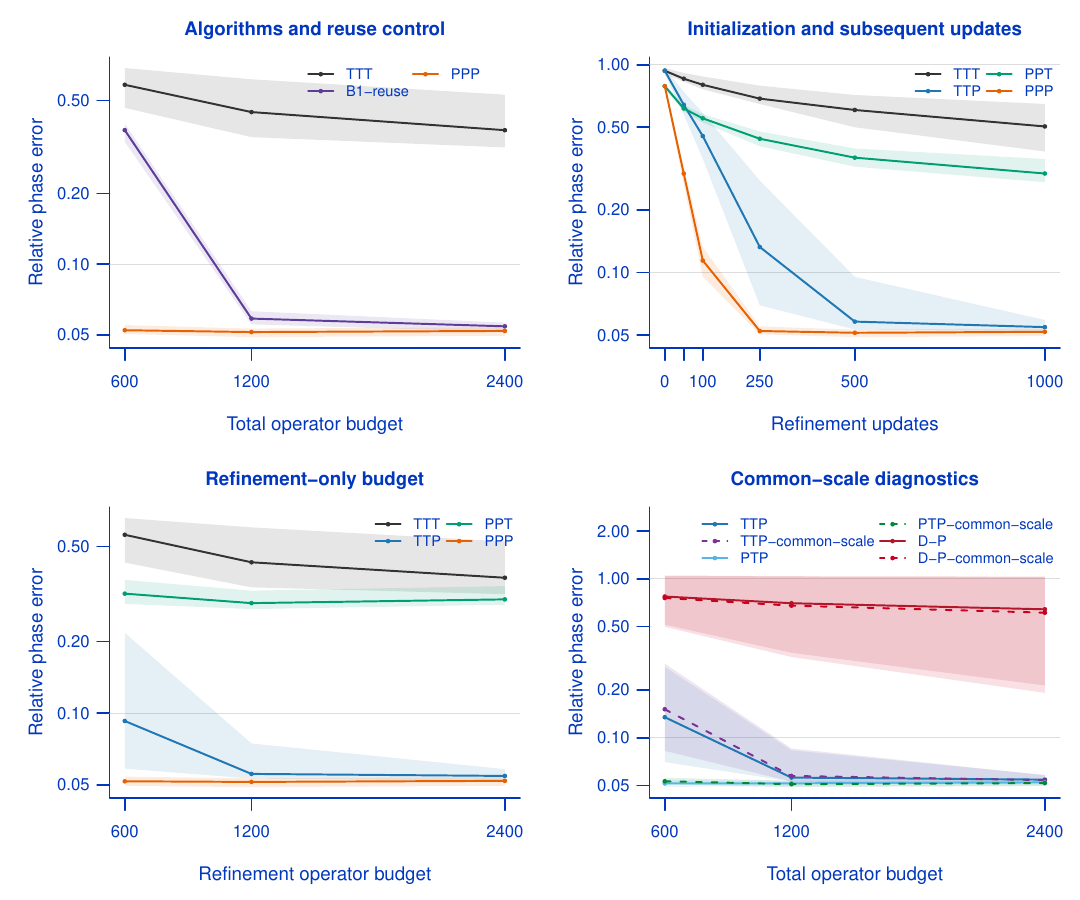}}
\caption{Separate R main condition, 50 paired problems.
Lines show ordinary medians and bands show type-7 interquartile
ranges, not confidence bands. Panels distinguish total operator
budget, update count, refinement-only budget and common-scale controls.
Series colors distinguish methods.}
\label{fig:integrated-main}
\end{figure}
\clearpage
\begin{figure}[p]

\centering
\fbox{\includegraphics[width=.97\linewidth]{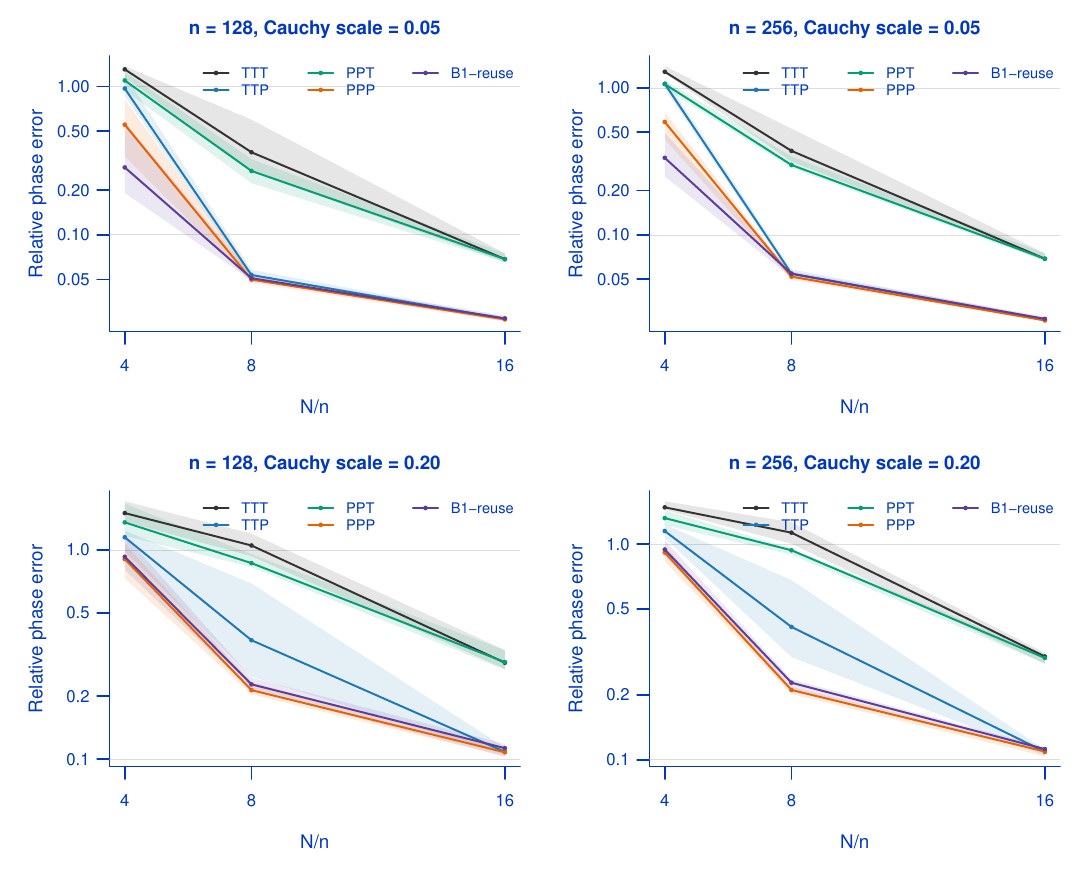}}
\caption{Cauchy comparison across dimensions, sampling ratios
and noise scales at total operator budget 2400. Lines and bands are
ordinary medians and type-7 interquartile ranges. The main condition
has 50 pairs and the other conditions have 20 each.
Counts and uncertainty are evaluated within condition.}
\label{fig:integrated-grid}
\end{figure}
\clearpage
\par\endgroup

\clearpage
\par\begingroup
\section{Fixed-step sensitivity of RQWF-T}
\label{app:step-sensitivity}

We vary only T's fixed step on 20 paired main-condition problems:
$n=256$, $N=2048$, Cauchy scale $0.05$, and $\tau=1/2$.
The five steps share each problem's data, $D/V/U$ split, spectral--radial
initializer, clipping $4$, and bandwidth $N^{-1/2}$.
Updates use only $U$, without gates.
The supplied run contains 100 fits and 1,400 checkpoints, all finite
with status \texttt{ok}. This denotes computational completion.
These are the first 20 problem seeds of the R study in Appendix~\ref{app:integrated-results};
all 240 overlapping checkpoints of the $0.02$ anchor match its earlier records.
The sweep is a paired sensitivity study, not an independent replication
on 100 newly generated problems.

\begin{table}[ht]

\centering
\caption{T-only step sweep: ordinary median relative phase errors over
20 pairs. Budgets include initialization; the last column is the type-7
interquartile range at budget 2400.}
\label{tab:step-sensitivity}
\small
\begin{tabular}{rrrrl}
\toprule
Step & Budget 600 & 1200 & 2400 & IQR at 2400\\
\midrule
0.0025 & 0.81660 & 0.71879 & 0.62666 & 0.58313--0.69974\\
0.005 & 0.73221 & 0.63185 & 0.54780 & 0.45747--0.62183\\
0.01 & 0.64294 & 0.55404 & 0.43268 & 0.36147--0.56017\\
0.02 & 0.56684 & 0.44055 & 0.37331 & 0.30692--0.48097\\
0.04 & 0.45669 & 0.37783 & 0.38316 & 0.32003--0.45703\\
\bottomrule
\end{tabular}
\end{table}

Step $0.04$ has the lowest median at budgets 600 and 1200;
$0.02$ has the lowest at the predeclared endpoint 2400.
For $0.04$ minus $0.02$, the median paired difference is $-0.00083$
(11/20 pairs improve), with an unadjusted 95\% percentile-bootstrap
interval $[-0.00902,0.01335]$ from 20,000 problem-level resamples.
This is not evidence of equivalence. The paired median is a different
statistic from the difference between the two marginal medians.
The smaller steps progress more slowly at equal work.
Figure~\ref{fig:step-sensitivity} also reports fixed-update and
step-times-update views; the latter shows similar early and middle progress.

Thus $0.02$ is not an unusually poor endpoint choice within this grid.
The experiment does not establish an optimal step over other grids,
budgets, or noise conditions. For Cauchy scale $\sigma=0.05$, the global-density constants
$\kappa=M=1/(\pi\sigma)$ give the reference bound
$\eta_{\max}=\kappa/(1024M^2)=\pi\sigma/1024
\simeq1.53398\times10^{-4}$ in Theorem~\ref{thm:local}.
The main local-density version uses its effective constant $M_R$.
All five scanned steps exceed this reference bound.
Appendix~\ref{app:small-step-long} separately tests half this bound
with longer trajectories.
The shared initial errors are outside the certified basin.
The sweep supplies empirical sensitivity evidence; it does not certify
the theorem or analyze P's adaptive choices.

\clearpage
\begin{figure}[p]

\centering
\fbox{\includegraphics[width=.97\linewidth]{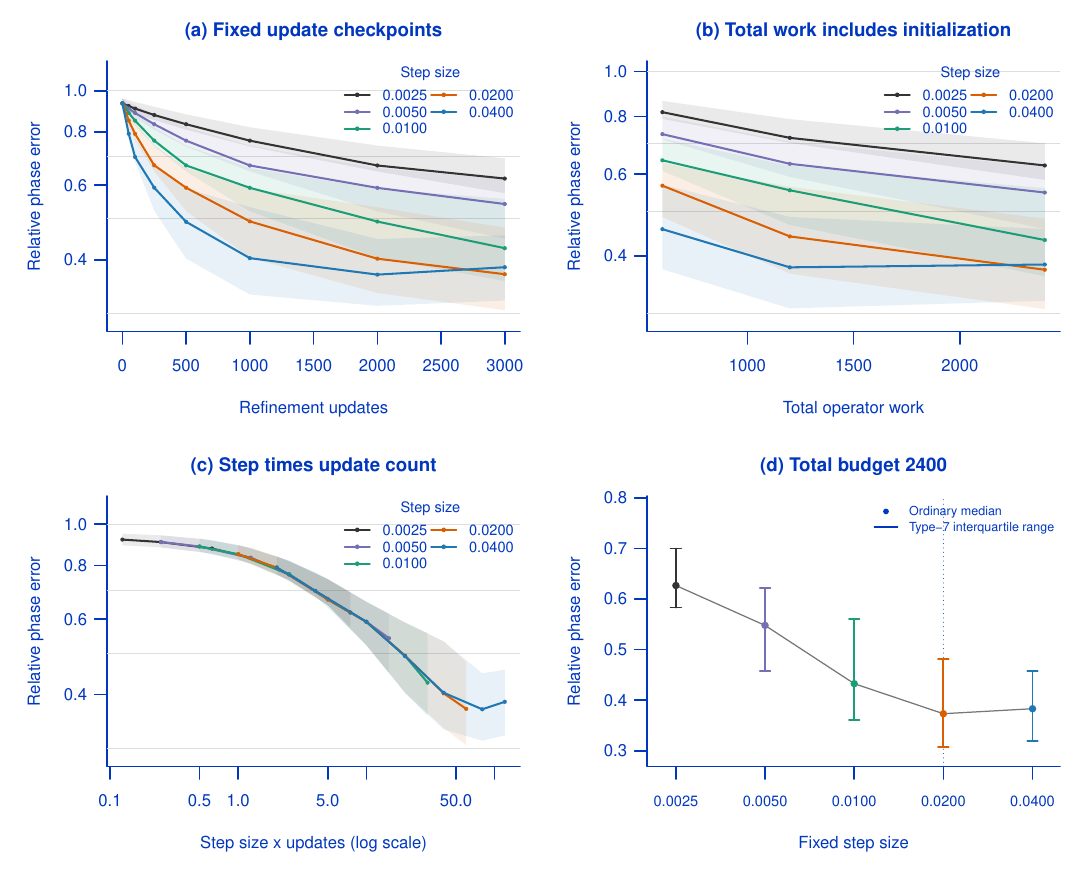}}
\caption{T-only sweep over five fixed steps on 20 paired problems.
Lines and points show ordinary medians; bands and error bars show type-7
interquartile ranges, not confidence intervals.
Panels compare stored update checkpoints, total operator work,
step size times update count, and the budget-2400 endpoint.
The dotted line in the last panel marks $0.02$.}
\label{fig:step-sensitivity}
\end{figure}
\clearpage
\par\endgroup

\clearpage
\par\begingroup
\section{Small-step long-run diagnostic for RQWF-T}
\label{app:small-step-long}

We add one smaller fixed step on the same 20 problems as
Appendix~\ref{app:step-sensitivity}, retaining T's data split,
spectral--radial initialization, clipping and bandwidth.
For the global-density reference version of Theorem~\ref{thm:local},
Cauchy scale $\sigma=0.05$ gives $\kappa=M=1/(\pi\sigma)$ and
$\eta_{\max}=\pi\sigma/1024$.
We set $\eta_s=\eta_{\max}/2\simeq7.66990\times10^{-5}$,
with $\delta=N^{-1/2}\simeq0.02210$.
These choices satisfy that reference version's step and bandwidth clauses.
The local-density bandwidth clause in Theorem~\ref{thm:local-density},
which the main theorem uses, is stricter here:
$\kappa/(4\ell)=2\sigma/(3\sqrt3)\simeq0.01925<\delta$, so it would require
$N\ge27/(4\sigma^2)=2700$; that theorem's step bound also uses the effective
constant $M_R$.
The observed initial errors remain outside the certified basin, and the
statistical-floor condition is not certified.

All 20 formal trajectories reach the predeclared horizon of 782,279 updates,
with 680 recorded checkpoints and no reported computational failures.
Two 20,000-update pilot trajectories are excluded from formal summaries.
The $0.02$ reference records are reused from Appendix~\ref{app:step-sensitivity},
not counted as new fits. Corresponding initialization diagnostics agree
within $1.2\times10^{-14}$.
Updates and stopping do not use the true signal; the truth is used only
to evaluate phase error. Table~\ref{tab:small-step-long} separates
equal-work comparisons from matching $\eta t$.

\begin{table}[ht]

\centering
\caption{Small step versus $0.02$: ordinary median relative phase errors
over 20 paired problems. Each update count applies to every problem.
The second row matches $\eta t\simeq60$, not computational work.}
\label{tab:small-step-long}
\small
\begin{tabular}{lrrrr}
\toprule
Comparison & Small-step updates & $0.02$ updates & Small-step error & $0.02$ error\\
\midrule
Total budget 2400 & 2,868 & 2,868 & 0.91070 & 0.37331\\
$\eta t\simeq60$ & 782,279 & 3,000 & 0.37005 & 0.37034\\
\bottomrule
\end{tabular}
\end{table}

At total budget 2400, the small-step IQR is $[0.88454,0.94345]$.
The median paired difference (small step minus reference) is $0.52716$,
with a 95\% problem-bootstrap interval $[0.47764,0.56175]$;
only 1/20 pairs improves.
At the long-run endpoint, the small-step IQR is $[0.30434,0.47589]$.
The corresponding paired difference at matched $\eta t$ is $-0.00037$,
with interval $[-0.00063,-0.00010]$ and 16/20 improvements.
Intervals use 20,000 problem-level percentile resamples and are unadjusted.
The endpoint errors are numerically close, with a small paired advantage
for the small step; this is not a formal equivalence test.

The long run uses about 261 times as many updates and 250 times the
charged total operator work of the 3,000-update reference.
Charged work includes initialization and committed updates; a final
extra gradient evaluation costs 0.80078 units per problem and is logged
separately. This accounting is an operator-work proxy, not elapsed time.
The terminal median gradient norm is $0.00651$, and the median empirical
objective change from initialization is $-0.34930$.
Figure~\ref{fig:small-step-long} shows the recorded progression.
These finite trajectories quantify the slower progress at the smaller step
under the conditions stated above.

\clearpage
\begin{figure}[p]

\centering
\fbox{\includegraphics[width=.97\linewidth]{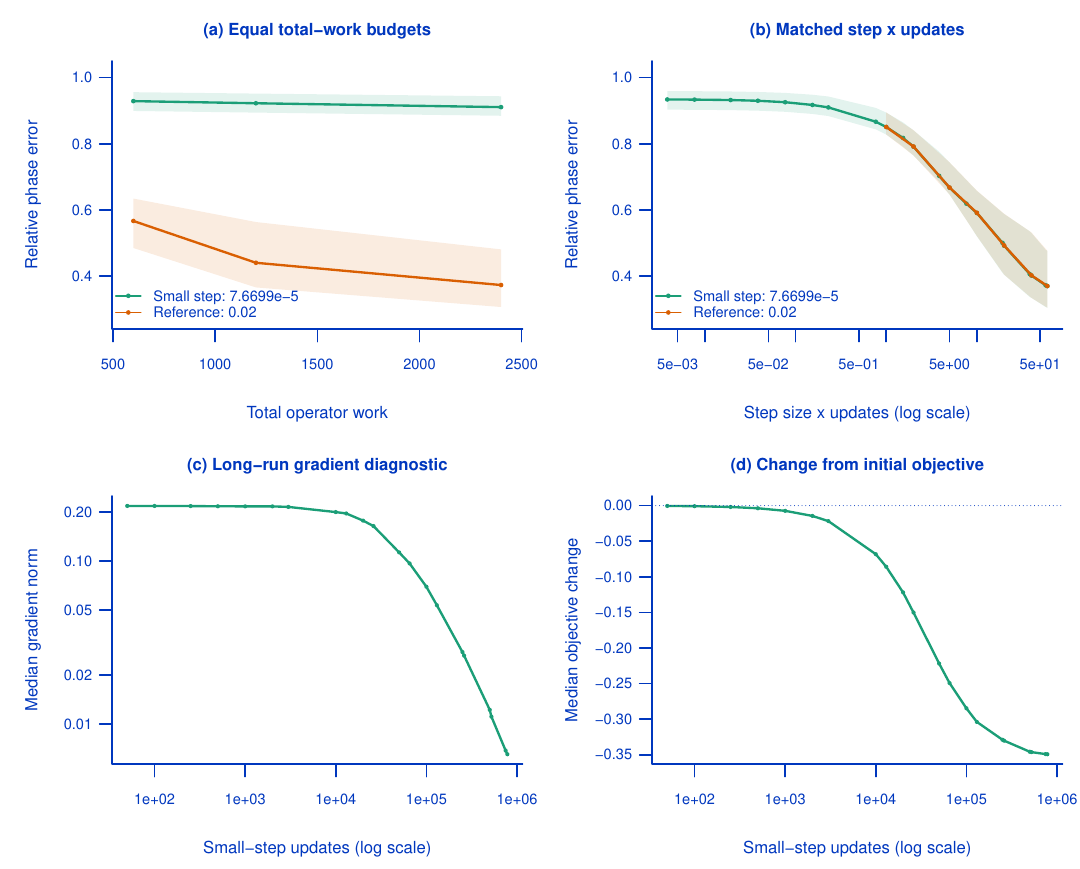}}
\caption{Small-step long-run diagnostic on 20 paired problems.
Panels (a) and (b) show median phase errors, with type-7 interquartile
bands. Panel (a) compares equal total-work budgets; panel (b) compares
step size times update count, which does not hold work fixed.
Panels (c) and (d) show the small-step median gradient norm and change
in empirical objective from initialization. The gradient norm remains
nonzero at the finite horizon.}
\label{fig:small-step-long}
\end{figure}
\clearpage
\par\endgroup

\end{document}